\documentclass[11pt]{article}
\usepackage[preprint]{acl}
\usepackage{times}
\usepackage{latexsym}
\usepackage[T1]{fontenc}
\usepackage[utf8]{inputenc}
\usepackage{microtype}
\usepackage{inconsolata}
\usepackage{graphicx}
\usepackage{booktabs}
\usepackage{multirow}
\usepackage{amsmath,amssymb,amsthm,bm,mathtools}
\usepackage[table]{xcolor}
\usepackage{xspace}
\usepackage{enumitem}
\usepackage{subcaption}
\usepackage{url}
\usepackage{tikz}
\usepackage[most]{tcolorbox}

\tcolorboxenvironment{proposition}{
  enhanced,
  breakable,
  sharp corners,
  colback=frozenblue!25,
  boxrule=0pt,
  borderline west={1.2pt}{0pt}{navy!65},
  left=5pt,
  right=5pt,
  top=4pt,
  bottom=4pt,
  before skip=6pt,
  after skip=6pt
}

\usetikzlibrary{arrows.meta,positioning,calc,fit,backgrounds,decorations.pathreplacing,shapes.geometric,matrix}
\usepackage{algorithm,algorithmic}   
\usepackage{booktabs,colortbl,array}
\definecolor{tabhead}{rgb}{0.860,0.852,0.893}   
\definecolor{tabalt}{gray}{0.95}                
\definecolor{dup}{HTML}{F26135}                 
\definecolor{ddn}{HTML}{00B3B8}                 
\newcommand{\deltaup}[1]{$_{\color{dup}\uparrow #1}$}
\newcommand{\deltadn}[1]{$_{\color{ddn}\downarrow #1}$}
\newcommand{\thickrule}{\specialrule{1.1pt}{0pt}{0pt}}
\newcommand{\thinrule}{\specialrule{0.4pt}{0pt}{0pt}}

\definecolor{softblue}{HTML}{EAF2F8} 
\definecolor{frozenblue}{HTML}{DCEAF7} 
\definecolor{frozenedge}{HTML}{8FB3D9}
\definecolor{trainyellow}{HTML}{FDF2CC} 
\definecolor{trainedge}{HTML}{C9A96E}
\definecolor{okgreen}{HTML}{CFE8D3} 
\definecolor{badred}{HTML}{F6D5D0} 
\definecolor{hero}{HTML}{E8604C} 
\definecolor{navy}{HTML}{3C4F8F} 
\definecolor{tealc}{HTML}{2AA198} 
\definecolor{sky}{HTML}{5BB8D9} 
\definecolor{iceblue}{HTML}{4A90C8}
\definecolor{todoorange}{HTML}{C8551A}

\newcommand{\method}{\textsc{FrameRA}\xspace}
\newcommand{\methodC}{\textsc{FrameRA}-C\xspace}
\newcommand{\methodD}{\textsc{FrameRA}-D\xspace}

\newtheorem{proposition}{Proposition}

\newcommand{\mA}{\mathbf{A}}\newcommand{\mB}{\mathbf{B}}\newcommand{\mC}{\mathbf{C}}
\newcommand{\mF}{\mathbf{F}}\newcommand{\mG}{\mathbf{G}}\newcommand{\mH}{\mathbf{H}}
\newcommand{\mI}{\mathbf{I}}\newcommand{\mJ}{\mathbf{J}}\newcommand{\mK}{\mathbf{K}}
\newcommand{\mQ}{\mathbf{Q}}\newcommand{\mR}{\mathbf{R}}\newcommand{\mS}{\mathbf{S}}
\newcommand{\mU}{\mathbf{U}}\newcommand{\mV}{\mathbf{V}}\newcommand{\mW}{\mathbf{W}}
\newcommand{\mZ}{\mathbf{Z}}\newcommand{\mOmega}{\boldsymbol{\Omega}}\newcommand{\mSigma}{\boldsymbol{\Sigma}}
\newcommand{\vx}{\mathbf{x}}\newcommand{\vz}{\mathbf{z}}
\newcommand{\vu}{\mathbf{u}}\newcommand{\vv}{\mathbf{v}}\newcommand{\va}{\mathbf{a}}
\newcommand{\vc}{\mathbf{c}}\newcommand{\vm}{\mathbf{m}}\newcommand{\vq}{\mathbf{q}}
\newcommand{\ve}{\mathbf{e}}\newcommand{\vh}{\mathbf{h}}\newcommand{\vsig}{\boldsymbol{\sigma}}
\newcommand{\vone}{\mathbf{1}}\newcommand{\vzero}{\mathbf{0}}
\newcommand{\Nr}{\mathcal{N}}
\DeclareMathOperator{\diag}{diag}\DeclareMathOperator{\tr}{tr}
\newcommand{\E}{\mathbb{E}}\newcommand{\R}{\mathbb{R}}

\title{\method: Frame-Anchored Low-Rank Adaptation for RLVR}
\author{%
  \textbf{MEIJIA CHEN\textsuperscript{1,*}\quad Hao Li\textsuperscript{2,*}\quad Rui Zhang\textsuperscript{3,*}\quad Zichen Yuan\textsuperscript{2}}\\
  \textbf{Donghan Li\textsuperscript{2}\quad Yufan Zou\textsuperscript{2}\quad Zijun Tian\textsuperscript{2}\quad Hongshan Lin\textsuperscript{2}}\\
  \textbf{Weizhi Du\textsuperscript{4}\quad TIANYU SHI\textsuperscript{5}\quad Jiangbo Yu\textsuperscript{6}\quad Alaa Khamis\textsuperscript{7}}\\[3pt]
  {\normalfont\small \textsuperscript{1}Rutgers University\quad \textsuperscript{2}Independent Researcher\quad \textsuperscript{3}The Ohio State University}\\
  {\normalfont\small \textsuperscript{4}University of Michigan\quad \textsuperscript{5}matrixgenlab\quad \textsuperscript{6}McGill University\quad \textsuperscript{7}King Fahad University of Petroleum and Minerals}\\[2pt]
  {\normalfont\small \textsuperscript{*}Equal contribution.}%
}

\begin{document}
\maketitle

\begin{abstract}
Reinforcement learning with verifiable rewards (RLVR) improves reasoning through small, directional updates. Existing rotation-based adapters normalize their low-rank factors before rotation, allowing the gains to drift in the model's input coordinates. We propose \method (Frame-Anchored Low-Rank Adaptation), which normalizes the effective low-rank projection after rotation to anchor the constraint in the input frame. The rotation remains trainable, and the residual's gradient guides its updates. Together, these operations let the adapter learn task-specific directions while keeping the projection's per-channel gains fixed. Experiments on five models from 1.5B to 8B show that \method achieves the best average scores on both mathematical and code RLVR.
\end{abstract}

\section{Introduction}\label{sec:intro}
Large reasoning models such as DeepSeek-R1 have established reinforcement learning with verifiable rewards (RLVR) as the pivotal paradigm for turning a pretrained language model into a reasoner~\citep{guo2025deepseek,yu2025dapo}. Unlike supervised fine-tuning (SFT), RLVR amplifies behaviors the pretrained model already supports through reward-weighted sampling~\citep{yue2025does,zhao2025echo}, so its updates are small and directional rather than knowledge-injecting. What an update does therefore depends less on its size than on where it lands: layer inputs arrive RMS-normalized with per-channel scales~\citep{zhang2019rmsnorm} and a few channels carry massive activations~\citep{sun2024massive}. Empirically, adapters with a few percent of the parameters can match full fine-tuning in this regime~\citep{schulman2025lora,yin2025evaluatingparameterefficientmethods}, and mechanistic studies further suggest that effective RLVR updates concentrate in small, structure-preserving subspaces~\citep{mukherjee2025small,zhu2025principals}.

\newcommand{\snow}[2]{%
\begin{scope}[shift={(#1,#2)}]
\foreach \a in {0,60,120}{%
\draw[iceblue,line width=0.6pt] (\a:0.13) -- (\a+180:0.13);
\draw[iceblue,line width=0.45pt] (\a:0.085) -- ++(\a+42:0.05) (\a:0.085) -- ++(\a-42:0.05);
\draw[iceblue,line width=0.45pt] (\a+180:0.085) -- ++(\a+222:0.05) (\a+180:0.085) -- ++(\a+138:0.05);}
\end{scope}}
\newcommand{\flame}[2]{%
\begin{scope}[shift={(#1,#2)}]
\fill[hero] (0,-0.15) .. controls (-0.2,-0.02) and (-0.13,0.13) .. (0,0.22) .. controls (0.13,0.13) and (0.2,-0.02) .. cycle;
\fill[yellow!70!orange] (0,-0.13) .. controls (-0.085,-0.04) and (-0.055,0.05) .. (0,0.1) .. controls (0.055,0.05) and (0.085,-0.04) .. cycle;
\end{scope}}
\newcommand{\opc}[3]{\node[circle,draw=hero,fill=white,line width=0.7pt,inner sep=1.2pt,minimum size=0.42cm,font=\scriptsize] at (#1,#2) {#3};}
\newcommand{\panelbase}[5]{%
\begin{scope}[shift={(#1,0)}]
\draw[rounded corners=2pt,draw=black!25,fill=white] (0,0) rectangle (3.7,5.75);
\node[font=\scriptsize\bfseries,anchor=north] at (1.85,5.68) {#2};
\fill[frozenblue] (0.3,3.75) rectangle (1.55,5.05);
\node[font=\scriptsize] at (0.925,4.4) {$\mW_0$};
\snow{0.5}{4.85}
\node[font=\tiny,anchor=north] at (0.925,3.72) {frozen};
\draw[densely dashed,draw=black!55] (1.85,3.75) rectangle (3.4,5.05);
\node[font=\scriptsize,align=center] at (2.625,4.5) {reorient\\ $\mR$ (block-\\orthogonal)};
\flame{3.2}{4.85}
\draw[-{Latex[length=1.3mm]},black!60] (1.55,4.4) -- (1.85,4.4);
\fill[trainyellow,draw=trainedge] (0.3,1.75) rectangle (0.72,3.2);
\node[font=\scriptsize] at (0.51,2.45) {$\mB$};
\flame{0.52}{3.4}
\node[font=\tiny,rotate=90,anchor=south] at (0.22,2.45) {$d_{\rm out}{\times}r$};
\fill[trainyellow,draw=trainedge] (0.95,2.6) rectangle (1.85,3.02);
\node[font=\scriptsize] at (1.4,2.81) {$\mA$ (stored)};
\flame{1.42}{3.22}
\node[font=\tiny,anchor=north] at (1.4,2.56) {$r{\times}d$};
\node[font=\scriptsize] at (1.85,1.55) {#3};
\node[font=\tiny,anchor=south] at (1.95,0.98) {input-frame gain per channel};
\draw[black!50] (0.55,0.25) -- (3.35,0.25);
\draw[densely dotted,black!50] (0.55,0.65) -- (3.35,0.65);
\node[font=\tiny,anchor=east] at (0.53,0.65) {$1$};
\foreach \h/\c [count=\i] in {#4}{%
\fill[\c,draw=black!40,line width=0.3pt] (0.3+0.62*\i,0.25) rectangle ++(0.34,0.4*\h);}
\node[font=\tiny,anchor=west,text=hero] at (3.0,0.5) {#5};
\end{scope}}
\begin{figure*}[t]
\centering
\includegraphics[width=\textwidth]{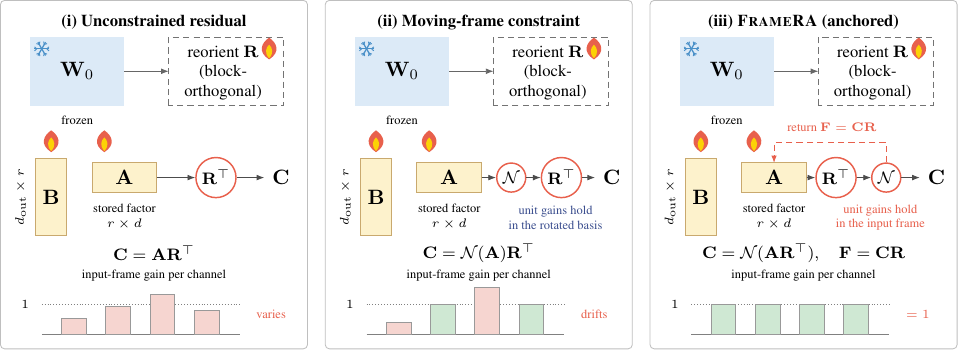}
\caption{\textbf{Where the gain constraint lives.} Input-channel gains are (i)~unconstrained, (ii)~constrained in a moving rotated basis, or (iii)~anchored in the input frame by \method. Normalizing after rotation keeps the gains at one as the rotation learns.}
\label{fig:concept}
\end{figure*}


However, the compact parameterizations that perform best in RLVR impose their constraints in the wrong coordinates. First, the strongest adapters normalize the stored factor of the residual and reorient the input with a learned rotation~\citep{yin2025evaluatingparameterefficientmethods,kang2026nora}, so their unit gains hold in a moving frame. As that frame moves, correlated columns exchange energy in the model's input frame and the residual's gradient stops pointing along the task, as measured by the task cosine of \S\ref{sec:alignment} (Figure~\ref{fig:concept}). Second, the obvious remedies trade the drift for a loss. Removing the rotation forfeits the reorientation RLVR benefits from, and a random fixed frame stops the drift but not the loss, because it is not the frame the layer reads.

Our analysis shows how rotation redistributes column correlations into changes in input-channel gains (Propositions~\ref{prop:frame} and~\ref{prop:redistribution}, Appendix~\ref{app:proofs}). This motivates normalizing the effective projection in the input coordinates rather than the stored factor. To address this mismatch, we propose \method (Frame-Anchored Low-Rank Adaptation). \method rotates the low-rank factor into the input coordinates, normalizes its columns there, and maps the normalized factor back through the rotation. This keeps the constraint fixed in the input frame while allowing the rotation to remain trainable. The residual's gradient also flows through the rotation, allowing task learning to guide its updates.
    
Our contributions are summarized as follows:
    \begin{itemize}[leftmargin=*,itemsep=1pt,topsep=2pt]
    \item We propose \method, a low-rank adapter for RLVR that maintains the normalization constraint in the model's input coordinates while allowing the residual's gradient to guide a trainable rotation.
    
    \item We analyze how rotation changes input-channel gains and distinguish the effect of constraint placement from that of gradient coupling through controlled ablations.
    
    \item Experiments on five models from 1.5B to 8B show that \method achieves the highest average scores on mathematical and code RLVR. In mathematics, its five-model average exceeds GeoRA by 0.9 percentage points and full fine-tuning by 1.4.
    \end{itemize}

\section{Related Work}\label{sec:related}

\paragraph{RLVR dynamics and adaptation.}
Reinforcement learning with verifiable rewards (RLVR) trains reasoning models using automatically checked outcomes, with applications in mathematics and code~\citep{guo2025deepseek,yu2025dapo,hu2025orz,liu2025prorl}. Comparisons with supervised fine-tuning reveal differences in how the two approaches learn and generalize~\citep{chu2025sft,jin2025panacea}. Several studies suggest that RLVR improves performance partly by amplifying behaviors already present in the pretrained model~\citep{yue2025does,zhao2025echo}. Analyses of its optimization dynamics find updates concentrated in particular weight directions, especially early in training~\citep{zhu2025principals,cai2025predictability}. Related work examines forgetting, reduced exploration, recovery from fine-tuning degradation, and dependence on pretrained representations~\citep{shenfeld2025razor,nguyen2025paradox,jin2025heals,wu2025leash}. Recent work also examines credit assignment, rollout selection in GRPO, and sampling or data-efficiency strategies in iterative mathematical reasoning~\citep{chen2026matchedoutcomeparadoxminimaxtopologies,zhang2026whoselects,rao-etal-2026-dynamic,rao-etal-2026-mining}. Findings that RLVR modifies small subnetworks, together with successful low-rank training, support adapting models through a limited set of parameters~\citep{mukherjee2025small,schulman2025lora,wang2025tinatinyreasoningmodels}.

\paragraph{Low-rank adaptation.}
Parameter-efficient fine-tuning reduces training costs by updating a small subset of parameters, with LoRA representing weight updates as low-rank residuals~\citep{xu2023peft,han2024peft,hu2021lora}. Subsequent methods improve the choice of trainable subspace: PiSSA uses principal singular components, whereas MiLoRA uses minor components~\citep{meng2024pissa,wang2025milora}. GeoRA further uses the geometry of RLVR updates to initialize the adapter while retaining a frozen weight complement~\citep{zhang2026geora}. In other domains, channel-wise adapters have also been combined with distillation for rubric-conditioned scoring \citep{li2027critic}. \method instead focuses on how normalization constraints are maintained as the adapter changes during training.

\paragraph{Normalization and rotation.}
Weight normalization and DoRA separate weight magnitude from direction, while NoRA normalizes the columns of the low-rank projection~\citep{salimans2016weight,liu2024dora,kang2026nora}. Orthogonal fine-tuning offers another adaptation mechanism by reorienting pretrained weights through structured orthogonal transformations~\citep{qiu2023oft,liu2024boft,qiu2025oftv2}. Our analysis shows that normalizing the stored factor before input rotation does not generally preserve column norms in the effective projection (Section~\ref{sec:realizations}; Appendix~\ref{app:proofs}). \method therefore normalizes the projection in the input coordinates while retaining the residual-to-rotation gradient path.

\section{Method}\label{sec:method}
\begin{figure*}[t]
\centering
\includegraphics[width=\textwidth]{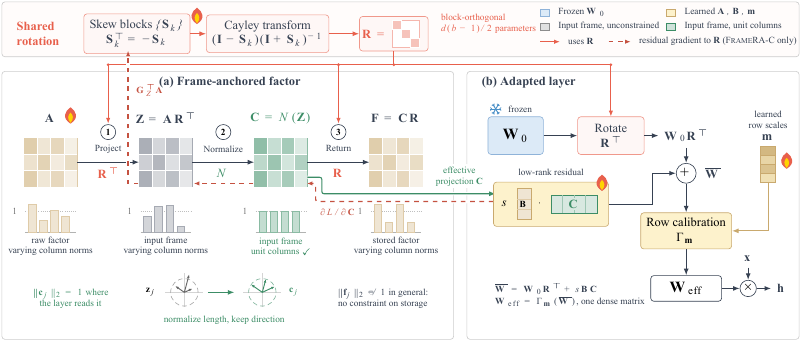}
\caption{\textbf{The \method pipeline.} (a)~Project, normalize in the input frame, and return to storage. Bars show column norms: $\mC$ has unit columns; $\mF$ need not. (b)~Assemble and row-calibrate the adapted weight for dense export. Solid red lines indicate the shared rotation; dashed lines show the residual-to-rotation gradient path in \methodC.}
\label{fig:pipeline}
\end{figure*}

\method combines a trainable input rotation with a low-rank residual. It normalises the residual's effective projection in the model's input coordinates and allows the residual's gradient to guide the rotation (Figure~\ref{fig:concept}). The full pipeline is shown in Figure~\ref{fig:pipeline}. We first define the adapted layer, analyse input-frame gain preservation, and then compare coupled and decoupled realisations.

\subsection{Frame-Anchored Low-Rank Structure}\label{sec:layer}
For a linear layer with frozen weight $\mW_0\in\R^{d_{\rm out}\times d}$, let $\mA\in\R^{r\times d}$ and $\mB$ be the raw low-rank factors, $\mR$ a learned block-orthogonal rotation of the input, and $s$ the residual scale. We call the basis in which a constraint is written its \emph{frame}; \emph{stored} quantities ($\mA$, $\mF$) are what the optimizer holds and \emph{effective} ones ($\mC$) what multiplies the input. Unlike a standard low-rank residual, which multiplies the input by its stored factor directly, the adapted core reorients the input first,
\begin{equation}\label{eq:core}
\overline{\mW}=(\mW_0+s\mB\mF)\mR^\top=\mW_0\mR^\top+s\mB\mC ,
\end{equation}
where $\mF$ is the factor the layer stores and $\mC=\mF\mR^\top$ is the effective projection that multiplies the input. The residual's response to input channel $j$ is $\mC\ve_j$, and we ask for unit gains in the layer's own coordinates,
\begin{equation}\label{eq:set}
\mC\in\mathcal S_{\mI}=\{\mC:\ \diag(\mC^\top\mC)=\vone\}.
\end{equation}
Normalizing the stored factor, as the strongest published adapters do,
\begin{equation}\label{eq:moving}
\mC_{\rm mov}=\Nr(\mA)\,\mR^\top ,
\end{equation}
where $\Nr$ divides every column by its norm, satisfies the constraint only in the basis $\mR$: by this design the constraint moves with the rotation. Crucially, to hold the constraint where the layer reads it and to keep the rotation trainable, \method projects the raw factor into input coordinates, normalizes there, and returns it through the rotation,
\begin{equation}\label{eq:anchor}
\mC_{\rm anc}=\Nr(\mA\mR^\top),\quad \mF_{\rm anc}=\mC_{\rm anc}\,\mR ,
\end{equation}
where \eqref{eq:anchor} is the \emph{nearest feasible factor}, minimizing $\|\mF-\mA\|_F$ at a fixed rotation over all factors with $\mC\in\mathcal S_{\mI}$ (Appendix~\ref{app:proofs}). Row calibration $\Gamma_{\vm}(\mU)=\diag(\vm)\diag(\|\mU_{i,:}\|_2)^{-1}\mU$ fixes every output row to the trainable magnitude $m_i$, so that rotation and residual change only directions~\citep{salimans2016weight,liu2024dora}; the hidden state is
\begin{equation}\label{eq:forward}
\vh=\Gamma_{\vm}\big(\underbrace{\mW_0}_{\text{frozen}}\mR^\top+s\,\underbrace{\mB\,\mC_{\rm anc}}_{\text{trainable}}\big)\,\vx ,
\end{equation}
with $\mB=\vzero$, $\mR=\mI$ and $m_i$ the row norms of $\mW_0$ at initialization, so the layer is function-preserving ($\vh=\mW_0\vx$) and the constraint is hard: rotation and residual move freely while every input channel's gain through the residual stays one by construction. With Cayley blocks $\mR_k=(\mI-\mS_k)(\mI+\mS_k)^{-1}$ the trained layer exports to one dense matrix,
\begin{equation}\label{eq:export}
\mW_{\rm eff}=\Gamma_{\vm}\big(\mW_0\mR^\top+s\mB\,\mC_{\rm anc}\big),
\end{equation}
so inference costs what the base layer costs, and relative to the moving-frame layer \method adds two block products and no parameters (Appendix~\ref{app:implementation}).

\subsection{Input-Frame Gain Analysis}\label{sec:analysis}
We analyse when a moving-frame constraint preserves gains in the input coordinates. For one rotation block of width $b$, let $\mA\in\R^{r\times b}$ have unit-norm columns, let $\mH=\mA^\top\mA$ be its Gram matrix, and define the squared column gains after rotation as
\begin{equation}\label{eq:block-gains}
\vq(\mR_b)=\diag(\mR_b\mH\mR_b^\top).
\end{equation}
The following proposition characterises rotations that preserve these gains for every such factor.
\begin{proposition}[Universal preservation]\label{prop:frame}
A block rotation $\mR_b$ preserves unit gains for every unit-column factor if and only if it is a signed permutation.
\end{proposition}
Signed permutations only reorder columns and change their signs. A general rotation mixes columns and therefore has no universal guarantee of preserving their norms. This does not imply that every non-permutation rotation changes the gains of a particular factor; for example, if $\mH=\mI$, any orthogonal rotation preserves them.

\begin{proposition}[Correlation-to-gain redistribution]\label{prop:redistribution}
For $\mR_b(t)=\exp(t\mOmega)$ with $\mOmega^\top=-\mOmega$, the gain derivative is
\begin{equation}\label{eq:gain-derivative}
\left.\frac{d q_j}{dt}\right|_{t=0}=2\sum_k\Omega_{jk}H_{jk}.
\end{equation}
For a Haar-random block rotation,
\begin{equation}\label{eq:expected-gain-drift}
\frac{\E\|\vq-\vone\|_2^2}{b}
=\frac{2\sum_{j\ne k}H_{jk}^2}{b(b+2)}.
\end{equation}
If $r<b$, this expectation is at least $2(b-r)/[r(b+2)]>0$.
\end{proposition}
The derivative shows how rotation mixes column correlations into changes in individual gains. The expectation quantifies this effect under random rotation; its positive lower bound for $r<b$ does not assert drift for every learned rotation. Proofs of both propositions are provided in Appendix~\ref{app:frame}.

For example, a $45^\circ$ rotation of two unit columns with inner product $\rho=0.6$ changes their squared gains to $0.4$ and $1.6$, while input-frame normalisation keeps both at one (Figure~\ref{fig:concept}). Normalising after rotation thus preserves the input-frame constraint without requiring the rotation itself to preserve column norms.

\subsection{Coupled and Decoupled Realizations}\label{sec:realizations}
To realize the anchored constraint, \method admits two parameterizations with the same feasible set. This pairing follows magnitude--direction reparameterizations~\citep{salimans2016weight,liu2024dora}, which separate a constraint from the coordinates in which it is optimized. The coupled realization \methodC, \eqref{eq:anchor}, keeps the rotation inside the normalization, so that the residual's gradient reaches the rotation,
\begin{equation}\label{eq:coupling}
\nabla_{\mA}\mathcal L=\mG_Z\mR,\quad \nabla_{\mR}\mathcal L=\mG_R^{\rm direct}+\mG_Z^\top\mA ,
\end{equation}
where $\mG_Z=\partial\mathcal L/\partial\mZ$ with $\mZ=\mA\mR^\top$, and $\mG_R^{\rm direct}$ is the gradient through $\mW_0\mR^\top$. Intuitively, the second term lets the residual steer the rotation toward the basis in which its gradient is easiest to express. Similarly, the decoupled realization \methodD learns the constrained projection directly, with the same rotation and the same constraint,
\begin{equation}\label{eq:decoupled}
\overline{\mW}_{\rm dec}=\mW_0\mR^\top+s\mB\,\Nr(\mZ).
\end{equation}
Here, the second term of \eqref{eq:coupling} is absent, although $\mZ=\mA\mR^\top$ makes the two parameterizations interchangeable. At the identity the two maps share the value but not the rotation derivative: for unit-column $\mA$ and $\mR(t)=\exp(t\mOmega)$,
\begin{equation}\label{eq:radial}
\dot{\mC}_{{\rm anc},:,j}=\dot{\mC}_{{\rm mov},:,j}-\tfrac12\,\dot q_j(0)\,\va_j ,
\end{equation}
where $q_j=(\mC_{\rm mov}^\top\mC_{\rm mov})_{jj}$ is the moving-frame gain of channel $j$: the anchored map removes exactly the radial part of a rotation update, the part that would change a gain. \methodC against the moving frame thus tests \emph{where} the constraint lives, and against \methodD whether the coordinates matter once it is fixed.

\section{Experiments}\label{sec:experiments}

\begin{table*}[t]
\centering\footnotesize
\setlength{\tabcolsep}{2pt}\renewcommand{\arraystretch}{1.05}
\resizebox{\textwidth}{!}{%
\begin{tabular}{l|cccccccc|ccccccc}
\thickrule
\rowcolor{tabhead} & \multicolumn{8}{c|}{In-Distribution (ID)} & \multicolumn{7}{c}{Out-of-Distribution (OOD)} \\
\rowcolor{tabhead}\textbf{Method} & \textbf{MATH500} & \textbf{AMC23} & \textbf{AIME24} & \textbf{AIME25} & \textbf{Minerva} & \textbf{Olympiad} & \textbf{HMMT25} & \textbf{Avg.} & \textbf{HumanEval} & \textbf{GPQA} & \textbf{MMLU-Pro} & \textbf{IFEval} & \textbf{ARC-C} & \textbf{HellaSwag} & \textbf{Avg.} \\
\thickrule
\rowcolor{tabhead}\multicolumn{16}{l}{\textit{\textbf{Qwen3-8B-Base}}} \\
Base & 68.2 & 47.2 & 16.2 & 8.8 & 22.9 & 19.7 & 6.7 & 27.1 & 70.1 & 31.8 & 46.9 & 45.7 & 69.6 & 77.3 & 56.9 \\
\thinrule
\rowcolor{tabalt}Full FT & 71.6\deltaup{3.4} & 49.1\deltaup{2.0} & \underline{16.5}\deltaup{0.2} & 10.0\deltaup{1.3} & 25.6\deltaup{2.7} & 22.1\deltaup{2.4} & 7.3\deltaup{0.7} & 28.9\deltaup{1.8} & \underline{76.5}\deltaup{6.4} & 30.4\deltadn{1.5} & 43.7\deltadn{3.2} & 46.1\deltaup{0.4} & 67.1\deltadn{2.5} & 76.9\deltadn{0.5} & 56.8\deltadn{0.1} \\
LoRA & 70.1\deltaup{1.9} & 47.9\deltaup{0.8} & 15.6\deltadn{0.7} & 10.6\deltaup{1.8} & 24.9\deltaup{2.0} & 21.2\deltaup{1.5} & 6.7\deltadn{0.0} & 28.1\deltaup{1.1} & 73.8\deltaup{3.7} & 34.0\deltaup{2.2} & 47.1\deltaup{0.2} & 47.5\deltaup{1.9} & 68.2\deltadn{1.4} & 77.6\deltaup{0.2} & 58.1\deltaup{1.1} \\
\rowcolor{tabalt}OFT & 68.1\deltadn{0.0} & 46.0\deltadn{1.2} & 14.4\deltadn{1.9} & 9.4\deltaup{0.7} & 22.9\deltadn{0.0} & 19.5\deltadn{0.2} & 7.7\deltaup{1.0} & 26.9\deltadn{0.2} & 73.0\deltaup{2.9} & 33.6\deltaup{1.8} & 46.9\deltadn{0.0} & 47.0\deltaup{1.3} & 68.5\deltadn{1.1} & 77.3\deltadn{0.0} & 57.7\deltaup{0.8} \\
rsLoRA & 70.6\deltaup{2.4} & 47.1\deltadn{0.1} & 15.3\deltadn{0.9} & 10.0\deltaup{1.2} & 23.8\deltaup{0.9} & 21.5\deltaup{1.8} & 6.5\deltadn{0.1} & 27.8\deltaup{0.8} & 75.0\deltaup{4.9} & 34.0\deltaup{2.2} & 46.3\deltadn{0.6} & 47.3\deltaup{1.6} & 68.8\deltadn{0.8} & 77.7\deltaup{0.3} & 58.2\deltaup{1.3} \\
\rowcolor{tabalt}DoRA & 70.2\deltaup{2.1} & 48.2\deltaup{1.0} & 14.7\deltadn{1.5} & 8.6\deltadn{0.1} & 24.0\deltaup{1.1} & 21.1\deltaup{1.4} & 7.5\deltaup{0.8} & 27.8\deltaup{0.7} & 74.2\deltaup{4.1} & \textbf{34.9}\deltaup{3.1} & 47.0\deltaup{0.1} & 46.6\deltaup{1.0} & 68.7\deltadn{0.9} & 77.7\deltaup{0.3} & 58.2\deltaup{1.3} \\
PiSSA & 70.2\deltaup{2.0} & 47.6\deltaup{0.4} & 15.9\deltadn{0.3} & 9.4\deltaup{0.6} & 24.0\deltaup{1.1} & 21.4\deltaup{1.7} & 7.2\deltaup{0.5} & 27.9\deltaup{0.9} & 74.9\deltaup{4.8} & \underline{34.6}\deltaup{2.8} & 46.0\deltadn{0.9} & 46.2\deltaup{0.6} & 68.8\deltadn{0.8} & \textbf{77.9}\deltaup{0.5} & 58.1\deltaup{1.2} \\
\rowcolor{tabalt}MiLoRA & 69.0\deltaup{0.8} & 48.3\deltaup{1.1} & 15.4\deltadn{0.8} & 9.7\deltaup{1.0} & 23.6\deltaup{0.7} & 20.9\deltaup{1.2} & 6.8\deltaup{0.2} & 27.7\deltaup{0.6} & 73.6\deltaup{3.5} & 32.4\deltaup{0.6} & 46.6\deltadn{0.3} & 47.4\deltaup{1.7} & 68.0\deltadn{1.6} & 77.0\deltadn{0.3} & 57.5\deltaup{0.6} \\
MiSS & 69.5\deltaup{1.3} & 48.0\deltaup{0.8} & 15.8\deltadn{0.5} & 9.4\deltaup{0.6} & 24.2\deltaup{1.3} & 21.0\deltaup{1.3} & 6.7\deltaup{0.1} & 27.8\deltaup{0.7} & 73.4\deltaup{3.3} & 33.2\deltaup{1.4} & \textbf{47.4}\deltaup{0.5} & 47.3\deltaup{1.7} & 69.1\deltadn{0.5} & \underline{77.8}\deltaup{0.5} & 58.1\deltaup{1.1} \\
\rowcolor{tabalt}NoRA & 69.7\deltaup{1.6} & 49.2\deltaup{2.0} & 15.0\deltadn{1.2} & 9.9\deltaup{1.1} & 24.1\deltaup{1.2} & 20.8\deltaup{1.1} & 7.0\deltaup{0.3} & 27.9\deltaup{0.9} & 74.8\deltaup{4.7} & 33.5\deltaup{1.7} & 46.4\deltadn{0.5} & 46.9\deltaup{1.3} & \textbf{69.4}\deltadn{0.2} & 77.8\deltaup{0.5} & 58.2\deltaup{1.2} \\
GeoRA & \underline{72.7}\deltaup{4.5} & \underline{50.4}\deltaup{3.2} & \textbf{20.6}\deltaup{4.4} & \textbf{13.5}\deltaup{4.7} & \underline{26.5}\deltaup{3.6} & \underline{22.3}\deltaup{2.6} & \textbf{9.1}\deltaup{2.4} & \textbf{30.7}\deltaup{3.6} & 75.9\deltaup{5.7} & 34.3\deltaup{2.4} & \underline{47.2}\deltaup{0.3} & \textbf{49.0}\deltaup{3.3} & 67.9\deltadn{1.7} & 77.6\deltaup{0.3} & \underline{58.6}\deltaup{1.7} \\
\thinrule
\rowcolor{tabalt}\textbf{\method{} (Ours)} & \textbf{73.3}\deltaup{5.1} & \textbf{51.8}\deltaup{4.6} & 16.1\deltadn{0.1} & \underline{10.8}\deltaup{2.1} & \textbf{27.8}\deltaup{4.9} & \textbf{23.7}\deltaup{4.0} & \underline{8.1}\deltaup{1.4} & \underline{30.2}\deltaup{3.1} & \textbf{76.8}\deltaup{6.7} & 33.9\deltaup{2.1} & 46.6\deltadn{0.2} & \underline{48.0}\deltaup{2.4} & \underline{69.3}\deltadn{0.4} & 77.8\deltaup{0.5} & \textbf{58.8}\deltaup{1.8} \\
\thinrule
\rowcolor{tabhead}\multicolumn{16}{l}{\textit{\textbf{Llama-3.1-8B}}} \\
Base & 47.3 & 25.0 & 3.8 & 2.9 & 14.5 & 8.7 & 3.3 & 15.1 & 31.7 & 28.8 & 38.5 & 25.9 & 72.0 & 77.8 & 45.8 \\
\thinrule
\rowcolor{tabalt}Full FT & \underline{51.4}\deltaup{4.1} & 27.7\deltaup{2.7} & 5.4\deltaup{1.7} & 4.3\deltaup{1.4} & 15.7\deltaup{1.2} & \underline{10.1}\deltaup{1.4} & \underline{2.8}\deltadn{0.6} & 16.8\deltaup{1.7} & \underline{36.5}\deltaup{4.8} & 26.8\deltadn{2.0} & 36.5\deltadn{2.0} & 21.9\deltadn{4.0} & 69.4\deltadn{2.6} & 77.7\deltadn{0.1} & 44.8\deltadn{1.0} \\
LoRA & 47.7\deltaup{0.5} & 25.4\deltaup{0.4} & 5.1\deltaup{1.4} & 5.1\deltaup{2.2} & 14.4\deltadn{0.1} & 8.9\deltaup{0.1} & 2.2\deltadn{1.1} & 15.6\deltaup{0.5} & 34.5\deltaup{2.7} & 28.3\deltadn{0.5} & 35.9\deltadn{2.5} & 24.9\deltadn{1.0} & 71.1\deltadn{0.9} & 77.0\deltadn{0.9} & 45.3\deltadn{0.5} \\
\rowcolor{tabalt}OFT & 46.5\deltadn{0.7} & 24.7\deltadn{0.3} & 4.8\deltaup{1.1} & 4.7\deltaup{1.8} & 13.1\deltadn{1.4} & 8.4\deltadn{0.3} & 1.6\deltadn{1.7} & 14.8\deltadn{0.2} & 34.1\deltaup{2.4} & \underline{29.3}\deltaup{0.6} & 37.5\deltadn{1.0} & 24.3\deltadn{1.6} & 71.9\deltadn{0.1} & 77.5\deltadn{0.3} & 45.8\deltadn{0.0} \\
rsLoRA & 49.2\deltaup{1.9} & 25.5\deltaup{0.5} & 5.8\deltaup{2.0} & 4.5\deltaup{1.6} & 15.1\deltaup{0.6} & 9.3\deltaup{0.6} & 2.1\deltadn{1.2} & 15.9\deltaup{0.9} & 35.2\deltaup{3.4} & 28.5\deltadn{0.2} & 37.9\deltadn{0.5} & 24.6\deltadn{1.3} & 72.4\deltaup{0.4} & 77.8\deltadn{0.0} & 46.1\deltaup{0.3} \\
\rowcolor{tabalt}DoRA & 48.4\deltaup{1.1} & 26.0\deltaup{1.0} & 5.4\deltaup{1.6} & 4.5\deltaup{1.6} & 14.0\deltadn{0.5} & 9.2\deltaup{0.5} & 1.9\deltadn{1.5} & 15.6\deltaup{0.6} & 34.0\deltaup{2.3} & 28.7\deltadn{0.1} & 38.2\deltadn{0.2} & \underline{25.3}\deltadn{0.5} & 71.6\deltadn{0.4} & 77.4\deltadn{0.5} & 45.9\deltaup{0.1} \\
PiSSA & 48.7\deltaup{1.4} & 26.3\deltaup{1.3} & 5.8\deltaup{2.0} & 5.0\deltaup{2.1} & 15.1\deltaup{0.6} & 9.4\deltaup{0.7} & 2.3\deltadn{1.0} & 16.1\deltaup{1.0} & 35.7\deltaup{4.0} & 28.9\deltaup{0.1} & 37.7\deltadn{0.8} & 25.1\deltadn{0.7} & 71.7\deltadn{0.3} & 78.1\deltaup{0.2} & 46.2\deltaup{0.4} \\
\rowcolor{tabalt}MiLoRA & 49.2\deltaup{2.0} & 27.2\deltaup{2.2} & 6.2\deltaup{2.4} & 4.7\deltaup{1.7} & 15.2\deltaup{0.7} & 9.4\deltaup{0.7} & 2.4\deltadn{0.9} & 16.3\deltaup{1.3} & 35.9\deltaup{4.2} & 28.1\deltadn{0.7} & 38.4\deltadn{0.0} & 25.0\deltadn{0.9} & 72.0\deltadn{0.0} & 78.5\deltaup{0.7} & 46.3\deltaup{0.5} \\
MiSS & 50.0\deltaup{2.7} & 25.6\deltaup{0.6} & 5.5\deltaup{1.7} & 4.7\deltaup{1.7} & 14.8\deltaup{0.2} & 9.4\deltaup{0.7} & 2.5\deltadn{0.8} & 16.1\deltaup{1.0} & 35.7\deltaup{4.0} & 29.1\deltaup{0.3} & \textbf{38.9}\deltaup{0.4} & 25.0\deltadn{0.9} & 71.6\deltadn{0.4} & \textbf{79.1}\deltaup{1.3} & 46.6\deltaup{0.8} \\
\rowcolor{tabalt}NoRA & 50.1\deltaup{2.9} & 26.7\deltaup{1.7} & 5.6\deltaup{1.8} & 4.5\deltaup{1.6} & 15.1\deltaup{0.6} & 9.5\deltaup{0.8} & 2.4\deltadn{0.9} & 16.3\deltaup{1.2} & 35.0\deltaup{3.3} & 28.6\deltadn{0.2} & 38.1\deltadn{0.4} & \textbf{26.2}\deltaup{0.4} & \underline{72.9}\deltaup{0.9} & \underline{79.0}\deltaup{1.2} & \underline{46.6}\deltaup{0.9} \\
GeoRA & 50.6\deltaup{3.3} & \underline{27.7}\deltaup{2.7} & \textbf{6.8}\deltaup{3.0} & \underline{5.3}\deltaup{2.4} & \underline{16.0}\deltaup{1.5} & 9.8\deltaup{1.1} & \textbf{3.3}\deltadn{0.1} & \underline{17.1}\deltaup{2.0} & 36.4\deltaup{4.7} & 27.4\deltadn{1.4} & 36.0\deltadn{2.5} & 24.8\deltadn{1.1} & 71.0\deltadn{1.0} & 77.2\deltadn{0.6} & 45.5\deltadn{0.3} \\
\thinrule
\rowcolor{tabalt}\textbf{\method{} (Ours)} & \textbf{52.3}\deltaup{5.1} & \textbf{28.8}\deltaup{3.8} & \underline{6.6}\deltaup{2.9} & \textbf{5.5}\deltaup{2.6} & \textbf{16.8}\deltaup{2.3} & \textbf{10.4}\deltaup{1.7} & 2.7\deltadn{0.7} & \textbf{17.6}\deltaup{2.5} & \textbf{37.2}\deltaup{5.5} & \textbf{29.5}\deltaup{0.7} & \underline{38.9}\deltaup{0.4} & 24.9\deltadn{0.9} & \textbf{73.0}\deltaup{0.9} & 78.3\deltaup{0.5} & \textbf{47.0}\deltaup{1.2} \\
\thickrule
\end{tabular}}
\caption{\textbf{Main results on in-distribution (ID) mathematical RLVR benchmarks and out-of-distribution (OOD) tasks.} Subscripts ($\uparrow$/$\downarrow$) give the change from Base (the model before RLVR), not standard deviations (SDs and paired tests: Appendix~\ref{app:stats}). Best trained recipe in bold, second-best underlined.}
\label{tab:main}
\end{table*}

Our experiments address four research questions:
\begin{itemize}[leftmargin=*,itemsep=2pt,topsep=3pt]
    \item \textbf{RQ1:} Does \method improve RLVR performance across models and tasks?
    \item \textbf{RQ2:} Does input-frame anchoring outperform constraints in other frames?
    \item \textbf{RQ3:} Does residual-to-rotation gradient coupling improve performance?
    \item \textbf{RQ4:} What trade-offs accompany \method's performance gains?
\end{itemize}
For RQ4, we examine changes in capabilities outside the training domain, computational costs, and hyperparameter sensitivity.

\subsection{Experimental Setup}\label{sec:setup}

\paragraph{Datasets.}
We train on DAPO-Math-17k for mathematical RLVR~\citep{yu2025dapo} and the coding split of Eurus-2-RL-Data for code RLVR~\citep{cui2025prime}. Mathematical reasoning is evaluated on MATH500~\citep{hendrycks2021math,lightman2024let}, AMC23, AIME24, AIME25~\citep{li2024numinamath,balunovic2025matharena}, Minerva~\citep{lewkowycz2022solving}, OlympiadBench~\citep{he2024olympiadbench}, and HMMT25~\citep{balunovic2025matharena}. Code RLVR is evaluated on LiveCodeBench~\citep{jain2024livecodebench}, HumanEval+, and MBPP+~\citep{liu2023evalplus}. We also evaluate the mathematics-trained models on HumanEval, GPQA-Diamond~\citep{rein2024gpqa}, MMLU-Pro~\citep{wang2024mmlupro}, IFEval~\citep{zhou2023ifeval}, ARC-Challenge~\citep{clark2018think}, and HellaSwag~\citep{zellers2019hellaswag} to assess code transfer and capability preservation.

\paragraph{Evaluation Metrics.}
We report Avg@8 accuracy for mathematical reasoning and the unweighted macro average across the seven benchmarks. Code performance is measured by greedy pass@1, with the average across the three code-RLVR benchmarks as the summary score. Capability evaluations follow the task-specific protocols in Appendix~\ref{app:implementation}. We report the pre-RLVR Base scores for comparison.

\paragraph{Baselines.}
We compare \method with LoRA~\citep{hu2021lora}, rsLoRA~\citep{kalajdzievski2023rslora}, PiSSA~\citep{meng2024pissa}, MiLoRA~\citep{wang2025milora}, DoRA~\citep{liu2024dora}, MiSS~\citep{kang2026miss}, NoRA~\citep{kang2026nora}, OFT~\citep{qiu2023oft}, GeoRA~\citep{zhang2026geora}, and full fine-tuning (Full FT). Mechanism experiments additionally use five controls of \method and trained interventions on three backbones (Section~\ref{sec:mechanism}).

\paragraph{Implementation Details.}
We evaluate five models: DeepSeek-R1-Distill-Qwen-1.5B~\citep{guo2025deepseek}, Llama-3.2-3B, Qwen3-4B, Qwen3-8B-Base~\citep{yang2025qwen3}, and Llama-3.1-8B~\citep{grattafiori2024llama}. All methods use GRPO~\citep{shao2024deepseekmath} for 1{,}024 updates. Learning rates are selected on a shared ten-point grid using mean development scores, followed by three matched confirmation seeds. Adapter settings and full training configurations are provided in Appendix~\ref{app:implementation}.

\subsection{Main Results (RQ1)}\label{sec:main}

\method achieves the highest five-backbone mean score in both mathematical and code RLVR (Tables~\ref{tab:main}, \ref{tab:small}, and~\ref{tab:code}).

\begin{table*}[t]
\centering\scriptsize
\setlength{\tabcolsep}{4pt}\renewcommand{\arraystretch}{1.0}
\begin{tabular}{>{\raggedright\arraybackslash}p{\dimexpr0.22\textwidth-2\tabcolsep-\arrayrulewidth\relax}|>{\centering\arraybackslash}p{\dimexpr0.78\textwidth/8-2\tabcolsep\relax}>{\centering\arraybackslash}p{\dimexpr0.78\textwidth/8-2\tabcolsep\relax}>{\centering\arraybackslash}p{\dimexpr0.78\textwidth/8-2\tabcolsep\relax}>{\centering\arraybackslash}p{\dimexpr0.78\textwidth/8-2\tabcolsep\relax}>{\centering\arraybackslash}p{\dimexpr0.78\textwidth/8-2\tabcolsep\relax}>{\centering\arraybackslash}p{\dimexpr0.78\textwidth/8-2\tabcolsep\relax}>{\centering\arraybackslash}p{\dimexpr0.78\textwidth/8-2\tabcolsep\relax}>{\centering\arraybackslash}p{\dimexpr0.78\textwidth/8-2\tabcolsep\relax}}
\thickrule
\rowcolor{tabhead}\textbf{Method} & \textbf{MATH500} & \textbf{AMC23} & \textbf{AIME24} & \textbf{AIME25} & \textbf{Minerva} & \textbf{Olympiad} & \textbf{HMMT25} & \textbf{Avg.} \\
\thickrule
\textbf{\method{} (Ours)} & \textbf{82.0} & \textbf{64.7} & \textbf{29.8} & \textbf{24.2} & \textbf{35.4} & \textbf{29.5} & \textbf{13.7} & \textbf{39.9} \\
\rowcolor{tabhead}\multicolumn{9}{l}{\textit{\textbf{Ablation on constraint placement}}} \\
Moving-frame constraint & 79.9\deltadn{2.1} & 61.4\deltadn{3.3} & \underline{28.8}\deltadn{1.0} & \underline{24.2}\deltadn{0.0} & 32.4\deltadn{3.0} & 27.2\deltadn{2.3} & 12.2\deltadn{1.5} & 38.0\deltadn{1.9} \\
\rowcolor{tabalt}Random fixed frame & 80.5\deltadn{1.5} & 61.2\deltadn{3.5} & 27.6\deltadn{2.1} & 23.3\deltadn{0.9} & 32.2\deltadn{3.2} & 27.3\deltadn{2.2} & 12.8\deltadn{0.9} & 37.9\deltadn{2.0} \\
\rowcolor{tabhead}\multicolumn{9}{l}{\textit{\textbf{Ablation on realization}}} \\
\methodD & \underline{80.9}\deltadn{1.1} & \underline{62.9}\deltadn{1.8} & 28.2\deltadn{1.6} & 23.9\deltadn{0.3} & \underline{33.1}\deltadn{2.3} & \underline{27.8}\deltadn{1.7} & \underline{13.1}\deltadn{0.6} & \underline{38.5}\deltadn{1.4} \\
\rowcolor{tabhead}\multicolumn{9}{l}{\textit{\textbf{Ablation on components}}} \\
w/o reorientation & 80.6\deltadn{1.4} & 61.9\deltadn{2.9} & 27.1\deltadn{2.6} & 23.8\deltadn{0.5} & 32.8\deltadn{2.6} & 26.8\deltadn{2.7} & 12.8\deltadn{0.9} & 38.0\deltadn{1.9} \\
\rowcolor{tabalt}w/o gain anchoring & 80.1\deltadn{1.9} & 61.1\deltadn{3.6} & 26.9\deltadn{2.9} & 23.8\deltadn{0.5} & 32.8\deltadn{2.6} & 27.3\deltadn{2.2} & 12.4\deltadn{1.3} & 37.8\deltadn{2.1} \\
Anchored at init.\ only & 80.1\deltadn{1.9} & 60.6\deltadn{4.1} & 26.4\deltadn{3.3} & 23.8\deltadn{0.4} & 32.2\deltadn{3.2} & 26.4\deltadn{3.2} & 12.4\deltadn{1.3} & 37.4\deltadn{2.5} \\
\thickrule
\end{tabular}
\caption{\textbf{Ablation study on Qwen3-4B with different constraint placements, realizations and components.} Subscripts give the change from \method; the other backbones are in Appendix~\ref{app:stats}.}
\label{tab:ablation}
\end{table*}

\paragraph{Mathematical RLVR.}
\method leads on three backbones, with a five-backbone mean 0.9 percentage points above GeoRA and 1.4 above Full FT. GeoRA leads on Llama-3.2-3B and Qwen3-8B-Base by 0.4 and 0.5 points, respectively. On Qwen3-8B-Base, \method scores higher on MATH500, AMC23, Minerva, and OlympiadBench, while GeoRA is stronger on AIME24, AIME25, and HMMT25. The improvement over LoRA is significant on every backbone ($p<0.001$; Appendix~\ref{app:stats}).

\begin{table}[!htbp]
\centering\small
\setlength{\tabcolsep}{3pt}\renewcommand{\arraystretch}{1.0}
\resizebox{\columnwidth}{!}{%
\begin{tabular}{l|ccccc}
\thickrule
\rowcolor{tabhead}\textbf{Method} & \textbf{DS-1.5B} & \textbf{Llama-3B} & \textbf{Qwen3-4B} & \textbf{Qwen3-8B} & \textbf{Llama-8B} \\
\thickrule
Base & 30.1 & 12.5 & 49.0 & 51.7 & 30.4 \\
\thinrule
\rowcolor{tabalt}Full FT & \underline{31.3}\deltaup{1.2} & 13.8\deltaup{1.3} & \underline{51.2}\deltaup{2.2} & \underline{53.7}\deltaup{2.0} & \underline{31.7}\deltaup{1.3} \\
LoRA & 30.7\deltaup{0.6} & 13.1\deltaup{0.6} & 48.3\deltadn{0.6} & 53.3\deltaup{1.6} & 30.9\deltaup{0.6} \\
\rowcolor{tabalt}OFT & 30.7\deltaup{0.6} & 12.5\deltadn{0.0} & 47.4\deltadn{1.5} & 52.4\deltaup{0.7} & 30.3\deltadn{0.1} \\
rsLoRA & 30.4\deltaup{0.3} & 13.6\deltaup{1.1} & 48.7\deltadn{0.2} & 52.9\deltaup{1.2} & 31.5\deltaup{1.1} \\
\rowcolor{tabalt}DoRA & 31.0\deltaup{0.9} & 13.4\deltaup{0.9} & 48.5\deltadn{0.5} & 52.8\deltaup{1.1} & 31.1\deltaup{0.7} \\
PiSSA & 30.8\deltaup{0.8} & 13.6\deltaup{1.1} & 49.0\deltadn{0.0} & 53.4\deltaup{1.7} & 31.5\deltaup{1.1} \\
\rowcolor{tabalt}MiLoRA & 31.1\deltaup{1.0} & \underline{13.8}\deltaup{1.4} & 49.0\deltaup{0.1} & 53.4\deltaup{1.6} & 31.6\deltaup{1.2} \\
MiSS & 31.1\deltaup{1.0} & 13.8\deltaup{1.3} & 49.1\deltaup{0.1} & 53.5\deltaup{1.8} & 31.3\deltaup{0.9} \\
\rowcolor{tabalt}NoRA & 30.5\deltaup{0.4} & 13.8\deltaup{1.3} & 48.7\deltadn{0.2} & 53.4\deltaup{1.7} & 31.5\deltaup{1.1} \\
GeoRA & 30.6\deltaup{0.6} & 13.6\deltaup{1.1} & 48.6\deltadn{0.4} & 53.4\deltaup{1.7} & 31.2\deltaup{0.8} \\
\thinrule
\rowcolor{tabalt}\textbf{\method{} (Ours)} & \textbf{33.3}\deltaup{3.2} & \textbf{14.9}\deltaup{2.4} & \textbf{51.4}\deltaup{2.4} & \textbf{55.7}\deltaup{4.0} & \textbf{33.5}\deltaup{3.1} \\
\thickrule
\end{tabular}}
\caption{\textbf{Code RLVR.} Mean greedy pass@1 (\%) over LiveCodeBench, HumanEval+, and MBPP+. Subscripts: change from Base; bold/underline: best/second-best. Per-benchmark results: Appendix~\ref{app:stats}.}
\label{tab:code}
\end{table}

\paragraph{Code RLVR.}
\method leads on all five backbones, exceeding the strongest competing adapter by 1.0--2.3 percentage points in average greedy pass@1. Its margin over Full FT is smallest on Qwen3-4B (0.2 points) and largest on Llama-3.1-8B (2.1 points).

\subsection{Constraint Placement (RQ2)}\label{sec:ablation}

We compare unit-gain constraints in the input frame, the moving frame, and a random fixed frame, using task scores and input-frame gain error to evaluate their effects.

\paragraph{Frame Comparison.}
On Qwen3-4B, the input-frame constraint achieves a macro average of 39.9, compared with 38.0 for the moving frame and 37.9 for the random fixed frame (Table~\ref{tab:ablation}). Both controls trail \method by 0.7--2.8 percentage points across the five backbones (Table~\ref{tab:ablation_all}). Fixing the constraint in a random frame therefore does not match the performance of fixing it in the input frame.

\paragraph{Normalization During Training.}
Removing gain anchoring lowers the Qwen3-4B score to 37.8, while applying it only at initialization gives 37.4. These results favour maintaining the input-frame constraint throughout training. Normalization in the moving frame improves over the unnormalized control by at most 0.4 points across backbones, indicating that its placement matters beyond the presence of normalization alone.

\begin{figure*}[!t]
\centering
\includegraphics[width=\textwidth]{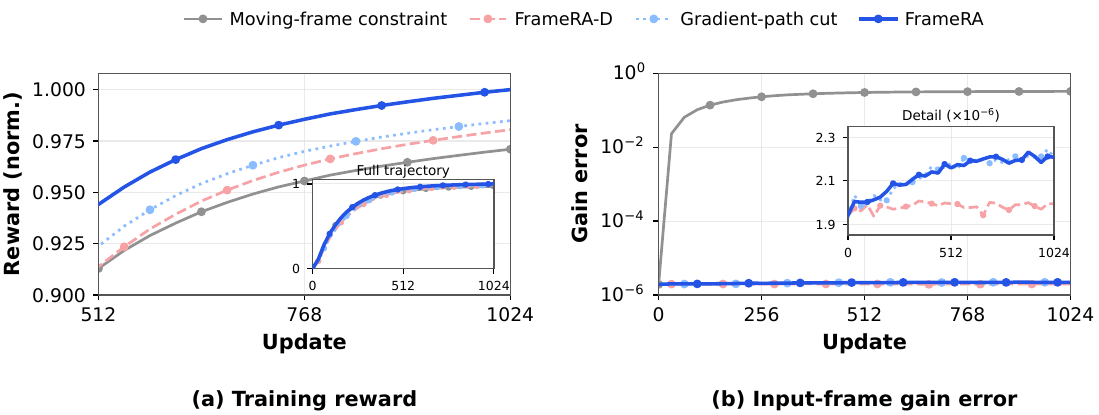}
\caption{Qwen3-4B: (a) training reward, normalized from zero at initialization to one at the final \method update; (b) input-frame gain error (log scale). Insets show the full reward trajectory and gain errors near the normalization floor.}
\label{fig:stability}
\end{figure*}

\paragraph{Training Reward and Gain Error.}
Figure~\ref{fig:stability}(a) shows the normalized training reward on Qwen3-4B for four recipes sharing \method's parameterization. \method achieves the highest reward during later training and at the final update, while the moving-frame constraint finishes with the lowest reward among the four recipes.

\begin{table}[!htbp]
\centering\small
\setlength{\tabcolsep}{4pt}\renewcommand{\arraystretch}{1.05}
\resizebox{\columnwidth}{!}{%
\begin{tabular}{l|cc|cc}
\thickrule
\rowcolor{tabhead} & \multicolumn{2}{c|}{\textbf{DeepSeek-R1-1.5B}} & \multicolumn{2}{c}{\textbf{Llama-3.2-3B}} \\
\rowcolor{tabhead}\textbf{Method} & $\varepsilon_{\rm gain}\downarrow$ & cos$\uparrow$ & $\varepsilon_{\rm gain}\downarrow$ & cos$\uparrow$ \\
\thickrule
Moving-frame constraint & 0.188 & 0.429 & 0.195 & 0.422 \\
\rowcolor{tabalt}Random fixed frame & 1.10 & 0.523 & 1.11 & 0.545 \\
w/o reorientation & $4.1{\times}10^{-5}$ & 0.545 & $4.5{\times}10^{-5}$ & 0.538 \\
\rowcolor{tabalt}\methodD & $4.1{\times}10^{-5}$ & \underline{0.583} & $4.5{\times}10^{-5}$ & \underline{0.593} \\
\thinrule
\textbf{\method{} (Ours)} & $4.1{\times}10^{-5}$ & \textbf{0.603} & $4.4{\times}10^{-5}$ & \textbf{0.607} \\
\thickrule
\end{tabular}}
\caption{\textbf{Geometric mechanism analysis}: input-frame gain error \eqref{eq:gainerr} and task cosine at the end of training.}
\label{tab:diagnostics}
\end{table}

The input-frame gain error measures constraint drift in the frame the layer reads:
\begin{equation}\label{eq:gainerr}
\varepsilon_{\rm gain}=\max_j\big|\diag(\mC^\top\mC)_j-1\big| .
\end{equation}
On Qwen3-4B (Figure~\ref{fig:stability}(b)), the moving-frame constraint's error rises to $10^{-2}$ within 32 updates and saturates near $0.3$, while \method stays at the normalization floor ($2{\times}10^{-6}$) for all 1{,}024 updates. Final checkpoints on DeepSeek-R1-1.5B and Llama-3.2-3B show the same pattern (Table~\ref{tab:diagnostics}): the moving-frame constraint ends near $0.19$ and the random fixed frame near $1.1$, compared with about $4{\times}10^{-5}$ for \method.

\subsection{Gradient Coupling (RQ3)}\label{sec:mechanism}\label{sec:coupled}

\paragraph{Impact of Realization and Components.}
On Qwen3-4B, replacing the coupled realization with \methodD, removing reorientation, and removing gain anchoring lower the macro score by 1.4, 1.9, and 2.1 points, respectively (Table~\ref{tab:ablation}). \method outperforms these variants on all five backbones; its advantage over \methodD is significant on each ($p<0.001$; Table~\ref{tab:contrasts}).

\begin{table}[!htbp]
\centering\scriptsize
\setlength{\tabcolsep}{4pt}\renewcommand{\arraystretch}{1.0}
\begin{tabular}{>{\raggedright\arraybackslash}p{\dimexpr0.30\columnwidth-2\tabcolsep-\arrayrulewidth\relax}|>{\centering\arraybackslash}p{\dimexpr0.70\columnwidth/3-2\tabcolsep\relax}>{\centering\arraybackslash}p{\dimexpr0.70\columnwidth/3-2\tabcolsep\relax}>{\centering\arraybackslash}p{\dimexpr0.70\columnwidth/3-2\tabcolsep\relax}}
\thickrule
\rowcolor{tabhead}\textbf{Backbone} & \textbf{Placement} & \textbf{Realization} & \textbf{Total} \\
\rowcolor{tabhead} & D $-$ M & C $-$ D & C $-$ M \\
\thickrule
DeepSeek-R1-1.5B & +1.36 & +1.39 & +2.76 \\
\rowcolor{tabalt}Llama-3.2-3B & +0.35 & +0.70 & +1.04 \\
Qwen3-4B & +0.53 & +1.35 & +1.89 \\
\rowcolor{tabalt}Qwen3-8B-Base & +0.18 & +1.59 & +1.77 \\
Llama-3.1-8B & +0.49 & +0.73 & +1.21 \\
\thinrule
\rowcolor{tabhead}\textbf{Intervention} & cut $-$ D & random $-$ cut & re-anch. $-$ M \\
DeepSeek-R1-1.5B & $-$16\% & $-$32\% & 101\% \\
\rowcolor{tabalt}Llama-3.2-3B & $-$11\% & $-$18\% & 100\% \\
Qwen3-4B & +14\% & $-$73\% & 99\% \\
\thickrule
\end{tabular}
\caption{\textbf{Realization comparisons and gradient interventions.} Top: macro-score differences (C = \method, D = \methodD, M = moving frame). Bottom: intervention effects as percentages of C $-$ M; random uses a norm-matched direction. Details and intervals: Appendix~\ref{app:stats}.}
\label{tab:decomp}
\end{table}

Re-anchoring the moving-frame adapter recovers 99--101\% of \method's gain over that adapter (Table~\ref{tab:decomp}). Cutting the residual-to-rotation gradient path produces scores close to \methodD, while replacing its gradient with a norm-matched random direction lowers them further.

\begin{figure*}[t]
\centering
\includegraphics[width=\textwidth]{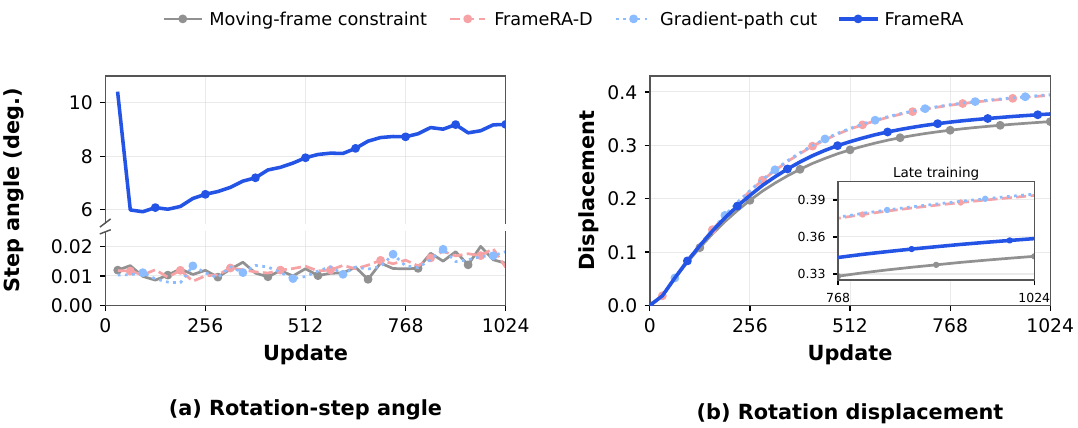}
\caption{Update geometry on Qwen3-4B. (a) Angle between the \method rotation step and the step without the coupled term (the other recipes have no second path). (b) Rotation displacement $\|\mR-\mI\|_F/\sqrt d$.}
\label{fig:geometry}
\end{figure*}

\paragraph{Rotation Updates.}\label{sec:drift}

We next examine the rotation update itself (Figure~\ref{fig:geometry}). First, the residual steers the rotation: the \method step and the step without the coupled term differ by $4$--$6^\circ$ at update 64 and by $8$--$10^\circ$ at the end, so the coupled path changes the direction of each update, not merely its size. Second, displacement follows the gradient path rather than the recipe: \methodD and the cut coincide, the coupled recipes rotate 7--9\% less, and the moving frame rotates least. The recipes thus differ in where the rotation goes rather than in how far. Small rotations nevertheless matter: a displacement of $0.13$ shifts the moving frame's gains by $0.19$ (Table~\ref{tab:diagnostics}), as Proposition~\ref{prop:redistribution} predicts. Since the rotation cannot be relied on to preserve input-frame gains, \method removes exactly the radial component of each rotation update \eqref{eq:radial} rather than restricting the rotation.

\paragraph{Task Alignment.}\label{sec:alignment}
The task cosine measures alignment between the adapter gradient and the task direction on a fixed evaluation batch. \method has the highest alignment ($0.60$--$0.61$), exceeding \methodD ($0.58$--$0.59$) despite their similar gain errors. The moving-frame constraint has lower alignment ($0.42$--$0.43$), while the random fixed frame has larger gain error despite higher alignment ($0.52$--$0.55$). Thus, \method combines input-frame gain control with the strongest task alignment among the tested recipes.

\subsection{Capability Retention and Training Cost (RQ4)}\label{sec:stability}

\paragraph{Out-of-Distribution Performance.}
\method also generalizes favorably to OOD tasks. On both backbones it has the highest OOD average (+1.8 and +1.2 over Base; Full FT loses 0.1 and 1.0), is the strongest on HumanEval, and is among the two strongest on five of the ten remaining OOD cells. These results indicate that constraining the update in the frame the layer reads improves in-domain reasoning while reducing interference with pre-existing capabilities.

\begin{figure}[!htbp]
\centering
\includegraphics[width=\linewidth]{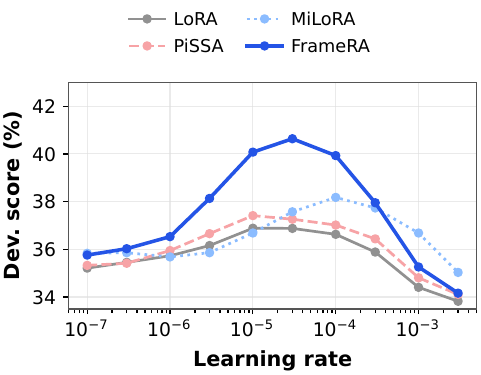}
\caption{Development score across learning rates on Qwen3-4B: \method has the highest optimum and the highest score over two decades.}
\label{fig:lr}
\end{figure}

\paragraph{Hyperparameter Robustness.}
We first evaluate performance under different learning rates on Qwen3-4B in Figure~\ref{fig:lr}. \method has the highest development score of all recipes from $10^{-5}$ to $3{\times}10^{-4}$, and its optimum exceeds the best optimum of the other recipes in the sweep by 2.5 points. In particular, PiSSA and LoRA peak at $10^{-5}$ and MiLoRA at $10^{-4}$, 2.5 points below \method. These results suggest that \method's margin is a property of the parameterization rather than of the tuning; at the common rate $10^{-5}$ it is unchanged (Appendix~\ref{app:stats}). Similar robustness trends are observed on the other backbones and for rank and block width (Appendix~\ref{app:robust}).

\begin{table}[!htbp]
\centering\small
\setlength{\tabcolsep}{4pt}\renewcommand{\arraystretch}{1.05}
\resizebox{\columnwidth}{!}{%
\begin{tabular}{l|ccc}
\thickrule
\rowcolor{tabhead}\textbf{Method} & \textbf{Params (B)} & \textbf{Time (s/it)} & \textbf{VRAM (\%)} \\
\thickrule
Full FT & 3.21 & 106.4 & 89.4 \\
\thinrule
\rowcolor{tabalt}Moving-frame adapter & 0.06\deltadn{98.1\%} & 78.3\deltadn{26.4\%} & 30.5\deltadn{65.9\%} \\
\thinrule
\textbf{\method{} (Ours)} & 0.06\deltadn{98.1\%} & 80.5\deltadn{24.3\%} & 30.5\deltadn{65.9\%} \\
\thickrule
\end{tabular}}
\caption{\textbf{Efficiency comparison between Full FT, the moving-frame adapter and \method} on Llama-3.2-3B. Relative changes compared to Full FT are shown as subscripts.}
\label{tab:cost}
\end{table}

\paragraph{Efficiency.}
Table~\ref{tab:cost} compares the training efficiency of Full FT, the moving-frame adapter and \method. \method trains 1.9\% of the parameters of Full FT, lowering VRAM usage by 66\% and per-update time by 24\%. Relative to the moving-frame adapter, it adds two block products per layer at identical memory, 3\% of the layer's per-update time and 1\% of wall time. The anchoring step has no inference cost after dense export \eqref{eq:export} (Appendix~\ref{app:properties}). Overall, \method improves effectiveness, stability and practical training efficiency.

\section{Conclusion}\label{sec:conclusion}
We introduced \method, a low-rank adapter for RLVR that maintains the normalization constraint in the model's input coordinates. Its coupled parameterization allows the residual's gradient to guide the trainable rotation. Experiments on five models from 1.5B to 8B show that \method achieves the highest average scores on mathematical and code RLVR. Controlled ablations show complementary benefits from input-frame anchoring and residual-to-rotation gradient coupling. Capability retention and dense export further support practical use without additional inference cost.

\clearpage
\section*{Limitations}
Despite its effectiveness, \method has certain limitations. First, the anchoring map runs at every update rather than once at initialization. While it adds no parameters and about 3\% of the per-update time of the moving-frame layer, which rollouts dominate, it introduces two block products per layer compared to the single normalization of standard constrained adapters. Second, our experiments primarily focus on RLVR on mathematics and code with backbones up to 8B parameters. Although \method demonstrates strong performance on these tasks, its generalizability needs to be further validated across larger backbones, agentic settings, and reinforcement learning scenarios beyond verifiable rewards. On-policy distillation approaches---including methods that reconstruct sparse token corrections, extrapolate RL-induced representation changes, use coupled rollouts, or apply uncertainty-aware interventions for multi-turn agents---offer complementary settings for examining adaptation geometry \citep{fang2026cord,li2026teacherdirection,chen2026cordcoupledrolloutsblind,zhang2026uopd}. Future evaluations in agentic settings could consider self-evolving search with source-disjoint feedback~\citep{chen2026falsefrontiers} and embodied instruction following grounded in spatial memory~\citep{jiang2026lism}. The broader role of compact representations in likelihood-free inference, including reconstruction maps for parameter estimation and finite-dimensional representations for posterior density learning~\citep{zhang2025dimension,zhang2026likelihood}, suggests another direction for studying structured learning.

\section*{Ethical Considerations}
\method is a general fine-tuning method and introduces no new data or applications; like any RLVR recipe, it can specialize a model toward any objective with a verifiable reward and inherits the biases of its base model and training corpus. Our experiments use public mathematics and programming data, and we do not foresee risks beyond those of the underlying models and of RLVR training in general.

\paragraph{Use of AI assistants.} An LLM-based assistant was used to help draft and edit the manuscript text from the authors' outline, notes and experimental results, to generate the scripts that format the tables and figures from the result files, and to check reference metadata. The research questions, method, experiments, analyses and conclusions are the authors' own, and the authors reviewed and verified every statement and number in the paper.

\bibliography{references}

\begin{thebibliography}{68}
\providecommand{\natexlab}[1]{#1}

\bibitem[{Austin et~al.(2021)Austin, Odena, Nye, Bosma, Michalewski, Dohan, Jiang, Cai, Terry, Le, and Sutton}]{austin2021program}
Jacob Austin, Augustus Odena, Maxwell Nye, Maarten Bosma, Henryk Michalewski, David Dohan, Ellen Jiang, Carrie Cai, Michael Terry, Quoc Le, and Charles Sutton. 2021.
\newblock \href {https://arxiv.org/abs/2108.07732} {Program synthesis with large language models}.
\newblock \emph{arXiv preprint arXiv:2108.07732}.

\bibitem[{Balunovi{\'c} et~al.(2025)Balunovi{\'c}, Dekoninck, Petrov, Jovanovi{\'c}, and Vechev}]{balunovic2025matharena}
Mislav Balunovi{\'c}, Jasper Dekoninck, Ivo Petrov, Nikola Jovanovi{\'c}, and Martin Vechev. 2025.
\newblock \href {https://arxiv.org/abs/2505.23281} {{MathArena}: Evaluating {LLMs} on uncontaminated math competitions}.
\newblock \emph{arXiv preprint arXiv:2505.23281}.

\bibitem[{Cai et~al.(2025)Cai, Cao, Xu, Yao, Huang, Tan, Zhang, Sun, Liu, and Fang}]{cai2025predictability}
Yuchen Cai, Ding Cao, Xin Xu, Zijun Yao, Yuqing Huang, Zhenyu Tan, Benyi Zhang, Guangzhong Sun, Guiquan Liu, and Junfeng Fang. 2025.
\newblock \href {https://arxiv.org/abs/2510.00553} {On predictability of reinforcement learning dynamics for large language models}.
\newblock \emph{arXiv preprint arXiv:2510.00553}.

\bibitem[{Chen et~al.(2026{\natexlab{a}})Chen, Li, Rao, Wang, Tian, Xie, Meng, Yuan, Wei, Liu, and Yu}]{chen2026cordcoupledrolloutsblind}
Guhan Chen, Bohan Li, Jun Rao, Hejin Wang, Songtao Tian, Yexin Xie, Xiaojun Meng, Peng Yuan, Jiansheng Wei, Xuebo Liu, and Zixiong Yu. 2026{\natexlab{a}}.
\newblock \href {https://arxiv.org/abs/2611.07959} {{CoRD}: Coupled rollouts fill the blind spot of on-policy distillation}.
\newblock \emph{Preprint}, arXiv:2611.07959.

\bibitem[{Chen et~al.(2026{\natexlab{b}})Chen, Yu, Li, Wang, Tian, Xie, Yuan, and Meng}]{chen2026matchedoutcomeparadoxminimaxtopologies}
Guhan Chen, Zixiong Yu, Bohan Li, Hejin Wang, Songtao Tian, Yexin Xie, Peng Yuan, and Xiaojun Meng. 2026{\natexlab{b}}.
\newblock \href {https://arxiv.org/abs/2612.28033} {The matched-outcome paradox: Minimax topologies for credit assignment in verifiable {RL}}.
\newblock \emph{Preprint}, arXiv:2612.28033.

\bibitem[{Chen et~al.(2021)Chen, Tworek, Jun, Yuan, Pinto, Kaplan, Edwards, Burda, Joseph, Brockman et~al.}]{chen2021evaluating}
Mark Chen, Jerry Tworek, Heewoo Jun, Qiming Yuan, Henrique Ponde de~Oliveira Pinto, Jared Kaplan, Harri Edwards, Yuri Burda, Nicholas Joseph, Greg Brockman, et~al. 2021.
\newblock \href {https://arxiv.org/abs/2107.03374} {Evaluating large language models trained on code}.
\newblock \emph{arXiv preprint arXiv:2107.03374}.

\bibitem[{Chen et~al.(2026{\natexlab{c}})Chen, Li, Lu, Lin, Tian, Liu, Tian, Zou, Sun, Chen, Zhang, Du, Li, Shi, and Khamis}]{chen2026falsefrontiers}
Meijia Chen, Hao Li, Zheng Lu, Hongshan Lin, Junbai Tian, Yichen Liu, Zijun Tian, Yufan Zou, Shuhan Sun, Hanxin Chen, Zeyu Zhang, Weizhi Du, Yueting Li, Tianyu Shi, and Alaa Khamis. 2026{\natexlab{c}}.
\newblock \href {https://doi.org/10.48550/arXiv.2609.39102} {{False Frontiers}: Diagnosing and mitigating co-cheating in self-evolving search agents}.
\newblock \emph{arXiv preprint arXiv:2609.39102}.

\bibitem[{Chu et~al.(2025)Chu, Zhai, Yang, Tong, Xie, Schuurmans, Le, Levine, and Ma}]{chu2025sft}
Tianzhe Chu, Yuexiang Zhai, Jihan Yang, Shengbang Tong, Saining Xie, Dale Schuurmans, Quoc~V. Le, Sergey Levine, and Yi~Ma. 2025.
\newblock \href {https://arxiv.org/abs/2501.17161} {{SFT} memorizes, {RL} generalizes: A comparative study of foundation model post-training}.
\newblock \emph{arXiv preprint arXiv:2501.17161}.

\bibitem[{Clark et~al.(2018)Clark, Cowhey, Etzioni, Khot, Sabharwal, Schoenick, and Tafjord}]{clark2018think}
Peter Clark, Isaac Cowhey, Oren Etzioni, Tushar Khot, Ashish Sabharwal, Carissa Schoenick, and Oyvind Tafjord. 2018.
\newblock \href {https://arxiv.org/abs/1803.05457} {Think you have solved question answering? {Try} {ARC}, the {AI2} reasoning challenge}.
\newblock \emph{arXiv preprint arXiv:1803.05457}.

\bibitem[{Cobbe et~al.(2021)Cobbe, Kosaraju, Bavarian, Chen, Jun, Kaiser, Plappert, Tworek, Hilton, Nakano, Hesse, and Schulman}]{cobbe2021training}
Karl Cobbe, Vineet Kosaraju, Mohammad Bavarian, Mark Chen, Heewoo Jun, Lukasz Kaiser, Matthias Plappert, Jerry Tworek, Jacob Hilton, Reiichiro Nakano, Christopher Hesse, and John Schulman. 2021.
\newblock \href {https://arxiv.org/abs/2110.14168} {Training verifiers to solve math word problems}.
\newblock \emph{arXiv preprint arXiv:2110.14168}.

\bibitem[{Cui et~al.(2025)Cui, Yuan, Wang, Wang, Zhang, Chen, Li, He, Fan, Yu, Xu, Chen, Yuan, Chen, Zhang, Lv, Wang, Yao, Han, Peng, Cheng, Liu, Sun, Zhou, and Ding}]{cui2025prime}
Ganqu Cui, Lifan Yuan, Zefan Wang, Hanbin Wang, Yuchen Zhang, Jiacheng Chen, Wendi Li, Bingxiang He, Yuchen Fan, Tianyu Yu, Qixin Xu, Weize Chen, Jiarui Yuan, Huayu Chen, Kaiyan Zhang, Xingtai Lv, Shuo Wang, Yuan Yao, Xu~Han, and 6 others. 2025.
\newblock \href {https://arxiv.org/abs/2502.01456} {Process reinforcement through implicit rewards}.
\newblock \emph{arXiv preprint arXiv:2502.01456}.

\bibitem[{Fang et~al.(2026)Fang, Chen, Yang, Hu, {Jiayi}, Wang, Zhang, and Wu}]{fang2026cord}
Shaoke Fang, Meijia Chen, Lingzhi Yang, Saisai Hu, {Jiayi}, Chao Wang, Xander Zhang, and Wenfei Wu. 2026.
\newblock \href {https://openreview.net/forum?id=JHUnaQnSCq} {{CoRD}: On-policy distillation via correction reconstruction}.
\newblock OpenReview.
\newblock Accepted at {ICLR} 2027.

\bibitem[{Grattafiori et~al.(2024)Grattafiori, Dubey, Jauhri, Pandey, Kadian, Al-Dahle, Letman, Mathur, Schelten, Vaughan et~al.}]{grattafiori2024llama}
Aaron Grattafiori, Abhimanyu Dubey, Abhinav Jauhri, Abhinav Pandey, Abhishek Kadian, Ahmad Al-Dahle, Aiesha Letman, Akhil Mathur, Alan Schelten, Alex Vaughan, et~al. 2024.
\newblock \href {https://arxiv.org/abs/2407.21783} {The {Llama} 3 herd of models}.
\newblock \emph{arXiv preprint arXiv:2407.21783}.

\bibitem[{Guo et~al.(2025)Guo, Yang, Zhang, Song, Wang, Zhu, Xu, Zhang, Ma, Bi et~al.}]{guo2025deepseek}
Daya Guo, Dejian Yang, Haowei Zhang, Junxiao Song, Peiyi Wang, Qihao Zhu, Runxin Xu, Ruoyu Zhang, Shirong Ma, Xiao Bi, et~al. 2025.
\newblock \href {https://doi.org/10.1038/s41586-025-09422-z} {{DeepSeek-R1} incentivizes reasoning in {LLMs} through reinforcement learning}.
\newblock \emph{Nature}, 645:633--638.

\bibitem[{Han et~al.(2024)Han, Gao, Liu, Zhang, and Zhang}]{han2024peft}
Zeyu Han, Chao Gao, Jinyang Liu, Jeff Zhang, and Sai~Qian Zhang. 2024.
\newblock \href {https://arxiv.org/abs/2403.14608} {Parameter-efficient fine-tuning for large models: A comprehensive survey}.
\newblock \emph{Transactions on Machine Learning Research}.

\bibitem[{He et~al.(2024)He, Luo, Bai, Hu, Thai, Shen, Hu, Han, Huang, Zhang, Liu, Qi, Liu, and Sun}]{he2024olympiadbench}
Chaoqun He, Renjie Luo, Yuzhuo Bai, Shengding Hu, Zhen~Leng Thai, Junhao Shen, Jinyi Hu, Xu~Han, Yujie Huang, Yuxiang Zhang, Jie Liu, Lei Qi, Zhiyuan Liu, and Maosong Sun. 2024.
\newblock \href {https://doi.org/10.18653/v1/2024.acl-long.211} {{OlympiadBench}: A challenging benchmark for promoting {AGI} with olympiad-level bilingual multimodal scientific problems}.
\newblock In \emph{Proceedings of the 62nd Annual Meeting of the Association for Computational Linguistics (Volume 1: Long Papers)}, pages 3828--3850. Association for Computational Linguistics.

\bibitem[{Hendrycks et~al.(2021)Hendrycks, Burns, Kadavath, Arora, Basart, Tang, Song, and Steinhardt}]{hendrycks2021math}
Dan Hendrycks, Collin Burns, Saurav Kadavath, Akul Arora, Steven Basart, Eric Tang, Dawn Song, and Jacob Steinhardt. 2021.
\newblock \href {https://arxiv.org/abs/2103.03874} {Measuring mathematical problem solving with the {MATH} dataset}.
\newblock In \emph{Proceedings of the Neural Information Processing Systems Track on Datasets and Benchmarks}.

\bibitem[{Hu et~al.(2022)Hu, Shen, Wallis, Allen-Zhu, Li, Wang, Wang, and Chen}]{hu2021lora}
Edward~J. Hu, Yelong Shen, Phillip Wallis, Zeyuan Allen-Zhu, Yuanzhi Li, Shean Wang, Lu~Wang, and Weizhu Chen. 2022.
\newblock \href {https://arxiv.org/abs/2106.09685} {{LoRA}: Low-rank adaptation of large language models}.
\newblock In \emph{International Conference on Learning Representations}.

\bibitem[{Hu et~al.(2025)Hu, Zhang, Han, Jiang, Zhang, and Shum}]{hu2025orz}
Jingcheng Hu, Yinmin Zhang, Qi~Han, Daxin Jiang, Xiangyu Zhang, and Heung-Yeung Shum. 2025.
\newblock \href {https://arxiv.org/abs/2503.24290} {{Open-Reasoner-Zero}: An open source approach to scaling up reinforcement learning on the base model}.
\newblock \emph{arXiv preprint arXiv:2503.24290}.

\bibitem[{Jain et~al.(2025)Jain, Han, Gu, Li, Yan, Zhang, Wang, Solar-Lezama, Sen, and Stoica}]{jain2024livecodebench}
Naman Jain, King Han, Alex Gu, Wen-Ding Li, Fanjia Yan, Tianjun Zhang, Sida Wang, Armando Solar-Lezama, Koushik Sen, and Ion Stoica. 2025.
\newblock \href {https://arxiv.org/abs/2403.07974} {{LiveCodeBench}: Holistic and contamination free evaluation of large language models for code}.
\newblock In \emph{International Conference on Learning Representations}.

\bibitem[{Jiang et~al.(2026)Jiang, Zhang, Chen, Hu, Huang, Long, Zhang, and Zhang}]{jiang2026lism}
Wen Jiang, Meimei Zhang, Meijia Chen, Saisai Hu, Zexu Huang, Nyutian Long, Haoliang Zhang, and Xander Zhang. 2026.
\newblock \href {https://arxiv.org/abs/2612.08462} {Remember where it was: Language-indexed spatial memory for embodied instruction following}.
\newblock \emph{arXiv preprint arXiv:2612.08462}.
\newblock Accepted at {AAAI} 2027.

\bibitem[{Jin et~al.(2025{\natexlab{a}})Jin, Luan, Ni, Lyu, Rabusseau, Rabbany, Precup, and Hamdaqa}]{jin2025heals}
Hangzhan Jin, Sitao Luan, Tianwei Ni, Sicheng Lyu, Guillaume Rabusseau, Reihaneh Rabbany, Doina Precup, and Mohammad Hamdaqa. 2025{\natexlab{a}}.
\newblock \href {https://arxiv.org/abs/2509.12235} {{RL} fine-tuning heals {OOD} forgetting in {SFT}}.
\newblock \emph{arXiv preprint arXiv:2509.12235}.

\bibitem[{Jin et~al.(2025{\natexlab{b}})Jin, Lv, Wu, and Hamdaqa}]{jin2025panacea}
Hangzhan Jin, Sicheng Lv, Sifan Wu, and Mohammad Hamdaqa. 2025{\natexlab{b}}.
\newblock \href {https://arxiv.org/abs/2508.16546} {{RL} is neither a panacea nor a mirage: Understanding supervised vs.\ reinforcement learning fine-tuning for {LLMs}}.
\newblock \emph{arXiv preprint arXiv:2508.16546}.

\bibitem[{Kalajdzievski(2023)}]{kalajdzievski2023rslora}
Damjan Kalajdzievski. 2023.
\newblock \href {https://arxiv.org/abs/2312.03732} {A rank stabilization scaling factor for fine-tuning with {LoRA}}.
\newblock \emph{arXiv preprint arXiv:2312.03732}.

\bibitem[{Kang and Yin(2026)}]{kang2026miss}
Jiale Kang and Qingyu Yin. 2026.
\newblock \href {https://arxiv.org/abs/2409.15371} {{MiSS}: Revisiting the trade-off in {LoRA} with an efficient shard-sharing structure}.
\newblock In \emph{International Conference on Learning Representations}.

\bibitem[{Kang et~al.(2026)Kang, Yue, Zhan, Huang, and Liu}]{kang2026nora}
Jiale Kang, Ziyin Yue, Zheng Zhan, Yangyi Huang, and Weiyang Liu. 2026.
\newblock \href {https://arxiv.org/abs/2608.31036} {Normalized low-rank adaptation}.
\newblock \emph{arXiv preprint arXiv:2608.31036}.

\bibitem[{Lewkowycz et~al.(2022)Lewkowycz, Andreassen, Dohan, Dyer, Michalewski, Ramasesh, Slone, Anil, Schlag, Gutman-Solo, Wu, Neyshabur, Gur-Ari, and Misra}]{lewkowycz2022solving}
Aitor Lewkowycz, Anders Andreassen, David Dohan, Ethan Dyer, Henryk Michalewski, Vinay Ramasesh, Ambrose Slone, Cem Anil, Imanol Schlag, Theo Gutman-Solo, Yuhuai Wu, Behnam Neyshabur, Guy Gur-Ari, and Vedant Misra. 2022.
\newblock \href {https://arxiv.org/abs/2206.14858} {Solving quantitative reasoning problems with language models}.
\newblock In \emph{Advances in Neural Information Processing Systems}, volume~35.

\bibitem[{Li et~al.(2026)Li, Chen, Ren, Li, Tian, Huang, and Wang}]{li2026teacherdirection}
Hao Li, MeiJia Chen, Weijie Ren, Donghan Li, Zijun Tian, Jingchun Huang, and Naibo Wang. 2026.
\newblock \href {https://doi.org/10.48550/arXiv.2609.36484} {The teacher is a direction, not a destination: Extrapolating {RL}-induced representation residuals in on-policy distillation}.
\newblock \emph{arXiv preprint arXiv:2609.36484}.

\bibitem[{Li et~al.(2024)Li, Beeching, Tunstall, Lipkin, Soletskyi, Huang, Rasul, Yu, Jiang, Shen, Qin, Dong, Zhou, Fleureau, Lample, and Polu}]{li2024numinamath}
Jia Li, Edward Beeching, Lewis Tunstall, Ben Lipkin, Roman Soletskyi, Shengyi~Costa Huang, Kashif Rasul, Longhui Yu, Albert Jiang, Ziju Shen, Zihan Qin, Bin Dong, Li~Zhou, Yann Fleureau, Guillaume Lample, and Stanislas Polu. 2024.
\newblock \href {https://huggingface.co/datasets/AI-MO/NuminaMath-CoT} {{NuminaMath}: The largest public dataset in {AI4Maths} with 860k pairs of competition math problems and solutions}.
\newblock Hugging Face repository, Numina.

\bibitem[{Li et~al.(2027)Li, Yang, Zhang, Hao, Zhang, Sha, Zhou, Cao, and Ma}]{li2027critic}
Xinjin Li, Yuanzhe Yang, Yuhan Zhang, Ran Hao, Haibing Zhang, Ziqi Sha, Yeyang Zhou, Jinghan Cao, and Yu~Ma. 2027.
\newblock {CRITIC}: Rubric-conditioned essay scoring via score-blind distillation and channel-wise adapters.
\newblock In \emph{Artificial Neural Networks and Machine Learning -- ICANN 2026}, pages 207--217. Springer Nature Switzerland.

\bibitem[{Lightman et~al.(2024)Lightman, Kosaraju, Burda, Edwards, Baker, Lee, Leike, Schulman, Sutskever, and Cobbe}]{lightman2024let}
Hunter Lightman, Vineet Kosaraju, Yuri Burda, Harrison Edwards, Bowen Baker, Teddy Lee, Jan Leike, John Schulman, Ilya Sutskever, and Karl Cobbe. 2024.
\newblock \href {https://arxiv.org/abs/2305.20050} {Let's verify step by step}.
\newblock In \emph{International Conference on Learning Representations}.

\bibitem[{Liu et~al.(2023)Liu, Xia, Wang, and Zhang}]{liu2023evalplus}
Jiawei Liu, Chunqiu~Steven Xia, Yuyao Wang, and Lingming Zhang. 2023.
\newblock \href {https://arxiv.org/abs/2305.01210} {Is your code generated by {ChatGPT} really correct? {Rigorous} evaluation of large language models for code generation}.
\newblock In \emph{Advances in Neural Information Processing Systems}, volume~36.

\bibitem[{Liu et~al.(2025)Liu, Diao, Lu, Hu, Dong, Choi, Kautz, and Dong}]{liu2025prorl}
Mingjie Liu, Shizhe Diao, Ximing Lu, Jian Hu, Xin Dong, Yejin Choi, Jan Kautz, and Yi~Dong. 2025.
\newblock \href {https://arxiv.org/abs/2505.24864} {{ProRL}: Prolonged reinforcement learning expands reasoning boundaries in large language models}.
\newblock \emph{arXiv preprint arXiv:2505.24864}.

\bibitem[{Liu et~al.(2024{\natexlab{a}})Liu, Wang, Yin, Molchanov, Wang, Cheng, and Chen}]{liu2024dora}
Shih-Yang Liu, Chien-Yi Wang, Hongxu Yin, Pavlo Molchanov, Yu-Chiang~Frank Wang, Kwang-Ting Cheng, and Min-Hung Chen. 2024{\natexlab{a}}.
\newblock \href {https://arxiv.org/abs/2402.09353} {{DoRA}: Weight-decomposed low-rank adaptation}.
\newblock In \emph{International Conference on Machine Learning}.

\bibitem[{Liu et~al.(2024{\natexlab{b}})Liu, Qiu, Feng, Xiu, Xue, Yu, Feng, Liu, Heo, Peng, Wen, Black, Weller, and Sch{\"o}lkopf}]{liu2024boft}
Weiyang Liu, Zeju Qiu, Yao Feng, Yuliang Xiu, Yuxuan Xue, Longhui Yu, Haiwen Feng, Zhen Liu, Juyeon Heo, Songyou Peng, Yandong Wen, Michael~J. Black, Adrian Weller, and Bernhard Sch{\"o}lkopf. 2024{\natexlab{b}}.
\newblock \href {https://arxiv.org/abs/2311.06243} {Parameter-efficient orthogonal finetuning via butterfly factorization}.
\newblock In \emph{International Conference on Learning Representations}.

\bibitem[{Loshchilov and Hutter(2019)}]{loshchilov2019adamw}
Ilya Loshchilov and Frank Hutter. 2019.
\newblock \href {https://arxiv.org/abs/1711.05101} {Decoupled weight decay regularization}.
\newblock In \emph{International Conference on Learning Representations}.

\bibitem[{Meng et~al.(2024)Meng, Wang, and Zhang}]{meng2024pissa}
Fanxu Meng, Zhaohui Wang, and Muhan Zhang. 2024.
\newblock \href {https://arxiv.org/abs/2404.02948} {{PiSSA}: Principal singular values and singular vectors adaptation of large language models}.
\newblock In \emph{Advances in Neural Information Processing Systems}, volume~37.

\bibitem[{Mukherjee et~al.(2025)Mukherjee, Yuan, Hakkani-Tur, and Peng}]{mukherjee2025small}
Sagnik Mukherjee, Lifan Yuan, Dilek Hakkani-Tur, and Hao Peng. 2025.
\newblock \href {https://arxiv.org/abs/2505.11711} {Reinforcement learning finetunes small subnetworks in large language models}.
\newblock \emph{arXiv preprint arXiv:2505.11711}.

\bibitem[{Nguyen et~al.(2025)Nguyen, La, Nguyen, Chawla, Nguyen, and Doan}]{nguyen2025paradox}
Phuc~Minh Nguyen, Chinh~D. La, Duy M.~H. Nguyen, Nitesh~V. Chawla, Binh~T. Nguyen, and Khoa~D. Doan. 2025.
\newblock \href {https://arxiv.org/abs/2510.02230} {The reasoning boundary paradox: How reinforcement learning constrains language models}.
\newblock \emph{arXiv preprint arXiv:2510.02230}.

\bibitem[{Qiu et~al.(2023)Qiu, Liu, Feng, Xue, Feng, Liu, Zhang, Weller, and Sch{\"o}lkopf}]{qiu2023oft}
Zeju Qiu, Weiyang Liu, Haiwen Feng, Yuxuan Xue, Yao Feng, Zhen Liu, Dan Zhang, Adrian Weller, and Bernhard Sch{\"o}lkopf. 2023.
\newblock \href {https://arxiv.org/abs/2306.07280} {Controlling text-to-image diffusion by orthogonal finetuning}.
\newblock In \emph{Advances in Neural Information Processing Systems}, volume~36.

\bibitem[{Qiu et~al.(2025)Qiu, Liu, Weller, and Sch{\"o}lkopf}]{qiu2025oftv2}
Zeju Qiu, Weiyang Liu, Adrian Weller, and Bernhard Sch{\"o}lkopf. 2025.
\newblock \href {https://doi.org/10.18653/v1/2025.emnlp-main.1627} {Orthogonal finetuning made scalable}.
\newblock In \emph{Proceedings of the 2025 Conference on Empirical Methods in Natural Language Processing}, pages 31934--31951. Association for Computational Linguistics.

\bibitem[{Rao et~al.(2026{\natexlab{a}})Rao, Liu, Deng, Lin, Yu, Wei, Meng, and Zhang}]{rao-etal-2026-dynamic}
Jun Rao, Xuebo Liu, Hexuan Deng, Zepeng Lin, Zixiong Yu, Jiansheng Wei, Xiaojun Meng, and Min Zhang. 2026{\natexlab{a}}.
\newblock \href {https://doi.org/10.18653/v1/2026.findings-acl.1412} {Dynamic sampling that adapts: Self-aware iterative data persistent optimization for mathematical reasoning}.
\newblock In \emph{Findings of the {A}ssociation for {C}omputational {L}inguistics: {ACL} 2026}, pages 28337--28350, San Diego, California, United States. Association for Computational Linguistics.

\bibitem[{Rao et~al.(2026{\natexlab{b}})Rao, Yu, Liu, Chen, Li, Wang, Wei, Meng, and Zhang}]{rao-etal-2026-mining}
Jun Rao, Zixiong Yu, Xuebo Liu, Guhan Chen, Jing Li, Hejin Wang, Jiansheng Wei, Xiaojun Meng, and Min Zhang. 2026{\natexlab{b}}.
\newblock \href {https://doi.org/10.18653/2026.findings-emnlp.1097} {Mining or synthesis? rethinking exploration efficiency in iterative alignment of mathematical reasoning}.
\newblock In \emph{Findings of the {A}ssociation for {C}omputational {L}inguistics: {EMNLP} 2026}, pages 23206--23229, Budapest, Hungary. Association for Computational Linguistics.

\bibitem[{Rein et~al.(2024)Rein, Hou, Stickland, Petty, Pang, Dirani, Michael, and Bowman}]{rein2024gpqa}
David Rein, Betty~Li Hou, Asa~Cooper Stickland, Jackson Petty, Richard~Yuanzhe Pang, Julien Dirani, Julian Michael, and Samuel~R. Bowman. 2024.
\newblock \href {https://arxiv.org/abs/2311.12022} {{GPQA}: A graduate-level {Google}-proof {Q\&A} benchmark}.
\newblock In \emph{First Conference on Language Modeling}.

\bibitem[{Salimans and Kingma(2016)}]{salimans2016weight}
Tim Salimans and Diederik~P. Kingma. 2016.
\newblock \href {https://arxiv.org/abs/1602.07868} {Weight normalization: A simple reparameterization to accelerate training of deep neural networks}.
\newblock In \emph{Advances in Neural Information Processing Systems}, volume~29.

\bibitem[{Schulman and {Thinking Machines Lab}(2025)}]{schulman2025lora}
John Schulman and {Thinking Machines Lab}. 2025.
\newblock \href {https://doi.org/10.64434/tml.20250929} {{LoRA} without regret}.
\newblock \emph{Thinking Machines Lab: Connectionism}.

\bibitem[{Shao et~al.(2024)Shao, Wang, Zhu, Xu, Song, Bi, Zhang, Zhang, Li, Wu, and Guo}]{shao2024deepseekmath}
Zhihong Shao, Peiyi Wang, Qihao Zhu, Runxin Xu, Junxiao Song, Xiao Bi, Haowei Zhang, Mingchuan Zhang, Y.~K. Li, Y.~Wu, and Daya Guo. 2024.
\newblock \href {https://arxiv.org/abs/2402.03300} {{DeepSeekMath}: Pushing the limits of mathematical reasoning in open language models}.
\newblock \emph{arXiv preprint arXiv:2402.03300}.

\bibitem[{Shenfeld et~al.(2025)Shenfeld, Pari, and Agrawal}]{shenfeld2025razor}
Idan Shenfeld, Jyothish Pari, and Pulkit Agrawal. 2025.
\newblock \href {https://arxiv.org/abs/2509.04259} {{RL}'s razor: Why online reinforcement learning forgets less}.
\newblock \emph{arXiv preprint arXiv:2509.04259}.

\bibitem[{Sun et~al.(2024)Sun, Chen, Kolter, and Liu}]{sun2024massive}
Mingjie Sun, Xinlei Chen, J.~Zico Kolter, and Zhuang Liu. 2024.
\newblock \href {https://arxiv.org/abs/2402.17762} {Massive activations in large language models}.
\newblock In \emph{First Conference on Language Modeling}.

\bibitem[{Wang et~al.(2025)Wang, Li, Wang, Chen, and Chen}]{wang2025milora}
Hanqing Wang, Yixia Li, Shuo Wang, Guanhua Chen, and Yun Chen. 2025.
\newblock \href {https://doi.org/10.18653/v1/2025.naacl-long.248} {{MiLoRA}: Harnessing minor singular components for parameter-efficient {LLM} finetuning}.
\newblock In \emph{Proceedings of the 2025 Conference of the Nations of the Americas Chapter of the Association for Computational Linguistics: Human Language Technologies (Volume 1: Long Papers)}, pages 4823--4836. Association for Computational Linguistics.

\bibitem[{Wang et~al.(2026)Wang, Asilis, Akg{\"u}l, Bilgin, Liu, and Neiswanger}]{wang2025tinatinyreasoningmodels}
Shangshang Wang, Julian Asilis, {\"O}mer~Faruk Akg{\"u}l, Enes~Burak Bilgin, Ollie Liu, and Willie Neiswanger. 2026.
\newblock \href {https://arxiv.org/abs/2504.15777} {Tina: Tiny reasoning models via {LoRA}}.
\newblock In \emph{International Conference on Learning Representations}.

\bibitem[{Wang et~al.(2024)Wang, Ma, Zhang, Ni, Chandra, Guo, Ren, Arulraj, He, Jiang, Li, Ku, Wang, Zhuang, Fan, Yue, and Chen}]{wang2024mmlupro}
Yubo Wang, Xueguang Ma, Ge~Zhang, Yuansheng Ni, Abhranil Chandra, Shiguang Guo, Weiming Ren, Aaran Arulraj, Xuan He, Ziyan Jiang, Tianle Li, Max Ku, Kai Wang, Alex Zhuang, Rongqi Fan, Xiang Yue, and Wenhu Chen. 2024.
\newblock \href {https://arxiv.org/abs/2406.01574} {{MMLU-Pro}: A more robust and challenging multi-task language understanding benchmark}.
\newblock In \emph{Advances in Neural Information Processing Systems (Datasets and Benchmarks Track)}, volume~37.

\bibitem[{Wu et~al.(2025)Wu, Xuan, Lu, Liu, Dong, Harchaoui, and Choi}]{wu2025leash}
Fang Wu, Weihao Xuan, Ximing Lu, Mingjie Liu, Yi~Dong, Zaid Harchaoui, and Yejin Choi. 2025.
\newblock \href {https://arxiv.org/abs/2507.14843} {The invisible leash: Why {RLVR} may or may not escape its origin}.
\newblock \emph{arXiv preprint arXiv:2507.14843}.

\bibitem[{Xu et~al.(2023)Xu, Xie, Qin, Tao, and Wang}]{xu2023peft}
Lingling Xu, Haoran Xie, Si-Zhao~Joe Qin, Xiaohui Tao, and Fu~Lee Wang. 2023.
\newblock \href {https://arxiv.org/abs/2312.12148} {Parameter-efficient fine-tuning methods for pretrained language models: A critical review and assessment}.
\newblock \emph{arXiv preprint arXiv:2312.12148}.

\bibitem[{Yang et~al.(2025)Yang, Li, Yang, Zhang, Hui, Zheng, Yu, Gao, Huang, Lv et~al.}]{yang2025qwen3}
An~Yang, Anfeng Li, Baosong Yang, Beichen Zhang, Binyuan Hui, Bo~Zheng, Bowen Yu, Chang Gao, Chengen Huang, Chenxu Lv, et~al. 2025.
\newblock \href {https://arxiv.org/abs/2505.09388} {{Qwen3} technical report}.
\newblock \emph{arXiv preprint arXiv:2505.09388}.

\bibitem[{Yin et~al.(2025)Yin, Wu, Shen, Li, Wang, Li, Leong, Kang, and Gu}]{yin2025evaluatingparameterefficientmethods}
Qingyu Yin, Yulun Wu, Zhennan Shen, Sunbowen Li, Zhilin Wang, Yanshu Li, Chak~Tou Leong, Jiale Kang, and Jinjin Gu. 2025.
\newblock \href {https://arxiv.org/abs/2512.23165} {Evaluating parameter efficient methods for {RLVR}}.
\newblock \emph{arXiv preprint arXiv:2512.23165}.

\bibitem[{Yu et~al.(2025)Yu, Zhang, Zhu, Yuan, Zuo, Yue, Dai, Fan, Liu, Liu et~al.}]{yu2025dapo}
Qiying Yu, Zheng Zhang, Ruofei Zhu, Yufeng Yuan, Xiaochen Zuo, Yu~Yue, Weinan Dai, Tiantian Fan, Gaohong Liu, Lingjun Liu, et~al. 2025.
\newblock \href {https://arxiv.org/abs/2503.14476} {{DAPO}: An open-source {LLM} reinforcement learning system at scale}.
\newblock \emph{arXiv preprint arXiv:2503.14476}.

\bibitem[{Yue et~al.(2025)Yue, Chen, Lu, Zhao, Wang, Yue, Song, and Huang}]{yue2025does}
Yang Yue, Zhiqi Chen, Rui Lu, Andrew Zhao, Zhaokai Wang, Yang Yue, Shiji Song, and Gao Huang. 2025.
\newblock \href {https://arxiv.org/abs/2504.13837} {Does reinforcement learning really incentivize reasoning capacity in {LLMs} beyond the base model?}
\newblock \emph{arXiv preprint arXiv:2504.13837}.

\bibitem[{Zellers et~al.(2019)Zellers, Holtzman, Bisk, Farhadi, and Choi}]{zellers2019hellaswag}
Rowan Zellers, Ari Holtzman, Yonatan Bisk, Ali Farhadi, and Yejin Choi. 2019.
\newblock \href {https://doi.org/10.18653/v1/P19-1472} {{HellaSwag}: Can a machine really finish your sentence?}
\newblock In \emph{Proceedings of the 57th Annual Meeting of the Association for Computational Linguistics}, pages 4791--4800. Association for Computational Linguistics.

\bibitem[{Zhang and Sennrich(2019)}]{zhang2019rmsnorm}
Biao Zhang and Rico Sennrich. 2019.
\newblock \href {https://arxiv.org/abs/1910.07467} {Root mean square layer normalization}.
\newblock In \emph{Advances in Neural Information Processing Systems}, volume~32.

\bibitem[{Zhang et~al.(2026{\natexlab{a}})Zhang, Shi, Li, Xu, Gao, Hao, and He}]{zhang2026geora}
Jiaying Zhang, Lei Shi, Jiguo Li, Jun Xu, Jiuchong Gao, Jinghua Hao, and Renqing He. 2026{\natexlab{a}}.
\newblock \href {https://doi.org/10.18653/v1/2026.acl-long.1110} {{GeoRA}: Geometry-aware low-rank adaptation for {RLVR}}.
\newblock In \emph{Proceedings of the 64th Annual Meeting of the Association for Computational Linguistics (Volume 1: Long Papers)}, pages 24207--24221, San Diego, California, United States. Association for Computational Linguistics.

\bibitem[{Zhang and Chkrebtii(2026)}]{zhang2026likelihood}
Rui Zhang and Oksana~A. Chkrebtii. 2026.
\newblock \href {https://doi.org/10.1615/JMachLearnModelComput.2026068828} {Likelihood-free posterior density learning for uncertainty quantification in inference problems}.
\newblock \emph{Journal of Machine Learning for Modeling and Computing}, 7(4):139--155.

\bibitem[{Zhang et~al.(2025)Zhang, Chkrebtii, and Xiu}]{zhang2025dimension}
Rui Zhang, Oksana~A. Chkrebtii, and Dongbin Xiu. 2025.
\newblock \href {https://doi.org/10.1615/JMachLearnModelComput.2025060234} {Dimension-reduced reconstruction map learning for parameter estimation in likelihood-free inference problems}.
\newblock \emph{Journal of Machine Learning for Modeling and Computing}, 6(4):29--50.

\bibitem[{Zhang et~al.(2026{\natexlab{b}})Zhang, Xu, Du, Zhang, and Cai}]{zhang2026uopd}
Wenbo Zhang, Pengcheng Xu, Weizhi Du, Jing Zhang, and Hengrui Cai. 2026{\natexlab{b}}.
\newblock {UOPD}: Uncertainty-aware intervention for on-policy distillation of multi-turn agents.
\newblock \emph{arXiv preprint arXiv:2609.34036}.

\bibitem[{Zhang et~al.(2026{\natexlab{c}})Zhang, Xiang, Sun, Zhang, Liu, and Fang}]{zhang2026whoselects}
Yike Zhang, Zuodong Xiang, Yu~Sun, Simon Zhang, Jack Liu, and Yizirui Fang. 2026{\natexlab{c}}.
\newblock \href {https://arxiv.org/abs/2612.20458} {Who selects? covert policy steering through rollout selection in decentralized {GRPO}}.
\newblock \emph{Preprint}, arXiv:2612.20458.

\bibitem[{Zhao et~al.(2025)Zhao, Meterez, Kakade, Pehlevan, Jelassi, and Malach}]{zhao2025echo}
Rosie Zhao, Alexandru Meterez, Sham Kakade, Cengiz Pehlevan, Samy Jelassi, and Eran Malach. 2025.
\newblock \href {https://arxiv.org/abs/2504.07912} {Echo chamber: {RL} post-training amplifies behaviors learned in pretraining}.
\newblock \emph{arXiv preprint arXiv:2504.07912}.

\bibitem[{Zhou et~al.(2023)Zhou, Lu, Mishra, Brahma, Basu, Luan, Zhou, and Hou}]{zhou2023ifeval}
Jeffrey Zhou, Tianjian Lu, Swaroop Mishra, Siddhartha Brahma, Sujoy Basu, Yi~Luan, Denny Zhou, and Le~Hou. 2023.
\newblock \href {https://arxiv.org/abs/2311.07911} {Instruction-following evaluation for large language models}.
\newblock \emph{arXiv preprint arXiv:2311.07911}.

\bibitem[{Zhu et~al.(2025)Zhu, Zhang, Huang, Su, Liu, Zhao, Fedorov, Pirsiavash, Sha, Lee, Pan, Wang, Tian, and Tai}]{zhu2025principals}
Hanqing Zhu, Zhenyu Zhang, Hanxian Huang, DiJia Su, Zechun Liu, Jiawei Zhao, Igor Fedorov, Hamed Pirsiavash, Zhizhou Sha, Jinwon Lee, David~Z. Pan, Zhangyang Wang, Yuandong Tian, and Kai~Sheng Tai. 2025.
\newblock \href {https://arxiv.org/abs/2511.08567} {The path not taken: {RLVR} provably learns off the principals}.
\newblock \emph{arXiv preprint arXiv:2511.08567}.

\end{thebibliography}

\appendix

\section{Algorithm}\label{app:algorithm}
Algorithm~\ref{alg:frame} lists one training step of \method and the dense export. Line~2 builds the block-orthogonal rotation of \S\ref{sec:layer}; line~3 is the anchoring map \eqref{eq:anchor}, which computes the effective projection $\mC_{\rm anc}$ in the input frame and returns it to the stored factor $\mF$; line~4 is the forward pass \eqref{eq:forward}, with the core \eqref{eq:core} written as $\mU\mR^\top$; line~5 is the backward pass, whose rotation gradient is \eqref{eq:coupling}; line~6 is the dense export \eqref{eq:export}.
\begin{algorithm}[t]
\caption{\method training step and dense export}
\label{alg:frame}
\begin{algorithmic}[1]
\REQUIRE Frozen $\mW_0$; trainable $\mA$, $\mB$, $\vm$ and skew parameters $\{\mS_k\}$; input $\vx$; scale $s$; floor $\epsilon$.
\ENSURE Output $\vh$; exported dense weight $\mW_{\rm eff}$.
\STATE \textbf{Phase 1: Rotation.} $\mR_k\leftarrow(\mI-\mS_k)(\mI+\mS_k)^{-1}$ for every block $k$; $\mR\leftarrow\mathrm{blockdiag}(\mR_k)$ (\S\ref{sec:layer}).
\STATE \textbf{Phase 2: Project--normalize--return.} $\mZ\leftarrow\mA\mR^\top$; $\mC_{\rm anc}\leftarrow\Nr(\mZ)$ with $\Nr(\vz)=\vz/(\|\vz\|_2+\epsilon)$; $\mF\leftarrow\mC_{\rm anc}\mR$ (Eq.~\eqref{eq:anchor}).
\STATE \textbf{Phase 3: Forward.} $\mU\leftarrow\mW_0+s\,\mB\mF$; $\vh\leftarrow\Gamma_{\vm}(\mU)\,\mR^\top\vx$, bias unchanged (Eqs.~\eqref{eq:core} and~\eqref{eq:forward}).
\STATE Backpropagate through the normalization and both uses of $\mR$ (Eq.~\eqref{eq:coupling}).
\STATE \textbf{Export.} $\mW_{\rm eff}\leftarrow\Gamma_{\vm}(\mW_0\mR^\top+s\,\mB\,\mC_{\rm anc})$ (Eq.~\eqref{eq:export}).
\RETURN $\vh$, $\mW_{\rm eff}$
\end{algorithmic}
\end{algorithm}

\section{\method Properties}\label{app:properties}\label{app:proofs}
This section provides the theoretical justifications for \method's anchoring map and realization: the optimality of the anchored factor (\S\ref{app:optimality}), proofs of Propositions~\ref{prop:frame} and~\ref{prop:redistribution} (\S\ref{app:frame}), function preservation and the gradient identities used in the main text (\S\ref{app:function}), and the compute and memory cost (\S\S\ref{app:complexity}--\ref{app:cost}).

\subsection{Optimality of the Anchored Factor}\label{app:optimality}
\begin{proposition}[Nearest feasible factor]\label{prop:nearest}
At a fixed rotation $\mR$, $\mF_{\rm anc}=\Nr(\mA\mR^\top)\mR$ minimizes $\|\mF-\mA\|_F$ over all factors whose effective projection $\mC=\mF\mR^\top$ has unit column gains.
\end{proposition}
\begin{proof}
With $\mZ=\mA\mR^\top$ and $\mC=\mF\mR^\top$, orthogonality of $\mR$ gives $\|\mF-\mA\|_F=\|\mC-\mZ\|_F$, so the constrained problem of \S\ref{sec:layer} separates over columns. For a nonzero column $\vz$ and $\|\vc\|_2=1$,
\begin{equation}
\|\vc-\vz\|_2^2=1+\|\vz\|_2^2-2\vc^\top\vz\ \ge\ (\|\vz\|_2-1)^2 ,
\end{equation}
with equality, by Cauchy--Schwarz, exactly at $\vc=\vz/\|\vz\|_2$. At a zero column all unit vectors tie; the numerical map uses the continuous floor convention of \S\ref{app:function}. Hence $\mC_{\rm anc}=\Nr(\mZ)$ and $\mF_{\rm anc}=\mC_{\rm anc}\mR$, and the effective projection satisfies $\|(\mC_{\rm anc})_{:,j}\|_2=n_j/\rho_\epsilon(n_j)$ with $n_j=\|\mZ_{:,j}\|_2$ and $\rho_\epsilon$ the floored denominator.
\end{proof}

\subsection{Proofs of Input-Frame Gain Analysis}\label{app:frame}
We use the notation of Section~\ref{sec:analysis}: $\mH=\mA^\top\mA$ is the Gram matrix of a unit-column factor in a block of width $b$, and $\vq(\mR_b)=\diag(\mR_b\mH\mR_b^\top)$.
\begin{proof}[Proof of Proposition~\ref{prop:frame}]
Signed permutations reorder columns and flip signs, so they preserve every column norm. For necessity, take $\mA=\vu\vsig^\top$ with $\|\vu\|_2=1$ and any sign vector $\vsig\in\{-1,1\}^b$. Every row $\vv^\top$ of a universally preserving rotation must satisfy
\begin{equation}
(\vv^\top\vsig)^2=\sum_j v_j^2+2\sum_{k<\ell}v_kv_\ell\sigma_k\sigma_\ell=1 .
\end{equation}
Multiplying by $\sigma_k\sigma_\ell$ and averaging over independent uniform signs gives $v_kv_\ell=0$ for $k\neq\ell$, so each row has at most one nonzero entry; orthogonality makes it $\pm1$ and places it in a distinct column for each row.
\end{proof}

\begin{proof}[Proof of Proposition~\ref{prop:redistribution}]
The derivative of $\mR_b\mH\mR_b^\top$ at $t=0$ is $\mOmega\mH-\mH\mOmega$, whose $j$th diagonal entry is $2\sum_k\Omega_{jk}H_{jk}$. For the Haar expectation, a row $\vv^\top$ of a Haar-uniform orthogonal matrix is uniform on the sphere, with fourth moment
\begin{equation}
\E[v_iv_jv_kv_\ell]=\frac{\delta_{ij}\delta_{k\ell}+\delta_{ik}\delta_{j\ell}+\delta_{i\ell}\delta_{jk}}{b(b+2)} .
\end{equation}
Contracting with two copies of $\mH$ gives $\E[(\vv^\top\mH\vv)^2]=[(\tr\mH)^2+2\tr(\mH^2)]/[b(b+2)]$. Since $\tr\mH=b$ and $\E[\vv^\top\mH\vv]=1$, subtracting one yields $\E[\|\vq-\vone\|_2^2/b]=2\sum_{j\neq k}H_{jk}^2/[b(b+2)]$. At most $r$ eigenvalues of $\mH$ are nonzero and they sum to $b$, so Cauchy--Schwarz gives $\|\mH\|_F^2\ge b^2/r$, which proves the lower bound $2(b-r)/[r(b+2)]$ for $r<b$.
\end{proof}

\paragraph{Finite-displacement bound.}
Set $\mK=\mH-\mI$, so $\diag(\mK)=\vzero$ and $\mR_b\mK\mR_b^\top-\mK=(\mR_b-\mI)\mK\mR_b^\top+\mK(\mR_b^\top-\mI)$; taking the diagonal and the spectral norm of each term gives $\|\vq(\mR_b)-\vone\|_\infty\le2\|\mR_b-\mI\|_2\|\mH-\mI\|_2$, and both factors can be read from a checkpoint. For $r<b$ the Gram matrix has a zero eigenvalue, so $\|\mH-\mI\|_2\ge1$.

\paragraph{Extreme redistribution.}
Each gain lies in $[0,b]$ and the gains sum to $b$. The pattern $(b,0,\dots,0)$ is attainable: take $\mA=\vu\vone^\top$ with $\|\vu\|_2=1$ and a rotation mapping $\vone/\sqrt b$ to the first coordinate.

\paragraph{Two-channel example.}
For two unit columns with inner product $\rho$ and the planar rotation $\mR(\theta)$, the moving-frame gains are $q_1(\theta)=1+\rho\sin2\theta$ and $q_2(\theta)=1-\rho\sin2\theta$. The error $|\rho\sin2\theta|$ vanishes for uncorrelated columns and peaks at $45^\circ$; at $0^\circ$ and $90^\circ$ the rotation is a signed permutation and both maps agree. For this pair embedded as channels 1 and 3 of a four-channel block with $\rho=0.6$, the effective Gram diagonals at $45^\circ$ are $(0.4,1,1.6,1)$ for the moving frame and $(1,1,1,1)$ for \method.

\subsection{Function Preservation and Gradient Mapping}\label{app:function}
\begin{proposition}[Function-preserving at initialization]\label{prop:init}
With $\mB=\vzero$, $\mR=\mI$ and $m_i$ equal to the row norms of $\mW_0$, the forward pass of Algorithm~\ref{alg:frame} satisfies $\vh=\mW_0\vx$ for every input.
\end{proposition}
\begin{proof}
With $\mB=\vzero$ the core is $\mU=\mW_0$, and with $\mR=\mI$ the rotation is the identity, so $\vh=\Gamma_{\vm}(\mW_0)\vx$. Row calibration rescales row $i$ of $\mW_0$ to norm $m_i$, which equals its own norm, so $\Gamma_{\vm}(\mW_0)=\mW_0$.
\end{proof}

\paragraph{Raw-coordinate coupling.}
Because $\mZ=\mA\mR^\top$, $d\mZ=d\mA\,\mR^\top+\mA\,d\mR^\top$; the chain rule gives Equation~\eqref{eq:coupling}. Freezing the second term gives the gradient-path cut of \S\ref{sec:coupled}, and training an independent $\mZ$ gives \methodD. At a frozen $\mR$, SGD on $\mA$ maps to the same SGD step on $\mZ$ since $(\mG_Z\mR)\mR^\top=\mG_Z$; elementwise Adam loses this equivalence because the second-moment state is computed in rotated coordinates. For the additive core with $\mC$ held fixed and $\mG=\partial\mathcal L/\partial\overline{\mW}$, an SGD step on $\mB$ changes the residual by $-\eta s^2\mG\mC^\top\mC$: the anchored constraint sets the diagonal of $\mC^\top\mC$ to one, while the learned column correlations determine cross-coordinate contributions.

\paragraph{Radial removal.}
For a nonzero column $\vz$ with $n=\|\vz\|_2$ and $\vu=\vz/n$, differentiating $\vu$ gives the normalization Jacobian $\mJ(\vz)=(\mI-\vu\vu^\top)/n$: it removes changes of length and retains changes of direction, scaled by $1/n$. With unit-column $\mA$, $\mR(t)=\exp(t\mOmega)$ and $\mV=-\mA\mOmega$, both maps equal $\mA$ at $t=0$, and
\begin{equation}
\dot{\mC}_{{\rm mov},:,j}=\mV_{:,j},\qquad \dot{\mC}_{{\rm anc},:,j}=(\mI-\va_j\va_j^\top)\mV_{:,j}.
\end{equation}
The radial coefficient of the moving-frame update is $\va_j^\top\mV_{:,j}=\sum_kH_{jk}\Omega_{jk}=\tfrac12\dot q_j(0)$, which gives Equation~\eqref{eq:radial}. For the planar example the removed coefficients are $\rho$ and $-\rho$ per unit angle.

\paragraph{Numerical floors.}
With the max floor $\max(n,\epsilon)$ the squared gain is one for $n\ge\epsilon$ and $(n/\epsilon)^2$ below it. With the additive denominator $n+\epsilon$ used in our implementation, the squared-gain deficit is $1-(n/(n+\epsilon))^2\le2\epsilon/(n+\epsilon)$, and the Jacobian is
\begin{equation}
\mJ_+(\vz)=\frac{\mI}{n+\epsilon}-\frac{\vz\vz^\top}{n(n+\epsilon)^2},
\end{equation}
with radial eigenvalue $\epsilon/(n+\epsilon)^2$ and tangential eigenvalues $1/(n+\epsilon)$; at zero the map is differentiable with derivative $\mI/\epsilon$. If the implemented rotation $\widetilde{\mR}$ is inexact, the return path satisfies $\|\mC_{\rm anc}\widetilde{\mR}\widetilde{\mR}^\top-\mC_{\rm anc}\|_F\le\|\mC_{\rm anc}\|_F\|\widetilde{\mR}\widetilde{\mR}^\top-\mI\|_2$. The effective-projection check $\mathcal E(\mC)=\|\diag(\mC^\top\mC)-\vone\|_\infty$ is the gain error \eqref{eq:gainerr} reported throughout.

\paragraph{Alternative reference bases.}
For any orthogonal $\mQ$ define $\mathcal S_{\mQ}=\{\mC:\diag(\mQ^\top\mC^\top\mC\mQ)=\vone\}$, i.e.\ unit response to each basis vector $\mQ\ve_j$. The map $\mC_{\mQ}=\Nr(\mA\mR^\top\mQ)\mQ^\top$, $\mF_{\mQ}=\mC_{\mQ}\mR$ satisfies it. $\mQ=\mI$ gives \method, the moving $\mQ=\mR$ gives the moving-frame constraint, and a frozen random $\mQ$ is the random-fixed-frame control of \S\ref{sec:ablation}. With input second moment $\mSigma_x$ and Gram $\mG=\mC^\top\mC$ with unit diagonal, $\E\|\mC\vx\|_2^2=\tr(\mSigma_x)+\sum_{j\ne k}G_{jk}(\Sigma_x)_{jk}$: anchoring fixes the diagonal contribution and leaves correlation-dependent responses to the task.

\paragraph{Row calibration and dense export.}
For orthogonal $\mR$ every row obeys $\|\vu_i\mR^\top\|_2=\|\vu_i\|_2$, so $\Gamma_{\vm}(\mU)\mR^\top=\Gamma_{\vm}(\mU\mR^\top)$. Substituting $\mU=\mW_0+s\mB\mC_{\rm anc}\mR$ gives Equation~\eqref{eq:export}; output-row norms equal $|m_i|$ when the direction rows are nonzero.

\paragraph{Resetting a rotation.}
Absorbing the rotation into the base between training segments preserves the \methodC function under $\mW_0^+=\mW_0\mR^\top$, $\mA^+=\mA\mR^\top$, $\mR^+=\mI$ with $\mB$ and $\vm$ unchanged, since then $\Nr(\mA^+)=\mC_{\rm anc}$. In \methodD the independent factor $\mZ$ is unchanged. First optimizer moments transform linearly; elementwise Adam retains its diagonal, so the post-reset state is a coordinate-dependent choice.

\subsection{Compute and Memory Complexity}\label{app:complexity}
The anchoring map adds two $O(rdb)$ block products per layer to the moving-frame layer and no parameters; every recipe with a rotation trains $r(d+d_{\rm out})+d_{\rm out}+d(b-1)/2$ parameters per layer. Dense export \eqref{eq:export} removes all adapter computation at inference, so inference costs exactly what the base layer costs.

\subsection{Empirical Cost}\label{app:cost}
Table~\ref{tab:cost_full} reports wall time per update and peak reserved memory for every recipe of the same parameterization on two backbones. The anchoring step is worth 3.3\% and 2.8\% of the per-update time of the moving-frame layer at identical memory and parameter count, and in a workload accounting for Qwen3-4B, where rollouts dominate every update, about 1\% of wall time.

\begin{table}[t]
\centering\small
\setlength{\tabcolsep}{4pt}\renewcommand{\arraystretch}{1.05}
\resizebox{\columnwidth}{!}{%
\begin{tabular}{l|ccc}
\thickrule
\rowcolor{tabhead}\textbf{Method} & \textbf{Params (M)} & \textbf{Time (s/it)} & \textbf{Peak VRAM (GiB)} \\
\thickrule
\rowcolor{tabhead}\multicolumn{4}{l}{\textit{\textbf{DeepSeek-R1-1.5B}}} \\
Full FT & 1,777.1 & 53.9 & 41.4 \\
\thinrule
\rowcolor{tabalt}DoRA & 37.6\deltadn{97.9\%} & 35.3\deltadn{34.5\%} & 15.7\deltadn{62.1\%} \\
Moving-frame adapter & 45.5\deltadn{97.4\%} & 39.7\deltadn{26.3\%} & 15.8\deltadn{61.8\%} \\
\rowcolor{tabalt}\methodD & 45.5\deltadn{97.4\%} & 41.5\deltadn{23.0\%} & 15.8\deltadn{61.8\%} \\
\thinrule
\textbf{\method{} (Ours)} & 45.5\deltadn{97.4\%} & 41.0\deltadn{23.9\%} & 15.7\deltadn{62.1\%} \\
\thinrule
\rowcolor{tabhead}\multicolumn{4}{l}{\textit{\textbf{Llama-3.2-3B}}} \\
Full FT & 3,212.8 & 106.4 & 71.5 \\
\thinrule
\rowcolor{tabalt}DoRA & 49.4\deltadn{98.5\%} & 69.2\deltadn{35.0\%} & 24.3\deltadn{66.0\%} \\
Moving-frame adapter & 61.0\deltadn{98.1\%} & 78.3\deltadn{26.4\%} & 24.4\deltadn{65.9\%} \\
\rowcolor{tabalt}\methodD & 61.0\deltadn{98.1\%} & 81.9\deltadn{23.0\%} & 24.5\deltadn{65.7\%} \\
\thinrule
\textbf{\method{} (Ours)} & 61.0\deltadn{98.1\%} & 80.5\deltadn{24.3\%} & 24.4\deltadn{65.9\%} \\
\thickrule
\end{tabular}}
\caption{\textbf{Empirical training cost of \method.} Wall time per update (including rollouts) and peak reserved memory per GPU on $4\times$H100 for DeepSeek-R1-1.5B and Llama-3.2-3B; subscripts give the relative change from Full FT. The project--normalize--return step adds 3.3\% and 2.8\% to the moving-frame layer at identical memory and parameter count, and inference costs exactly what the base layer costs after dense export.}
\label{tab:cost_full}
\end{table}

\section{Implementation Details}\label{app:implementation}

\subsection{General Training Setup}
We adopt GRPO as the RLVR optimization algorithm for all experiments and keep the training data, rollout configuration and optimization budget identical across compared methods: 1{,}024 updates of 64 prompts $\times$ 8 completions, 8{,}192-token generations, KL coefficient $0.001$, clipping $\pm0.2$, constant learning rate, AdamW~\citep{loshchilov2019adamw} with $\beta=(0.9,0.999)$, weight decay 0 and gradient clipping 1.0, frozen weights in BF16 and adapters in FP32 on $4\times$H100. All adapters use rank $r{=}32$, rotation block $b{=}32$ and residual scale $s{=}2$ on all seven projections; the normalization floor is $\epsilon{=}10^{-6}$ with an additive denominator, and the rotation uses independent Cayley blocks with zero-initialized skew parameters. Every recipe, full fine-tuning included, selects its learning rate from the ten-point grid $\{10^{-7},3{\times}10^{-7},\dots,3{\times}10^{-3}\}$ by mean development score, and the selected recipe is retrained on twelve matched confirmation repetitions that share initialization draw, data order, evaluation questions and decoding budget; we evaluate the terminal checkpoint, and no test information enters selection. Table~\ref{tab:setup} lists every setting.

\begin{table*}[t]
\centering\footnotesize
\setlength{\tabcolsep}{4pt}\renewcommand{\arraystretch}{1.08}
\begin{tabular}{>{\raggedright\arraybackslash}p{\dimexpr0.22\textwidth-2\tabcolsep-\arrayrulewidth\relax}|>{\raggedright\arraybackslash}p{\dimexpr0.78\textwidth-2\tabcolsep\relax}}
\thickrule
\rowcolor{tabhead}\textbf{Setting} & \textbf{Protocol} \\
\thickrule
Backbones & DeepSeek-R1-Distill-Qwen-1.5B; Llama-3.2-3B; Qwen3-4B; Qwen3-8B-Base; Llama-3.1-8B \\
\rowcolor{tabalt}Data & Mathematics: DAPO-Math-17k-Processed prompts; code: coding split of Eurus-2-RL-Data~\citep{cui2025prime}, execution-based reward (\S\ref{app:implementation}) \\
Objective & GRPO; group-standardized binary reward; KL coefficient $0.001$; clipping $[-0.2,+0.2]$ \\
\rowcolor{tabalt}Hardware / precision & $4\times$H100 SXM 80\,GB; frozen weights BF16, adapters FP32 \\
Rollouts per update & 64 prompts $\times$ 8 completions \\
\rowcolor{tabalt}Budget & 1{,}024 optimizer updates \\
Sequence limits & Prompt 512 tokens; generation cap 8{,}192 tokens \\
\rowcolor{tabalt}Generation (training) & Temperature 1; top-$p$ 1 \\
Rank $r$ / block $b$ / scale $s$ & 32 / 32 / $\alpha/r=64/32=2$ on q, k, v, o, gate, up, down; dropout 0 \\
\rowcolor{tabalt}Normalization floor & $\epsilon=10^{-6}$, additive denominator \\
Adapter initialization & Shared raw draw per repetition; $\mB=\mathbf 0$; $\mR=\mI$ (zero skew parameters); $\vm$ = base row norms \\
\rowcolor{tabalt}Optimizer / schedule & AdamW, $\beta=(0.9,0.999)$, $\epsilon=10^{-8}$, weight decay 0, gradient clip 1.0; constant learning rate, no warm-up \\
Learning-rate grid & $\{10^{-7},3{\times}10^{-7},10^{-6},\dots,10^{-3},3{\times}10^{-3}\}$ (ten points), shared by every recipe including Full FT; common rate $10^{-5}$ \\
\rowcolor{tabalt}Selection / confirmation & Twelve development draws $\to$ highest mean development Avg@8 (ties $\to$ smaller rate); twelve independent, matched confirmation draws \\
Snapshot & Terminal update 1{,}024 of every run \\
\rowcolor{tabalt}Scoring & Avg@8 (temperature $0.7$, top-$p$ $0.95$) on seven mathematics benchmarks, unweighted macro; greedy pass@1 on code \\
Base reference & One fixed, evaluation-only Base per backbone; no learning rate \\
\rowcolor{tabalt}Retention / transfer & Same checkpoint, repetition, learning rate and snapshot as mathematics \\
Test rule & No test access until selection freeze; EvalPlus tests excluded from development \\
\thickrule
\end{tabular}
\caption{\textbf{Training and selection protocol} shared by every recipe and backbone. Trainable parameters at $r{=}b{=}32$ on all seven projections: low-rank residual with or without column normalization 36.93M (1.5B) / 48.63M (3B) / 66.06M (4B); with output-row calibration 37.58M / 49.40M / 67.17M; every recipe with a rotation (\method, \methodD and the three rotation controls) 45.46M / 60.96M / 82.02M; orthogonal reorientation alone 7.89M / 11.56M / 14.86M; full fine-tuning 1{,}777M / 3{,}213M / 4{,}022M.}
\label{tab:setup}
\end{table*}

\subsection{Task-Specific Details}
\paragraph{Mathematical RLVR.} We train DeepSeek-R1-Distill-Qwen-1.5B, Llama-3.2-3B, Qwen3-4B, Qwen3-8B-Base and Llama-3.1-8B on DAPO-Math-17k prompts with a binary verifiable reward. Evaluation uses MATH500, AMC23, AIME24, AIME25, Minerva, OlympiadBench and HMMT25 at temperature $0.7$ and top-$p$ $0.95$ with eight samples per question (Avg@8); the unweighted macro average is the primary score. Retention is evaluated on the same checkpoint on GSM8K~\citep{cobbe2021training} (Avg@8), GPQA-Diamond, MMLU-Pro and its mathematics subset, IFEval (prompt-level strict), ARC-Challenge and HellaSwag (single sample), and transfer to code on HumanEval~\citep{chen2021evaluating} and the 399-problem MBPP~\citep{austin2021program} subset (greedy pass@1).
\paragraph{Code RLVR.} We train every backbone with the same protocol on the coding split of Eurus-2-RL-Data~\citep{cui2025prime}. For reward computation, we extract the generated code from the model output and execute it against the provided test cases in a restricted execution environment; a sample is rewarded only when the program passes all of its test cases within the time limit. During evaluation we follow the official benchmark protocol whenever available, with the same execution environment and decoding configuration across methods, and report greedy pass@1 on LiveCodeBench (1{,}055 problems), HumanEval+ and MBPP+ with the EvalPlus tests; sampled pass@$k$ uses temperature $0.7$, top-$p$ $0.95$ and eight samples.
\paragraph{Diagnostics.} The input-frame gain error is \eqref{eq:gainerr}, measured on the effective projection in the layer-input frame; the task cosine is the cosine between the adapter gradient and the task direction on a fixed evaluation batch; the rotation displacement is $\|\mR-\mI\|_F/\sqrt d$.
\paragraph{Artifacts and licenses.} Every artifact we use is a publicly released research asset, used for research only and in accordance with its license and intended use: Llama-3.2-3B and Llama-3.1-8B under the Llama 3.2 and Llama 3.1 Community Licenses, Qwen3-4B and Qwen3-8B-Base under Apache-2.0, and DeepSeek-R1-Distill-Qwen-1.5B under MIT; the DAPO-Math-17k prompts~\citep{yu2025dapo} (Apache-2.0; about 17k competition-mathematics problems with verifiable answers) and the coding split of Eurus-2-RL-Data~\citep{cui2025prime} (MIT; 25{,}276 training and 1{,}024 validation programming problems with test cases, drawn from APPS, CodeContests, TACO and Codeforces); and each evaluation benchmark under the license of its public release. All data are mathematics or programming problems, predominantly in English; to our knowledge they contain no personal information or offensive content, and we create no new datasets. Our implementation and the trained adapters will be released publicly upon publication; the adapters are low-rank weight deltas trained only on the public corpora above and are released under the terms of the corresponding base-model licenses, which permit the redistribution of derivative works subject to their attribution and naming requirements.

\subsection{Extended Experiments}
Table~\ref{tab:small} reports the complete comparison on the three smaller backbones (DeepSeek-R1-1.5B, Llama-3.2-3B and Qwen3-4B) in the layout of Table~\ref{tab:main}; \method has the best score on every mathematics cell of DeepSeek-R1-1.5B and Qwen3-4B and the highest macro average on both, and is within 0.4 points of the strongest recipe, GeoRA, on Llama-3.2-3B.

\begin{table*}[t]
\centering\footnotesize
\setlength{\tabcolsep}{2pt}\renewcommand{\arraystretch}{1.05}
\resizebox{\textwidth}{!}{%
\begin{tabular}{l|cccccccc|ccccccc}
\thickrule
\rowcolor{tabhead} & \multicolumn{8}{c|}{In-Distribution (ID)} & \multicolumn{7}{c}{Out-of-Distribution (OOD)} \\
\rowcolor{tabhead}\textbf{Method} & \textbf{MATH500} & \textbf{AMC23} & \textbf{AIME24} & \textbf{AIME25} & \textbf{Minerva} & \textbf{Olympiad} & \textbf{HMMT25} & \textbf{Avg.} & \textbf{HumanEval} & \textbf{GPQA} & \textbf{MMLU-Pro} & \textbf{IFEval} & \textbf{ARC-C} & \textbf{HellaSwag} & \textbf{Avg.} \\
\thickrule
\rowcolor{tabhead}\multicolumn{16}{l}{\textit{\textbf{DeepSeek-R1-1.5B}}} \\
Base & 76.1 & 56.9 & 21.2 & 18.3 & 24.2 & 22.4 & 9.6 & 32.7 & 33.5 & 29.3 & 44.2 & 40.7 & 50.9 & 61.2 & 43.3 \\
\thinrule
\rowcolor{tabalt}Full FT & \underline{77.8}\deltaup{1.8} & 58.9\deltaup{2.0} & 23.6\deltaup{2.3} & 19.9\deltaup{1.5} & 27.2\deltaup{3.0} & 24.3\deltaup{1.9} & \underline{11.7}\deltaup{2.1} & 34.8\deltaup{2.1} & 37.8\deltaup{4.2} & 25.2\deltadn{4.1} & 41.7\deltadn{2.4} & 39.7\deltadn{1.0} & 50.3\deltadn{0.5} & 60.1\deltadn{1.1} & 42.5\deltadn{0.8} \\
LoRA & 76.3\deltaup{0.2} & 57.3\deltaup{0.4} & 23.9\deltaup{2.6} & 19.0\deltaup{0.6} & 26.0\deltaup{1.8} & 23.1\deltaup{0.7} & 10.6\deltaup{1.0} & 33.7\deltaup{1.0} & 35.6\deltaup{2.0} & 28.3\deltadn{1.0} & 43.3\deltadn{0.9} & 42.0\deltaup{1.4} & 50.9\deltaup{0.1} & \textbf{62.2}\deltaup{1.0} & 43.7\deltaup{0.4} \\
\rowcolor{tabalt}OFT & 77.7\deltaup{1.6} & 58.5\deltaup{1.6} & \underline{25.0}\deltaup{3.8} & 19.2\deltaup{0.8} & 26.7\deltaup{2.5} & 24.0\deltaup{1.6} & 11.6\deltaup{2.0} & 34.7\deltaup{2.0} & 35.8\deltaup{2.3} & 28.4\deltadn{0.9} & 43.8\deltadn{0.4} & \textbf{42.5}\deltaup{1.8} & 50.9\deltadn{0.0} & 61.3\deltaup{0.1} & 43.8\deltaup{0.5} \\
rsLoRA & 77.2\deltaup{1.2} & 58.5\deltaup{1.6} & 24.8\deltaup{3.6} & \underline{20.4}\deltaup{2.1} & 26.9\deltaup{2.7} & 24.2\deltaup{1.8} & 11.0\deltaup{1.5} & 34.7\deltaup{2.1} & \underline{38.8}\deltaup{5.2} & 28.0\deltadn{1.3} & 43.7\deltadn{0.5} & 41.7\deltaup{1.0} & \underline{51.8}\deltaup{0.9} & 61.9\deltaup{0.6} & \underline{44.3}\deltaup{1.0} \\
\rowcolor{tabalt}DoRA & 77.4\deltaup{1.3} & \underline{59.5}\deltaup{2.6} & 24.3\deltaup{3.1} & 19.5\deltaup{1.2} & 26.6\deltaup{2.4} & 24.3\deltaup{1.9} & 11.5\deltaup{1.9} & 34.7\deltaup{2.1} & 36.7\deltaup{3.1} & 27.4\deltadn{1.8} & 43.8\deltadn{0.4} & 41.9\deltaup{1.2} & 51.1\deltaup{0.3} & 61.6\deltaup{0.4} & 43.8\deltaup{0.5} \\
PiSSA & 77.2\deltaup{1.1} & 59.0\deltaup{2.1} & 24.2\deltaup{2.9} & 18.9\deltaup{0.6} & \underline{27.3}\deltaup{3.2} & 24.0\deltaup{1.6} & 11.2\deltaup{1.6} & 34.5\deltaup{1.9} & 35.1\deltaup{1.5} & 27.6\deltadn{1.6} & 44.0\deltadn{0.2} & 41.1\deltaup{0.5} & 51.1\deltaup{0.2} & 60.1\deltadn{1.1} & 43.2\deltadn{0.1} \\
\rowcolor{tabalt}MiLoRA & 77.4\deltaup{1.3} & 58.4\deltaup{1.5} & 24.9\deltaup{3.6} & 19.9\deltaup{1.6} & 26.8\deltaup{2.6} & 24.2\deltaup{1.9} & 11.1\deltaup{1.5} & 34.7\deltaup{2.0} & 35.8\deltaup{2.3} & 27.7\deltadn{1.6} & 43.9\deltadn{0.3} & 42.3\deltaup{1.6} & 49.9\deltadn{0.9} & 60.9\deltadn{0.3} & 43.4\deltaup{0.1} \\
MiSS & 77.6\deltaup{1.5} & 59.0\deltaup{2.1} & 23.8\deltaup{2.6} & 19.6\deltaup{1.3} & 26.8\deltaup{2.6} & 24.4\deltaup{2.0} & 10.7\deltaup{1.1} & 34.6\deltaup{1.9} & 35.8\deltaup{2.2} & 28.0\deltadn{1.3} & 43.8\deltadn{0.3} & 41.5\deltaup{0.8} & 51.2\deltaup{0.3} & 61.8\deltaup{0.6} & 43.7\deltaup{0.4} \\
\rowcolor{tabalt}NoRA & 77.6\deltaup{1.5} & 59.0\deltaup{2.1} & 24.8\deltaup{3.6} & 19.8\deltaup{1.4} & 27.3\deltaup{3.1} & \underline{24.5}\deltaup{2.1} & 10.6\deltaup{1.0} & \underline{34.8}\deltaup{2.1} & 37.5\deltaup{3.9} & \underline{28.8}\deltadn{0.5} & \textbf{44.9}\deltaup{0.7} & 41.3\deltaup{0.6} & 51.6\deltaup{0.7} & 61.6\deltaup{0.4} & 44.3\deltaup{1.0} \\
GeoRA & 77.0\deltaup{0.9} & 58.8\deltaup{1.9} & 24.4\deltaup{3.2} & 19.4\deltaup{1.1} & 26.0\deltaup{1.8} & 23.5\deltaup{1.1} & 10.3\deltaup{0.7} & 34.2\deltaup{1.5} & 34.4\deltaup{0.9} & \textbf{28.9}\deltadn{0.4} & 43.3\deltadn{0.8} & \underline{42.4}\deltaup{1.7} & 50.9\deltadn{0.0} & \underline{62.0}\deltaup{0.8} & 43.6\deltaup{0.4} \\
\thinrule
\rowcolor{tabalt}\textbf{\method{} (Ours)} & \textbf{79.8}\deltaup{3.7} & \textbf{60.8}\deltaup{3.9} & \textbf{27.9}\deltaup{6.7} & \textbf{21.8}\deltaup{3.5} & \textbf{30.0}\deltaup{5.8} & \textbf{26.1}\deltaup{3.7} & \textbf{12.5}\deltaup{2.9} & \textbf{37.0}\deltaup{4.3} & \textbf{40.2}\deltaup{6.6} & 28.2\deltadn{1.1} & \underline{44.1}\deltadn{0.1} & 41.8\deltaup{1.1} & \textbf{51.9}\deltaup{1.0} & 61.8\deltaup{0.6} & \textbf{44.7}\deltaup{1.4} \\
\thinrule
\rowcolor{tabhead}\multicolumn{16}{l}{\textit{\textbf{Llama-3.2-3B}}} \\
Base & 32.2 & 16.9 & 2.9 & 2.9 & 10.2 & 6.2 & 1.7 & 10.4 & 18.9 & 23.2 & 29.6 & 18.7 & 58.4 & 67.6 & 36.1 \\
\thinrule
\rowcolor{tabalt}Full FT & 35.4\deltaup{3.2} & 17.3\deltaup{0.4} & 3.2\deltaup{0.3} & 2.9\deltadn{0.1} & 11.1\deltaup{0.8} & 6.6\deltaup{0.4} & 1.9\deltaup{0.2} & 11.2\deltaup{0.7} & 18.6\deltadn{0.3} & 21.7\deltadn{1.6} & 27.3\deltadn{2.3} & 18.3\deltadn{0.3} & 58.4\deltadn{0.0} & 67.0\deltadn{0.6} & 35.2\deltadn{0.9} \\
LoRA & 34.1\deltaup{1.9} & 16.7\deltadn{0.2} & 3.5\deltaup{0.6} & 2.4\deltadn{0.6} & 10.7\deltaup{0.5} & 6.5\deltaup{0.2} & 1.7\deltaup{0.1} & 10.8\deltaup{0.3} & 17.5\deltadn{1.4} & \underline{23.5}\deltaup{0.2} & 29.8\deltaup{0.2} & 18.2\deltadn{0.5} & 58.2\deltadn{0.1} & 66.7\deltadn{0.9} & 35.7\deltadn{0.4} \\
\rowcolor{tabalt}OFT & 31.7\deltadn{0.6} & 15.6\deltadn{1.3} & 2.4\deltadn{0.5} & 2.1\deltadn{0.8} & 9.6\deltadn{0.6} & 6.0\deltadn{0.2} & \underline{2.7}\deltaup{1.0} & 10.0\deltadn{0.4} & 17.1\deltadn{1.8} & 22.7\deltadn{0.5} & 29.4\deltadn{0.2} & 18.2\deltadn{0.5} & 58.8\deltaup{0.5} & 68.0\deltaup{0.3} & 35.7\deltadn{0.4} \\
rsLoRA & 34.3\deltaup{2.1} & \underline{17.9}\deltaup{1.0} & \underline{3.8}\deltaup{0.9} & 2.6\deltadn{0.4} & 10.4\deltaup{0.2} & 6.7\deltaup{0.4} & 1.6\deltadn{0.1} & 11.0\deltaup{0.6} & 18.2\deltadn{0.7} & 22.6\deltadn{0.7} & 29.7\deltaup{0.1} & 19.1\deltaup{0.4} & 58.5\deltaup{0.1} & 68.1\deltaup{0.4} & 36.0\deltadn{0.0} \\
\rowcolor{tabalt}DoRA & 33.8\deltaup{1.6} & 17.1\deltaup{0.2} & 2.8\deltadn{0.1} & 2.9\deltadn{0.0} & 10.7\deltaup{0.4} & 6.6\deltaup{0.4} & 1.4\deltadn{0.2} & 10.7\deltaup{0.3} & 17.9\deltadn{1.0} & 23.4\deltaup{0.2} & 29.3\deltadn{0.3} & \textbf{19.8}\deltaup{1.2} & \underline{59.6}\deltaup{1.3} & \textbf{68.4}\deltaup{0.8} & \underline{36.4}\deltaup{0.4} \\
PiSSA & 34.4\deltaup{2.2} & 17.8\deltaup{0.9} & 3.4\deltaup{0.5} & 2.0\deltadn{0.9} & 11.3\deltaup{1.1} & 6.7\deltaup{0.5} & 1.9\deltaup{0.3} & 11.1\deltaup{0.7} & 17.2\deltadn{1.7} & 23.2\deltadn{0.0} & 28.8\deltadn{0.9} & 19.1\deltaup{0.4} & 58.4\deltadn{0.0} & 67.8\deltaup{0.2} & 35.7\deltadn{0.3} \\
\rowcolor{tabalt}MiLoRA & 35.0\deltaup{2.8} & 17.1\deltaup{0.2} & 3.2\deltaup{0.3} & \underline{3.0}\deltadn{0.0} & 10.9\deltaup{0.6} & 6.8\deltaup{0.6} & 1.6\deltadn{0.1} & 11.1\deltaup{0.6} & 18.3\deltadn{0.6} & 22.9\deltadn{0.4} & 29.8\deltaup{0.2} & 19.4\deltaup{0.7} & \textbf{60.0}\deltaup{1.6} & \underline{68.3}\deltaup{0.7} & \textbf{36.4}\deltaup{0.4} \\
MiSS & 34.2\deltaup{2.0} & 17.3\deltaup{0.4} & 3.4\deltaup{0.5} & 2.1\deltadn{0.8} & 10.5\deltaup{0.2} & \underline{6.8}\deltaup{0.6} & 2.0\deltaup{0.3} & 10.9\deltaup{0.5} & \underline{18.6}\deltadn{0.3} & 22.7\deltadn{0.5} & 29.5\deltadn{0.1} & 18.3\deltadn{0.3} & 58.6\deltaup{0.2} & 67.8\deltaup{0.1} & 35.9\deltadn{0.2} \\
\rowcolor{tabalt}NoRA & 34.2\deltaup{2.0} & 17.3\deltaup{0.4} & 3.5\deltaup{0.6} & 2.3\deltadn{0.6} & 10.4\deltaup{0.1} & 6.5\deltaup{0.3} & 1.8\deltaup{0.1} & 10.8\deltaup{0.4} & 18.4\deltadn{0.4} & 22.8\deltadn{0.5} & 29.6\deltadn{0.0} & 18.8\deltaup{0.1} & 58.8\deltaup{0.4} & 67.8\deltaup{0.2} & 36.0\deltadn{0.0} \\
GeoRA & \underline{36.5}\deltaup{4.2} & 17.6\deltaup{0.7} & \textbf{5.2}\deltaup{2.2} & \textbf{4.2}\deltaup{1.3} & \underline{11.6}\deltaup{1.3} & 6.8\deltaup{0.5} & \textbf{4.2}\deltaup{2.5} & \textbf{12.3}\deltaup{1.8} & 18.1\deltadn{0.8} & \textbf{24.4}\deltaup{1.2} & \textbf{30.3}\deltaup{0.7} & 18.5\deltadn{0.2} & 58.7\deltaup{0.3} & 67.1\deltadn{0.5} & 36.2\deltaup{0.1} \\
\thinrule
\rowcolor{tabalt}\textbf{\method{} (Ours)} & \textbf{37.5}\deltaup{5.3} & \textbf{19.2}\deltaup{2.4} & 3.1\deltaup{0.2} & 2.5\deltadn{0.4} & \textbf{12.0}\deltaup{1.7} & \textbf{7.1}\deltaup{0.9} & 2.2\deltaup{0.5} & \underline{11.9}\deltaup{1.5} & \textbf{18.9}\deltadn{0.0} & 22.3\deltadn{0.9} & \underline{30.0}\deltaup{0.4} & \underline{19.7}\deltaup{1.0} & 59.4\deltaup{1.1} & 67.8\deltaup{0.2} & 36.4\deltaup{0.3} \\
\thinrule
\rowcolor{tabhead}\multicolumn{16}{l}{\textit{\textbf{Qwen3-4B}}} \\
Base & 78.5 & 59.7 & 23.3 & 23.3 & 31.1 & 25.3 & 9.6 & 35.8 & 52.4 & 35.4 & 59.2 & 53.2 & 66.8 & 74.5 & 56.9 \\
\thinrule
\rowcolor{tabalt}Full FT & 80.8\deltaup{2.3} & \underline{61.9}\deltaup{2.2} & 27.4\deltaup{4.0} & \underline{24.0}\deltaup{0.6} & \underline{33.5}\deltaup{2.4} & \underline{27.5}\deltaup{2.2} & \underline{12.4}\deltaup{2.8} & \underline{38.2}\deltaup{2.4} & 54.5\deltaup{2.0} & 33.0\deltadn{2.4} & 58.5\deltadn{0.7} & 50.8\deltadn{2.5} & 63.9\deltadn{2.9} & 74.5\deltadn{0.0} & 55.8\deltadn{1.1} \\
LoRA & 79.7\deltaup{1.1} & 59.9\deltaup{0.2} & 26.2\deltaup{2.9} & 23.0\deltadn{0.3} & 31.9\deltaup{0.8} & 26.3\deltaup{1.0} & 11.3\deltaup{1.8} & 36.9\deltaup{1.0} & 54.2\deltaup{1.8} & 33.3\deltadn{2.0} & 58.6\deltadn{0.6} & 53.2\deltadn{0.0} & 65.4\deltadn{1.4} & 73.9\deltadn{0.6} & 56.4\deltadn{0.5} \\
\rowcolor{tabalt}OFT & 78.3\deltadn{0.2} & 58.7\deltadn{1.0} & 24.1\deltaup{0.8} & 20.8\deltadn{2.5} & 30.3\deltadn{0.8} & 24.9\deltadn{0.4} & 11.8\deltaup{2.3} & 35.6\deltadn{0.3} & 54.2\deltaup{1.7} & 33.8\deltadn{1.6} & 59.0\deltadn{0.2} & \underline{54.9}\deltaup{1.7} & 65.6\deltadn{1.2} & 74.7\deltaup{0.1} & 57.0\deltaup{0.1} \\
rsLoRA & 80.5\deltaup{2.0} & 61.0\deltaup{1.3} & 27.3\deltaup{4.0} & 23.1\deltadn{0.2} & 32.1\deltaup{1.0} & 26.1\deltaup{0.8} & 11.9\deltaup{2.3} & 37.4\deltaup{1.6} & 55.7\deltaup{3.3} & \textbf{35.1}\deltadn{0.2} & 58.7\deltadn{0.5} & 54.7\deltaup{1.5} & 65.5\deltadn{1.3} & \underline{75.0}\deltaup{0.4} & 57.5\deltaup{0.5} \\
\rowcolor{tabalt}DoRA & 79.9\deltaup{1.4} & 59.9\deltaup{0.2} & 27.1\deltaup{3.8} & 22.9\deltadn{0.5} & 33.1\deltaup{2.0} & 26.6\deltaup{1.3} & 12.2\deltaup{2.6} & 37.4\deltaup{1.5} & 54.0\deltaup{1.5} & 34.1\deltadn{1.3} & 58.7\deltadn{0.5} & 52.9\deltadn{0.3} & \underline{66.1}\deltadn{0.7} & 74.4\deltadn{0.1} & 56.7\deltadn{0.2} \\
PiSSA & 79.8\deltaup{1.3} & 60.9\deltaup{1.2} & \underline{28.1}\deltaup{4.8} & 22.7\deltadn{0.6} & 32.1\deltaup{1.0} & 26.9\deltaup{1.6} & 12.4\deltaup{2.8} & 37.6\deltaup{1.7} & 54.4\deltaup{2.0} & 34.5\deltadn{0.8} & 59.2\deltadn{0.0} & \textbf{55.7}\deltaup{2.5} & \textbf{66.8}\deltadn{0.0} & 74.8\deltaup{0.3} & 57.6\deltaup{0.7} \\
\rowcolor{tabalt}MiLoRA & 79.6\deltaup{1.1} & 60.8\deltaup{1.1} & 26.7\deltaup{3.4} & 22.4\deltadn{0.9} & 32.9\deltaup{1.7} & 26.2\deltaup{0.9} & 12.1\deltaup{2.5} & 37.2\deltaup{1.4} & 55.1\deltaup{2.7} & \underline{34.9}\deltadn{0.4} & 59.3\deltaup{0.1} & 53.6\deltaup{0.4} & 65.6\deltadn{1.2} & \textbf{75.2}\deltaup{0.7} & 57.3\deltaup{0.4} \\
MiSS & 79.5\deltaup{0.9} & 59.7\deltadn{0.0} & 26.9\deltaup{3.6} & 20.7\deltadn{2.6} & 31.7\deltaup{0.6} & 25.5\deltaup{0.2} & 12.3\deltaup{2.8} & 36.6\deltaup{0.8} & 53.6\deltaup{1.2} & 33.7\deltadn{1.7} & 58.9\deltadn{0.3} & 54.3\deltaup{1.1} & 65.5\deltadn{1.3} & 74.2\deltadn{0.4} & 56.7\deltadn{0.2} \\
\rowcolor{tabalt}NoRA & 80.4\deltaup{1.9} & 61.3\deltaup{1.6} & 27.8\deltaup{4.5} & 22.1\deltadn{1.2} & 31.5\deltaup{0.4} & 26.4\deltaup{1.1} & 11.2\deltaup{1.7} & 37.3\deltaup{1.4} & 54.1\deltaup{1.7} & 34.9\deltadn{0.5} & 59.0\deltadn{0.2} & 53.9\deltaup{0.7} & 65.1\deltadn{1.7} & 74.3\deltadn{0.2} & 56.9\deltadn{0.0} \\
GeoRA & \underline{81.3}\deltaup{2.7} & 61.2\deltaup{1.5} & 27.2\deltaup{3.9} & 23.1\deltadn{0.3} & 32.5\deltaup{1.4} & 26.8\deltaup{1.4} & 12.1\deltaup{2.5} & 37.7\deltaup{1.9} & \underline{57.3}\deltaup{4.8} & 34.8\deltadn{0.6} & \underline{59.7}\deltaup{0.5} & 53.9\deltaup{0.6} & 66.0\deltadn{0.8} & 74.3\deltadn{0.2} & \textbf{57.7}\deltaup{0.7} \\
\thinrule
\rowcolor{tabalt}\textbf{\method{} (Ours)} & \textbf{82.0}\deltaup{3.5} & \textbf{64.7}\deltaup{5.0} & \textbf{29.8}\deltaup{6.4} & \textbf{24.2}\deltaup{0.9} & \textbf{35.4}\deltaup{4.3} & \textbf{29.5}\deltaup{4.2} & \textbf{13.7}\deltaup{4.1} & \textbf{39.9}\deltaup{4.1} & \textbf{57.8}\deltaup{5.3} & 34.0\deltadn{1.3} & \textbf{60.0}\deltaup{0.8} & 54.0\deltaup{0.8} & 65.4\deltadn{1.4} & 74.4\deltadn{0.1} & \underline{57.6}\deltaup{0.7} \\
\thickrule
\end{tabular}}
\caption{\textbf{Comprehensive performance comparison on DeepSeek-R1-1.5B, Llama-3.2-3B and Qwen3-4B.} In-distribution (ID) mathematical reasoning scores and out-of-distribution (OOD) generalization scores in the layout of Table~\ref{tab:main}; subscripts give the change from Base.}
\label{tab:small}
\end{table*}

\section{Robustness Analysis}\label{app:robust}
\begin{figure}[t]
\centering
\includegraphics[width=\linewidth]{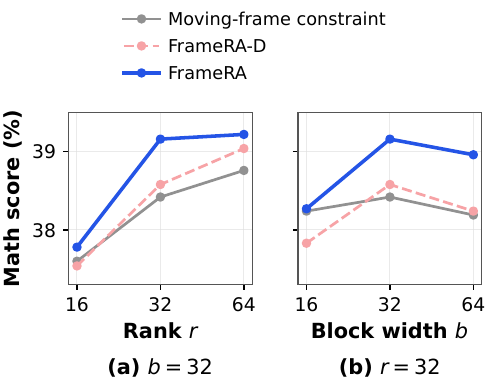}
\caption{Parameter robustness analysis on DeepSeek-R1-1.5B. (a) Sensitivity to rank variations $r\in\{16,32,64\}$ (block width $b{=}32$). (b) Sensitivity to block-width variations $b\in\{16,32,64\}$ (rank $r{=}32$). \method has the highest score at every setting.}
\label{fig:robust}
\end{figure}

We evaluate the sensitivity of \method's performance to its two structural hyperparameters on DeepSeek-R1-1.5B (Figure~\ref{fig:robust}): (a) rank $r\in\{16,32,64\}$ at block width $b{=}32$ and (b) block width $b\in\{16,32,64\}$ at rank $r{=}32$. In both scenarios \method has the highest score at every setting, its margin over the moving-frame constraint is widest at the default $r{=}b{=}32$ and above (0.5--0.8 points), and the default lies within 0.1 points of its best rank and at its best block width, so the setting shared by all backbones (Appendix~\ref{app:implementation}) needs no per-backbone tuning. The learning-rate curves of every backbone (Figure~\ref{fig:lr} and the development sweeps of the other backbones) show the same picture: \method has the highest development score of all recipes over one to two decades around its optimum on every backbone.

\section{Statistical Details}\label{app:stats}
This appendix collects the repetition-level statistics behind the tables of the main text: paired contrasts with their standard deviations and significance (Table~\ref{tab:contrasts}), the endpoint contrasts of the trained interventions with their intervals (Table~\ref{tab:interventions}), the ablation on all five backbones (Table~\ref{tab:ablation_all}), the common-learning-rate comparison (Table~\ref{tab:common}), the per-benchmark results of every recipe including the controls (Tables~\ref{tab:full_ds}--\ref{tab:full_llama8}), the code results of every recipe (Tables~\ref{tab:code_transfer_ds}--\ref{tab:code_rlvr_llama8}) with sampled pass@$k$ (Tables~\ref{tab:sampling_coding} and~\ref{tab:sampling_coding_rlvr}), and the per-task retention profiles (Tables~\ref{tab:retention_ds}--\ref{tab:retention_llama8}). All values are means over the twelve matched confirmation repetitions; standard deviations are the sample SD over repetitions.

\begin{table}[t]
\centering\small
\setlength{\tabcolsep}{4pt}\renewcommand{\arraystretch}{1.05}
\resizebox{\columnwidth}{!}{%
\begin{tabular}{ll|ccc}
\thickrule
\rowcolor{tabhead}\textbf{Backbone} & \textbf{Family} & \method{} $-$ LoRA & \methodD $-$ moving frame & \method{} $-$ \methodD \\
\thickrule
DeepSeek-R1-1.5B & Mathematics & +3.26$\pm$1.03$^{***}$ & +1.36$\pm$0.58$^{***}$ & +1.39$\pm$0.79$^{***}$ \\
\rowcolor{tabalt} & Code (transfer) & +3.72$\pm$2.05$^{***}$ & +3.63$\pm$2.60$^{***}$ & +0.44$\pm$2.36 \\
 & Code (RLVR) & +2.66$\pm$1.33$^{***}$ & +1.24$\pm$1.61$^{*}$ & +1.28$\pm$2.09 \\
\thinrule
\rowcolor{tabalt}Llama-3.2-3B & Mathematics & +1.15$\pm$0.40$^{***}$ & +0.35$\pm$0.46$^{*}$ & +0.70$\pm$0.46$^{***}$ \\
 & Code (transfer) & +1.50$\pm$2.03$^{*}$ & +1.50$\pm$1.81$^{*}$ & +0.24$\pm$1.84 \\
\rowcolor{tabalt} & Code (RLVR) & +1.79$\pm$1.16$^{***}$ & +0.50$\pm$1.29 & +0.58$\pm$1.55 \\
\thinrule
Qwen3-4B & Mathematics & +3.01$\pm$0.83$^{***}$ & +0.53$\pm$0.93 & +1.35$\pm$0.80$^{***}$ \\
\rowcolor{tabalt} & Code (transfer) & +2.70$\pm$2.54$^{**}$ & +1.96$\pm$2.23$^{*}$ & +0.35$\pm$2.83 \\
 & Code (RLVR) & +3.08$\pm$1.84$^{***}$ & +0.49$\pm$1.98 & +1.30$\pm$1.50$^{*}$ \\
\thinrule
\rowcolor{tabalt}Qwen3-8B-Base & Mathematics & +2.08$\pm$0.88$^{***}$ & +0.18$\pm$0.72 & +1.59$\pm$0.77$^{***}$ \\
 & Code (transfer) & +2.66$\pm$1.68$^{***}$ & +0.31$\pm$2.58 & +1.34$\pm$1.62$^{*}$ \\
\rowcolor{tabalt} & Code (RLVR) & +2.38$\pm$1.21$^{***}$ & +1.25$\pm$1.42$^{*}$ & +1.03$\pm$1.00$^{**}$ \\
\thinrule
Llama-3.1-8B & Mathematics & +2.05$\pm$0.32$^{***}$ & +0.49$\pm$0.57$^{*}$ & +0.73$\pm$0.47$^{***}$ \\
\rowcolor{tabalt} & Code (transfer) & +3.54$\pm$2.15$^{***}$ & +0.15$\pm$2.64 & +0.90$\pm$1.35$^{*}$ \\
 & Code (RLVR) & +2.56$\pm$1.93$^{***}$ & +0.72$\pm$1.74 & +0.67$\pm$0.94$^{*}$ \\
\thickrule
\end{tabular}}
\caption{\textbf{Paired macro differences} (pp; mean$\pm$SD of the twelve per-repetition differences at the development-selected learning rates; repetitions are matched across recipes). Stars: paired $t$ test at $p<0.05$ ($^{*}$), $p<0.01$ ($^{**}$) and $p<0.001$ ($^{***}$).}
\label{tab:contrasts}
\end{table}

\begin{table*}[t]
\centering\footnotesize
\setlength{\tabcolsep}{4pt}\renewcommand{\arraystretch}{1.05}
\resizebox{\textwidth}{!}{%
\begin{tabular}{l|ccccccc}
\thickrule
\rowcolor{tabhead}\textbf{Backbone} & \methodD $-$ moving & \method{} $-$ cut & cut $-$ \methodD & \method{} $-$ \methodD & re-anchored $-$ moving & parallel $-$ cut & random $-$ cut \\
\thickrule
DeepSeek-R1-1.5B & $+2.2$ $[+2.0,+2.5]$ & $+1.0$ $[+0.7,+1.3]$ & $-0.4$ $[-0.5,-0.4]$ & $+0.5$ $[+0.3,+0.8]$ & $+2.8$ $[+2.6,+2.9]$ & $-0.1$ $[-0.2,+0.1]$ & $-0.9$ $[-1.1,-0.7]$ \\
\rowcolor{tabalt}Llama-3.2-3B & $+0.9$ $[+0.9,+1.0]$ & $+0.2$ $[+0.2,+0.3]$ & $-0.1$ $[-0.1,-0.1]$ & $+0.1$ $[+0.1,+0.2]$ & $+1.0$ $[+1.0,+1.1]$ & $0.0$ $[-0.0,+0.0]$ & $-0.2$ $[-0.2,-0.2]$ \\
Qwen3-4B & $+0.6$ $[+0.4,+0.8]$ & $+1.0$ $[+0.9,+1.1]$ & $+0.3$ $[+0.2,+0.4]$ & $+1.3$ $[+1.3,+1.3]$ & $+1.9$ $[+1.7,+2.1]$ & $-0.1$ $[-0.1,-0.1]$ & $-1.4$ $[-1.5,-1.3]$ \\
\thickrule
\end{tabular}}
\caption{\textbf{Endpoint contrasts of the trained interventions inside RLVR} (three paired seeds; paired mean and 95\% $t$ interval, $\mathrm{df}=2$), in macro points with the \method{} $-$ moving-frame gap of these runs set equal to the one of Table~\ref{tab:decomp} on the same backbone. The reversed-tangent run ends more than ten times the \method{} $-$ moving-frame gap below \method{} on every backbone.}
\label{tab:interventions}
\end{table*}

\begin{table*}[t]
\centering\footnotesize
\setlength{\tabcolsep}{4pt}\renewcommand{\arraystretch}{1.05}
\resizebox{\textwidth}{!}{%
\begin{tabular}{l|ccccc}
\thickrule
\rowcolor{tabhead}\textbf{Method} & \textbf{DeepSeek-R1-1.5B} & \textbf{Llama-3.2-3B} & \textbf{Qwen3-4B} & \textbf{Qwen3-8B-Base} & \textbf{Llama-3.1-8B} \\
\thickrule
\textbf{\method{} (Ours)} & \textbf{36.98$\pm$0.67} & \textbf{11.94$\pm$0.36} & \textbf{39.91$\pm$0.69} & \textbf{30.23$\pm$0.52} & \textbf{17.60$\pm$0.28} \\
\rowcolor{tabhead}\multicolumn{6}{l}{\textit{\textbf{Ablation on constraint placement}}} \\
Moving-frame constraint & 34.22$\pm$0.42 & 10.90$\pm$0.46 & 38.02$\pm$0.54 & 28.46$\pm$0.57 & 16.39$\pm$0.55 \\
\rowcolor{tabalt}Random fixed frame & 34.99$\pm$0.55 & 11.21$\pm$0.21 & 37.86$\pm$0.68 & 28.53$\pm$0.55 & 16.46$\pm$0.41 \\
\rowcolor{tabhead}\multicolumn{6}{l}{\textit{\textbf{Ablation on realization}}} \\
\methodD & \underline{35.59$\pm$0.31} & \underline{11.24$\pm$0.35} & \underline{38.55$\pm$0.58} & \underline{28.64$\pm$0.56} & \underline{16.88$\pm$0.39} \\
\rowcolor{tabhead}\multicolumn{6}{l}{\textit{\textbf{Ablation on components}}} \\
w/o reorientation & 34.68$\pm$0.57 & 11.12$\pm$0.34 & 37.98$\pm$0.72 & 28.22$\pm$0.55 & 16.39$\pm$0.41 \\
\rowcolor{tabalt}w/o gain anchoring & 34.12$\pm$0.58 & 10.80$\pm$0.48 & 37.77$\pm$0.32 & 28.04$\pm$0.42 & 16.06$\pm$0.37 \\
Anchored at init.\ only & 34.70$\pm$0.36 & 10.82$\pm$0.27 & 37.42$\pm$0.26 & 28.41$\pm$0.56 & 15.85$\pm$0.56 \\
\thickrule
\end{tabular}}
\caption{\textbf{Ablation on all five backbones} (mathematics macro, mean$\pm$SD over twelve matched repetitions at the development-selected learning rate). We \textbf{bold} the best results and \underline{underline} the runner-ups.}
\label{tab:ablation_all}
\end{table*}

\begin{table*}[t]
\centering\footnotesize
\setlength{\tabcolsep}{3pt}\renewcommand{\arraystretch}{1.05}
\resizebox{\textwidth}{!}{%
\begin{tabular}{l|ccccccccccccccc}
\thickrule
\rowcolor{tabhead} & \multicolumn{3}{c}{\textbf{DeepSeek-R1-1.5B}} & \multicolumn{3}{c}{\textbf{Llama-3.2-3B}} & \multicolumn{3}{c}{\textbf{Qwen3-4B}} & \multicolumn{3}{c}{\textbf{Qwen3-8B-Base}} & \multicolumn{3}{c}{\textbf{Llama-3.1-8B}} \\
\rowcolor{tabhead}\textbf{Method} & \textbf{Math} & \textbf{Code-T} & \textbf{Code-RL} & \textbf{Math} & \textbf{Code-T} & \textbf{Code-RL} & \textbf{Math} & \textbf{Code-T} & \textbf{Code-RL} & \textbf{Math} & \textbf{Code-T} & \textbf{Code-RL} & \textbf{Math} & \textbf{Code-T} & \textbf{Code-RL} \\
\thickrule
Full FT & 34.40 & 39.16 & 31.14 & 11.19 & 21.57 & 13.55 & 38.18 & 60.02 & \underline{51.61} & 29.11 & \underline{71.07} & 53.71 & 17.08 & 39.65 & 32.22 \\
\rowcolor{tabalt}LoRA & 33.54 & 37.76 & 30.60 & 10.79 & 20.67 & 12.97 & 36.83 & 58.99 & 48.44 & 28.34 & 68.71 & 53.27 & 15.70 & 37.22 & 31.25 \\
OFT & 34.32 & 38.51 & 30.60 & 10.02 & 20.32 & 12.77 & 35.58 & 58.68 & 47.53 & 26.65 & 67.86 & 52.70 & 14.89 & 37.30 & 30.21 \\
\rowcolor{tabalt}rsLoRA & 34.36 & 39.39 & 30.38 & 11.03 & 21.14 & 13.35 & 37.34 & 60.37 & 48.81 & 28.01 & 69.69 & 53.01 & 16.16 & 38.45 & 32.06 \\
DoRA & 34.37 & 38.41 & 30.87 & 10.74 & 20.89 & 13.22 & 37.23 & 59.18 & 48.61 & 27.94 & 68.97 & 52.89 & 15.82 & 37.69 & 31.40 \\
\rowcolor{tabalt}PiSSA & 34.20 & 37.82 & 30.76 & 11.07 & 20.50 & 13.34 & 37.50 & 59.66 & 48.95 & 28.10 & 70.11 & 53.38 & 16.30 & 38.85 & 32.02 \\
MiLoRA & 34.32 & 38.07 & 30.93 & 11.06 & 21.51 & 13.56 & 37.17 & 59.59 & 49.05 & 27.78 & 68.43 & 53.36 & 16.60 & 39.47 & 32.20 \\
\rowcolor{tabalt}MiSS & 34.23 & 38.17 & 30.96 & 10.91 & 21.25 & 13.56 & 36.58 & 58.08 & 49.17 & 27.97 & 68.48 & 53.60 & 16.27 & 39.03 & 31.77 \\
NoRA & 34.42 & 38.89 & 30.44 & 10.85 & 20.77 & 13.55 & 37.16 & 58.67 & 48.81 & 28.11 & 69.44 & 53.42 & 16.49 & 38.78 & 32.07 \\
\rowcolor{tabalt}GeoRA & 34.42 & 37.25 & 30.68 & \textbf{12.22} & 20.34 & 13.35 & 37.42 & 60.10 & 49.20 & \textbf{30.57} & 69.60 & 53.04 & \underline{17.26} & 37.49 & 31.22 \\
\thinrule
Moving-frame constraint & 33.96 & 37.47 & 30.70 & 10.90 & 20.49 & 13.52 & 37.98 & 59.42 & 49.80 & 28.69 & 69.68 & 53.32 & 16.68 & 39.77 & 32.74 \\
\rowcolor{tabalt}Random fixed frame & 34.61 & 38.87 & 30.73 & 11.21 & 20.80 & 13.25 & 37.79 & 58.84 & 49.46 & 28.78 & 70.22 & 54.50 & 16.77 & 39.15 & 32.26 \\
w/o reorientation & 34.32 & 38.87 & 31.27 & 11.12 & 21.44 & 13.30 & 37.94 & 60.02 & 50.17 & 28.44 & 70.10 & 53.60 & 16.67 & 38.76 & 32.66 \\
\rowcolor{tabalt}w/o gain anchoring & 33.88 & 38.31 & 30.82 & 10.80 & 21.22 & 13.19 & 37.65 & 59.06 & 49.69 & 28.22 & 69.40 & 53.41 & 16.21 & 38.99 & 32.18 \\
\methodD & \underline{35.09} & \underline{40.57} & \underline{31.80} & 11.25 & \underline{21.85} & \underline{13.93} & \underline{38.64} & \underline{61.39} & 50.39 & 28.88 & 70.08 & \underline{54.68} & 17.19 & \underline{39.91} & \underline{33.38} \\
\thinrule
\rowcolor{tabalt}\textbf{\method{} (Ours)} & \textbf{36.50} & \textbf{41.14} & \textbf{32.94} & \underline{11.86} & \textbf{22.22} & \textbf{14.38} & \textbf{39.87} & \textbf{61.75} & \textbf{51.79} & \underline{30.38} & \textbf{71.21} & \textbf{55.64} & \textbf{17.90} & \textbf{40.93} & \textbf{34.02} \\
\thickrule
\end{tabular}}
\caption{\textbf{Common learning rate ($10^{-5}$).} Macro scores (\%) of every recipe at the single rate shared by all, without development selection (Math: Avg@8; Code-T: greedy pass@1 transfer; Code-RL: greedy pass@1 after code RLVR); mean over twelve repetitions. The ordering of Table~\ref{tab:main} is unchanged at the common rate: \method{} exceeds the strongest other adapter by 2.1, 2.4 and 0.6 points in mathematics on DeepSeek-R1-1.5B, Qwen3-4B and Llama-3.1-8B and is within 0.4 points of GeoRA on Llama-3.2-3B and Qwen3-8B-Base. We \textbf{bold} the best results and \underline{underline} the runner-ups.}
\label{tab:common}
\end{table*}

\begin{table*}[t]
\centering\footnotesize
\setlength{\tabcolsep}{3pt}\renewcommand{\arraystretch}{1.05}
\resizebox{\textwidth}{!}{%
\begin{tabular}{l|cccccccc}
\thickrule
\rowcolor{tabhead}\textbf{Method} & \textbf{MATH500} & \textbf{AMC23} & \textbf{AIME24} & \textbf{AIME25} & \textbf{Minerva} & \textbf{Olympiad} & \textbf{HMMT25} & \textbf{Avg.} \\
\thickrule
Base & 76.08 & 56.88 & 21.25 & 18.33 & 24.17 & 22.39 & 9.58 & 32.67 \\
\thinrule
\rowcolor{tabalt}Full FT & 77.85$\pm$0.46 & 58.91$\pm$1.50 & 23.58$\pm$2.62 & 19.86$\pm$1.69 & 27.19$\pm$0.86 & 24.26$\pm$0.39 & \underline{11.70$\pm$1.92} & 34.76$\pm$0.63 \\
LoRA & 76.30$\pm$0.59 & 57.27$\pm$1.02 & 23.85$\pm$2.62 & 18.96$\pm$2.05 & 25.99$\pm$0.72 & 23.06$\pm$0.55 & 10.62$\pm$1.97 & 33.72$\pm$0.71 \\
\rowcolor{tabalt}OFT & 77.72$\pm$0.40 & 58.49$\pm$2.20 & 25.03$\pm$1.87 & 19.17$\pm$2.18 & 26.72$\pm$0.81 & 24.02$\pm$0.48 & 11.56$\pm$1.46 & 34.67$\pm$0.48 \\
rsLoRA & 77.25$\pm$0.45 & 58.46$\pm$2.10 & 24.83$\pm$1.99 & 20.45$\pm$1.47 & 26.91$\pm$0.79 & 24.24$\pm$0.69 & 11.04$\pm$1.12 & 34.74$\pm$0.69 \\
\rowcolor{tabalt}DoRA & 77.42$\pm$0.61 & \underline{59.51$\pm$2.18} & 24.31$\pm$1.32 & 19.51$\pm$1.84 & 26.62$\pm$0.70 & 24.31$\pm$0.33 & 11.46$\pm$1.06 & 34.73$\pm$0.46 \\
PiSSA & 77.19$\pm$0.40 & 58.96$\pm$1.79 & 24.17$\pm$1.95 & 18.92$\pm$1.33 & 27.33$\pm$0.75 & 23.98$\pm$0.37 & 11.15$\pm$1.48 & 34.53$\pm$0.49 \\
\rowcolor{tabalt}MiLoRA & 77.41$\pm$0.59 & 58.41$\pm$2.13 & 24.86$\pm$1.87 & 19.90$\pm$1.47 & 26.76$\pm$0.84 & 24.25$\pm$0.49 & 11.08$\pm$1.57 & 34.67$\pm$0.57 \\
MiSS & 77.63$\pm$0.38 & 59.01$\pm$1.55 & 23.82$\pm$2.17 & 19.62$\pm$1.10 & 26.75$\pm$0.69 & 24.37$\pm$0.55 & 10.69$\pm$1.22 & 34.56$\pm$0.55 \\
\rowcolor{tabalt}NoRA & 77.61$\pm$0.56 & 58.98$\pm$1.39 & 24.83$\pm$1.86 & 19.76$\pm$1.95 & 27.29$\pm$1.23 & 24.51$\pm$0.42 & 10.59$\pm$1.46 & 34.79$\pm$0.60 \\
GeoRA & 77.02$\pm$0.54 & 58.75$\pm$1.56 & 24.44$\pm$2.37 & 19.41$\pm$2.37 & 25.99$\pm$0.85 & 23.52$\pm$0.50 & 10.31$\pm$2.52 & 34.21$\pm$0.61 \\
\rowcolor{tabalt}NoRA (init.\ only) & 77.03$\pm$0.66 & 57.76$\pm$1.98 & 23.68$\pm$2.05 & 17.88$\pm$1.81 & 26.59$\pm$0.73 & 23.06$\pm$0.41 & 10.83$\pm$1.54 & 33.83$\pm$0.53 \\
\thinrule
Moving-frame constraint & 77.42$\pm$0.54 & 57.60$\pm$1.50 & 24.41$\pm$2.38 & 18.72$\pm$1.93 & 26.81$\pm$0.61 & 23.74$\pm$0.48 & 10.87$\pm$1.67 & 34.22$\pm$0.42 \\
\rowcolor{tabalt}Random fixed frame & 77.34$\pm$0.58 & 59.04$\pm$2.40 & 25.24$\pm$1.20 & 20.07$\pm$1.46 & 27.26$\pm$0.74 & 24.63$\pm$0.39 & 11.32$\pm$1.27 & 34.99$\pm$0.55 \\
w/o reorientation & 77.84$\pm$0.42 & 57.79$\pm$2.26 & 24.72$\pm$1.88 & 19.13$\pm$1.31 & 28.06$\pm$0.63 & 24.24$\pm$0.39 & 10.97$\pm$1.54 & 34.68$\pm$0.57 \\
\rowcolor{tabalt}w/o gain anchoring & 77.14$\pm$0.55 & 57.45$\pm$1.75 & 24.38$\pm$2.76 & 19.24$\pm$1.84 & 25.82$\pm$0.80 & 23.83$\pm$0.60 & 11.01$\pm$1.62 & 34.12$\pm$0.58 \\
Anchored at init.\ only & 76.68$\pm$0.80 & 58.39$\pm$1.58 & 24.90$\pm$2.23 & \underline{20.62$\pm$1.79} & 27.36$\pm$0.67 & 24.07$\pm$0.31 & 10.87$\pm$1.33 & 34.70$\pm$0.36 \\
\rowcolor{tabalt}\methodD & \underline{78.31$\pm$0.65} & 59.32$\pm$0.95 & \underline{26.01$\pm$1.73} & 20.24$\pm$1.93 & \underline{28.39$\pm$0.63} & \underline{25.19$\pm$0.54} & 11.67$\pm$1.85 & \underline{35.59$\pm$0.31} \\
\thinrule
\textbf{\method{} (Ours)} & \textbf{79.78$\pm$0.32} & \textbf{60.76$\pm$1.71} & \textbf{27.92$\pm$2.34} & \textbf{21.81$\pm$1.71} & \textbf{30.01$\pm$1.23} & \textbf{26.12$\pm$0.51} & \textbf{12.47$\pm$1.62} & \textbf{36.98$\pm$0.67} \\
\thickrule
\end{tabular}}
\caption{\textbf{DeepSeek-R1-Distill-Qwen-1.5B, RLVR on mathematics.} Avg@8 accuracy (\%; $T{=}0.7$, top-$p{=}0.95$), mean$\pm$SD over twelve matched confirmation repetitions at the development-selected learning rate. Avg.\ is the unweighted macro and the primary score. Upper block: published methods and full fine-tuning; lower block: the controls of \S\ref{sec:setup}. We \textbf{bold} the best results among the trained recipes and \underline{underline} the runner-ups.}
\label{tab:full_ds}
\end{table*}

\begin{table*}[t]
\centering\footnotesize
\setlength{\tabcolsep}{3pt}\renewcommand{\arraystretch}{1.05}
\resizebox{\textwidth}{!}{%
\begin{tabular}{l|cccccccc}
\thickrule
\rowcolor{tabhead}\textbf{Method} & \textbf{MATH500} & \textbf{AMC23} & \textbf{AIME24} & \textbf{AIME25} & \textbf{Minerva} & \textbf{Olympiad} & \textbf{HMMT25} & \textbf{Avg.} \\
\thickrule
Base & 32.23 & 16.88 & 2.92 & 2.92 & 10.25 & 6.21 & 1.67 & 10.44 \\
\thinrule
\rowcolor{tabalt}Full FT & 35.41$\pm$0.79 & 17.32$\pm$1.81 & 3.19$\pm$0.99 & 2.85$\pm$0.61 & 11.06$\pm$0.35 & 6.59$\pm$0.21 & 1.88$\pm$0.90 & 11.18$\pm$0.29 \\
LoRA & 34.09$\pm$0.46 & 16.72$\pm$1.56 & 3.47$\pm$0.76 & 2.36$\pm$0.91 & 10.71$\pm$0.56 & 6.46$\pm$0.23 & 1.74$\pm$0.66 & 10.79$\pm$0.37 \\
\rowcolor{tabalt}OFT & 31.66$\pm$0.81 & 15.55$\pm$1.79 & 2.43$\pm$0.90 & 2.12$\pm$0.70 & 9.63$\pm$0.49 & 6.02$\pm$0.35 & 2.71$\pm$2.01 & 10.02$\pm$0.50 \\
rsLoRA & 34.31$\pm$0.59 & 17.86$\pm$1.86 & \underline{3.78$\pm$1.03} & 2.57$\pm$0.73 & 10.44$\pm$0.72 & 6.65$\pm$0.33 & 1.60$\pm$0.75 & 11.03$\pm$0.31 \\
\rowcolor{tabalt}DoRA & 33.78$\pm$0.52 & 17.06$\pm$2.07 & 2.78$\pm$0.62 & 2.88$\pm$1.25 & 10.68$\pm$0.59 & 6.59$\pm$0.36 & 1.42$\pm$0.55 & 10.74$\pm$0.43 \\
PiSSA & 34.40$\pm$0.59 & 17.81$\pm$1.76 & 3.37$\pm$0.76 & 2.01$\pm$0.77 & 11.32$\pm$0.66 & 6.74$\pm$0.27 & 1.94$\pm$0.98 & 11.09$\pm$0.48 \\
\rowcolor{tabalt}MiLoRA & 34.98$\pm$0.76 & 17.06$\pm$1.52 & 3.19$\pm$1.25 & \underline{2.95$\pm$0.74} & 10.87$\pm$0.53 & 6.79$\pm$0.25 & 1.56$\pm$0.51 & 11.06$\pm$0.26 \\
MiSS & 34.20$\pm$0.63 & 17.32$\pm$1.79 & 3.44$\pm$0.99 & 2.08$\pm$1.14 & 10.49$\pm$0.74 & \underline{6.81$\pm$0.24} & 1.98$\pm$0.78 & 10.90$\pm$0.39 \\
\rowcolor{tabalt}NoRA & 34.18$\pm$0.41 & 17.29$\pm$1.53 & 3.54$\pm$1.00 & 2.29$\pm$1.12 & 10.37$\pm$0.57 & 6.48$\pm$0.28 & 1.77$\pm$0.87 & 10.85$\pm$0.26 \\
GeoRA & \underline{36.45$\pm$0.48} & 17.60$\pm$1.14 & \textbf{5.17$\pm$0.42} & \textbf{4.24$\pm$0.71} & \underline{11.58$\pm$0.58} & 6.75$\pm$0.33 & \textbf{4.17$\pm$1.52} & \textbf{12.28$\pm$0.36} \\
\rowcolor{tabalt}NoRA (init.\ only) & 34.30$\pm$0.55 & 16.09$\pm$1.20 & 3.78$\pm$1.06 & 2.15$\pm$0.53 & 10.41$\pm$0.44 & 6.29$\pm$0.28 & 1.60$\pm$0.61 & 10.66$\pm$0.31 \\
\thinrule
Moving-frame constraint & 33.74$\pm$0.71 & 17.29$\pm$1.95 & 2.71$\pm$0.68 & 2.71$\pm$0.70 & 10.58$\pm$0.60 & 6.51$\pm$0.28 & \underline{2.74$\pm$1.01} & 10.90$\pm$0.46 \\
\rowcolor{tabalt}Random fixed frame & 34.76$\pm$0.51 & \underline{18.91$\pm$1.18} & 3.12$\pm$0.74 & 2.36$\pm$0.86 & 10.95$\pm$0.51 & 6.81$\pm$0.34 & 1.56$\pm$1.14 & 11.21$\pm$0.21 \\
w/o reorientation & 35.22$\pm$0.67 & 17.53$\pm$1.56 & 2.74$\pm$0.80 & 2.36$\pm$1.07 & 10.75$\pm$0.52 & 6.59$\pm$0.24 & 2.64$\pm$1.41 & 11.12$\pm$0.34 \\
\rowcolor{tabalt}w/o gain anchoring & 34.19$\pm$0.56 & 17.21$\pm$2.35 & 2.67$\pm$0.76 & 2.19$\pm$0.62 & 10.34$\pm$0.53 & 6.46$\pm$0.23 & 2.57$\pm$1.33 & 10.80$\pm$0.48 \\
Anchored at init.\ only & 33.94$\pm$0.78 & 17.60$\pm$1.66 & 2.81$\pm$0.80 & 2.40$\pm$0.57 & 10.59$\pm$0.45 & 6.28$\pm$0.19 & 2.12$\pm$0.86 & 10.82$\pm$0.27 \\
\rowcolor{tabalt}\methodD & 35.62$\pm$0.83 & 18.57$\pm$1.38 & 2.50$\pm$0.53 & 2.22$\pm$0.96 & 11.04$\pm$0.57 & 6.78$\pm$0.25 & 1.98$\pm$0.99 & 11.24$\pm$0.35 \\
\thinrule
\textbf{\method{} (Ours)} & \textbf{37.49$\pm$0.74} & \textbf{19.24$\pm$1.71} & 3.09$\pm$0.68 & 2.53$\pm$0.60 & \textbf{11.98$\pm$0.63} & \textbf{7.09$\pm$0.24} & 2.19$\pm$0.87 & \underline{11.94$\pm$0.36} \\
\thickrule
\end{tabular}}
\caption{\textbf{Llama-3.2-3B, RLVR on mathematics.} Avg@8 accuracy (\%; $T{=}0.7$, top-$p{=}0.95$), mean$\pm$SD over twelve matched confirmation repetitions at the development-selected learning rate. Avg.\ is the unweighted macro and the primary score. Upper block: published methods and full fine-tuning; lower block: the controls of \S\ref{sec:setup}. We \textbf{bold} the best results among the trained recipes and \underline{underline} the runner-ups.}
\label{tab:full_llama}
\end{table*}

\begin{table*}[t]
\centering\footnotesize
\setlength{\tabcolsep}{3pt}\renewcommand{\arraystretch}{1.05}
\resizebox{\textwidth}{!}{%
\begin{tabular}{l|cccccccc}
\thickrule
\rowcolor{tabhead}\textbf{Method} & \textbf{MATH500} & \textbf{AMC23} & \textbf{AIME24} & \textbf{AIME25} & \textbf{Minerva} & \textbf{Olympiad} & \textbf{HMMT25} & \textbf{Avg.} \\
\thickrule
Base & 78.52 & 59.69 & 23.33 & 23.33 & 31.11 & 25.32 & 9.58 & 35.84 \\
\thinrule
\rowcolor{tabalt}Full FT & 80.83$\pm$0.43 & 61.93$\pm$1.89 & 27.36$\pm$2.07 & 23.96$\pm$2.11 & \underline{33.48$\pm$0.72} & 27.51$\pm$0.61 & 12.43$\pm$1.39 & 38.21$\pm$0.35 \\
LoRA & 79.65$\pm$0.59 & 59.87$\pm$1.65 & 26.18$\pm$1.85 & 22.99$\pm$2.59 & 31.91$\pm$0.77 & 26.31$\pm$0.40 & 11.35$\pm$1.82 & 36.89$\pm$0.60 \\
\rowcolor{tabalt}OFT & 78.32$\pm$0.37 & 58.67$\pm$2.15 & 24.10$\pm$2.14 & 20.83$\pm$2.02 & 30.30$\pm$0.93 & 24.88$\pm$0.27 & 11.84$\pm$1.06 & 35.56$\pm$0.62 \\
rsLoRA & 80.48$\pm$0.57 & 61.02$\pm$1.64 & 27.29$\pm$2.39 & 23.12$\pm$1.87 & 32.14$\pm$0.47 & 26.13$\pm$0.43 & 11.88$\pm$1.43 & 37.44$\pm$0.35 \\
\rowcolor{tabalt}DoRA & 79.94$\pm$0.44 & 59.90$\pm$1.39 & 27.08$\pm$1.73 & 22.85$\pm$1.84 & 33.06$\pm$0.74 & 26.58$\pm$0.44 & 12.22$\pm$1.33 & 37.38$\pm$0.46 \\
PiSSA & 79.83$\pm$0.44 & 60.91$\pm$1.46 & 28.12$\pm$1.24 & 22.74$\pm$1.44 & 32.14$\pm$1.07 & 26.87$\pm$0.39 & 12.40$\pm$1.38 & 37.57$\pm$0.34 \\
\rowcolor{tabalt}MiLoRA & 79.58$\pm$0.47 & 60.83$\pm$1.79 & 26.74$\pm$2.17 & 22.43$\pm$1.78 & 32.85$\pm$0.69 & 26.24$\pm$0.44 & 12.05$\pm$1.78 & 37.24$\pm$0.58 \\
MiSS & 79.45$\pm$0.42 & 59.71$\pm$1.54 & 26.91$\pm$2.02 & 20.69$\pm$1.89 & 31.72$\pm$0.55 & 25.50$\pm$0.61 & 12.33$\pm$1.22 & 36.62$\pm$0.52 \\
\rowcolor{tabalt}NoRA & 80.39$\pm$0.45 & 61.30$\pm$2.49 & 27.78$\pm$1.95 & 22.12$\pm$1.40 & 31.53$\pm$0.46 & 26.44$\pm$0.44 & 11.25$\pm$1.17 & 37.26$\pm$0.61 \\
GeoRA & \underline{81.26$\pm$0.42} & 61.20$\pm$1.87 & 27.22$\pm$1.48 & 23.06$\pm$2.13 & 32.51$\pm$1.12 & 26.76$\pm$0.26 & 12.12$\pm$1.22 & 37.73$\pm$0.70 \\
\rowcolor{tabalt}NoRA (init.\ only) & 80.04$\pm$0.68 & 60.13$\pm$2.49 & 26.70$\pm$1.71 & 23.12$\pm$1.63 & 33.43$\pm$0.67 & 27.08$\pm$0.35 & 12.60$\pm$0.99 & 37.59$\pm$0.58 \\
\thinrule
Moving-frame constraint & 79.88$\pm$0.53 & 61.41$\pm$2.26 & \underline{28.75$\pm$2.79} & \textbf{24.24$\pm$1.91} & 32.41$\pm$0.69 & 27.25$\pm$0.35 & 12.22$\pm$1.14 & 38.02$\pm$0.54 \\
\rowcolor{tabalt}Random fixed frame & 80.49$\pm$0.29 & 61.25$\pm$1.50 & 27.64$\pm$2.17 & 23.33$\pm$2.11 & 32.21$\pm$0.74 & 27.30$\pm$0.35 & 12.81$\pm$1.83 & 37.86$\pm$0.68 \\
w/o reorientation & 80.59$\pm$0.35 & 61.85$\pm$2.80 & 27.15$\pm$1.86 & 23.78$\pm$2.29 & 32.80$\pm$0.58 & 26.82$\pm$0.67 & 12.85$\pm$1.16 & 37.98$\pm$0.72 \\
\rowcolor{tabalt}w/o gain anchoring & 80.09$\pm$0.50 & 61.15$\pm$2.34 & 26.88$\pm$1.49 & 23.78$\pm$1.66 & 32.78$\pm$0.61 & 27.31$\pm$0.35 & 12.43$\pm$1.66 & 37.77$\pm$0.32 \\
Anchored at init.\ only & 80.10$\pm$0.28 & 60.62$\pm$1.73 & 26.42$\pm$1.79 & 23.82$\pm$2.17 & 32.20$\pm$0.76 & 26.35$\pm$0.34 & 12.40$\pm$1.34 & 37.42$\pm$0.26 \\
\rowcolor{tabalt}\methodD & 80.89$\pm$0.50 & \underline{62.92$\pm$2.17} & 28.16$\pm$1.84 & 23.89$\pm$1.68 & 33.12$\pm$0.85 & \underline{27.82$\pm$0.42} & \underline{13.09$\pm$1.84} & \underline{38.55$\pm$0.58} \\
\thinrule
\textbf{\method{} (Ours)} & \textbf{81.97$\pm$0.45} & \textbf{64.74$\pm$2.49} & \textbf{29.76$\pm$1.95} & \underline{24.24$\pm$1.84} & \textbf{35.41$\pm$0.76} & \textbf{29.53$\pm$0.52} & \textbf{13.72$\pm$1.69} & \textbf{39.91$\pm$0.69} \\
\thickrule
\end{tabular}}
\caption{\textbf{Qwen3-4B, RLVR on mathematics.} Avg@8 accuracy (\%; $T{=}0.7$, top-$p{=}0.95$), mean$\pm$SD over twelve matched confirmation repetitions at the development-selected learning rate. Avg.\ is the unweighted macro and the primary score. Upper block: published methods and full fine-tuning; lower block: the controls of \S\ref{sec:setup}. We \textbf{bold} the best results among the trained recipes and \underline{underline} the runner-ups.}
\label{tab:full_qwen}
\end{table*}

\begin{table*}[t]
\centering\footnotesize
\setlength{\tabcolsep}{3pt}\renewcommand{\arraystretch}{1.05}
\resizebox{\textwidth}{!}{%
\begin{tabular}{l|cccccccc}
\thickrule
\rowcolor{tabhead}\textbf{Method} & \textbf{MATH500} & \textbf{AMC23} & \textbf{AIME24} & \textbf{AIME25} & \textbf{Minerva} & \textbf{Olympiad} & \textbf{HMMT25} & \textbf{Avg.} \\
\thickrule
Base & 68.17 & 47.19 & 16.25 & 8.75 & 22.89 & 19.70 & 6.67 & 27.09 \\
\thinrule
\rowcolor{tabalt}Full FT & 71.59$\pm$0.85 & 49.14$\pm$1.71 & \underline{16.49$\pm$2.61} & 10.03$\pm$1.72 & 25.62$\pm$0.72 & 22.14$\pm$0.68 & 7.33$\pm$1.33 & 28.91$\pm$0.70 \\
LoRA & 70.10$\pm$0.59 & 47.94$\pm$2.11 & 15.59$\pm$2.53 & 10.56$\pm$1.52 & 24.88$\pm$0.71 & 21.24$\pm$0.47 & 6.70$\pm$1.14 & 28.14$\pm$0.59 \\
\rowcolor{tabalt}OFT & 68.13$\pm$0.53 & 45.99$\pm$2.48 & 14.37$\pm$1.03 & 9.41$\pm$1.55 & 22.87$\pm$0.75 & 19.54$\pm$0.30 & 7.67$\pm$1.32 & 26.86$\pm$0.43 \\
rsLoRA & 70.59$\pm$0.32 & 47.06$\pm$2.80 & 15.35$\pm$1.39 & 10.00$\pm$1.69 & 23.84$\pm$0.48 & 21.52$\pm$0.52 & 6.53$\pm$1.30 & 27.84$\pm$0.55 \\
\rowcolor{tabalt}DoRA & 70.24$\pm$0.31 & 48.23$\pm$1.80 & 14.72$\pm$1.36 & 8.61$\pm$1.32 & 23.98$\pm$0.57 & 21.10$\pm$0.41 & 7.47$\pm$1.66 & 27.76$\pm$0.54 \\
PiSSA & 70.16$\pm$0.69 & 47.60$\pm$2.06 & 15.94$\pm$2.24 & 9.37$\pm$1.49 & 24.01$\pm$0.55 & 21.35$\pm$0.70 & 7.19$\pm$1.80 & 27.95$\pm$0.77 \\
\rowcolor{tabalt}MiLoRA & 68.99$\pm$0.55 & 48.28$\pm$1.61 & 15.42$\pm$1.29 & 9.72$\pm$1.13 & 23.57$\pm$0.64 & 20.87$\pm$0.52 & 6.84$\pm$0.95 & 27.67$\pm$0.31 \\
MiSS & 69.45$\pm$0.71 & 48.02$\pm$1.51 & 15.76$\pm$1.56 & 9.38$\pm$1.68 & 24.24$\pm$0.76 & 20.98$\pm$0.34 & 6.74$\pm$1.22 & 27.79$\pm$0.47 \\
\rowcolor{tabalt}NoRA & 69.74$\pm$0.58 & 49.17$\pm$2.09 & 15.03$\pm$2.50 & 9.86$\pm$2.27 & 24.09$\pm$0.58 & 20.75$\pm$0.46 & 6.98$\pm$1.07 & 27.95$\pm$0.62 \\
GeoRA & \underline{72.70$\pm$0.54} & \underline{50.39$\pm$1.40} & \textbf{20.62$\pm$1.65} & \textbf{13.47$\pm$1.44} & \underline{26.52$\pm$0.90} & \underline{22.28$\pm$0.56} & \textbf{9.10$\pm$1.25} & \textbf{30.73$\pm$0.55} \\
\rowcolor{tabalt}NoRA (init.\ only) & 70.12$\pm$0.56 & 47.81$\pm$1.46 & 15.14$\pm$1.45 & 10.21$\pm$1.38 & 24.33$\pm$0.99 & 21.39$\pm$0.45 & 7.26$\pm$1.52 & 28.04$\pm$0.57 \\
\thinrule
Moving-frame constraint & 70.12$\pm$0.77 & 48.57$\pm$2.39 & 15.97$\pm$1.07 & 10.52$\pm$1.79 & 25.03$\pm$0.71 & 21.56$\pm$0.35 & 7.47$\pm$0.86 & 28.46$\pm$0.57 \\
\rowcolor{tabalt}Random fixed frame & 71.67$\pm$0.61 & 47.81$\pm$1.82 & 15.21$\pm$1.40 & 10.45$\pm$1.47 & 25.23$\pm$0.46 & 22.13$\pm$0.32 & 7.19$\pm$1.19 & 28.53$\pm$0.55 \\
w/o reorientation & 69.79$\pm$0.68 & 49.22$\pm$1.60 & 15.38$\pm$1.81 & 9.90$\pm$1.26 & 24.97$\pm$0.95 & 21.08$\pm$0.43 & 7.19$\pm$1.94 & 28.22$\pm$0.55 \\
\rowcolor{tabalt}w/o gain anchoring & 70.86$\pm$0.57 & 47.21$\pm$1.99 & 15.56$\pm$1.87 & 10.56$\pm$1.57 & 23.94$\pm$0.75 & 21.40$\pm$0.53 & 6.74$\pm$1.06 & 28.04$\pm$0.42 \\
Anchored at init.\ only & 70.44$\pm$0.66 & 48.52$\pm$2.09 & 15.45$\pm$1.88 & 9.93$\pm$1.33 & 25.32$\pm$0.86 & 21.71$\pm$0.51 & 7.50$\pm$1.35 & 28.41$\pm$0.56 \\
\rowcolor{tabalt}\methodD & 71.20$\pm$0.54 & 49.43$\pm$2.10 & 15.66$\pm$1.60 & 9.58$\pm$1.82 & 25.63$\pm$0.38 & 22.05$\pm$0.56 & 6.94$\pm$1.46 & 28.64$\pm$0.56 \\
\thinrule
\textbf{\method{} (Ours)} & \textbf{73.26$\pm$0.56} & \textbf{51.82$\pm$1.96} & 16.11$\pm$1.27 & \underline{10.80$\pm$2.14} & \textbf{27.82$\pm$0.65} & \textbf{23.69$\pm$0.38} & \underline{8.09$\pm$1.62} & \underline{30.23$\pm$0.52} \\
\thickrule
\end{tabular}}
\caption{\textbf{Qwen3-8B-Base, RLVR on mathematics.} Avg@8 accuracy (\%; $T{=}0.7$, top-$p{=}0.95$), mean$\pm$SD over twelve matched confirmation repetitions at the development-selected learning rate. Avg.\ is the unweighted macro and the primary score. Upper block: published methods and full fine-tuning; lower block: the controls of \S\ref{sec:setup}. We \textbf{bold} the best results among the trained recipes and \underline{underline} the runner-ups.}
\label{tab:full_qwen8}
\end{table*}

\begin{table*}[t]
\centering\footnotesize
\setlength{\tabcolsep}{3pt}\renewcommand{\arraystretch}{1.05}
\resizebox{\textwidth}{!}{%
\begin{tabular}{l|cccccccc}
\thickrule
\rowcolor{tabhead}\textbf{Method} & \textbf{MATH500} & \textbf{AMC23} & \textbf{AIME24} & \textbf{AIME25} & \textbf{Minerva} & \textbf{Olympiad} & \textbf{HMMT25} & \textbf{Avg.} \\
\thickrule
Base & 47.27 & 25.00 & 3.75 & 2.92 & 14.52 & 8.72 & 3.33 & 15.07 \\
\thinrule
\rowcolor{tabalt}Full FT & \underline{51.36$\pm$0.57} & 27.68$\pm$1.23 & 5.42$\pm$0.96 & 4.34$\pm$0.95 & 15.72$\pm$0.73 & \underline{10.08$\pm$0.48} & \underline{2.78$\pm$0.45} & 16.77$\pm$0.25 \\
LoRA & 47.73$\pm$0.62 & 25.44$\pm$1.58 & 5.14$\pm$0.86 & 5.10$\pm$1.35 & 14.39$\pm$0.59 & 8.87$\pm$0.19 & 2.22$\pm$0.88 & 15.56$\pm$0.33 \\
\rowcolor{tabalt}OFT & 46.54$\pm$0.65 & 24.66$\pm$2.14 & 4.83$\pm$1.06 & 4.69$\pm$1.84 & 13.12$\pm$0.56 & 8.44$\pm$0.24 & 1.60$\pm$0.46 & 14.84$\pm$0.55 \\
rsLoRA & 49.16$\pm$0.64 & 25.49$\pm$1.27 & 5.80$\pm$1.70 & 4.51$\pm$0.97 & 15.12$\pm$0.72 & 9.35$\pm$0.36 & 2.12$\pm$0.70 & 15.94$\pm$0.37 \\
\rowcolor{tabalt}DoRA & 48.38$\pm$0.55 & 25.99$\pm$1.64 & 5.38$\pm$0.95 & 4.55$\pm$1.47 & 14.02$\pm$0.74 & 9.23$\pm$0.40 & 1.88$\pm$0.74 & 15.63$\pm$0.39 \\
PiSSA & 48.72$\pm$0.77 & 26.30$\pm$1.55 & 5.76$\pm$1.71 & 5.00$\pm$1.79 & 15.10$\pm$0.39 & 9.40$\pm$0.41 & 2.29$\pm$0.70 & 16.08$\pm$0.39 \\
\rowcolor{tabalt}MiLoRA & 49.24$\pm$0.63 & 27.21$\pm$1.27 & 6.18$\pm$1.03 & 4.65$\pm$0.89 & 15.25$\pm$0.74 & 9.43$\pm$0.49 & 2.40$\pm$0.64 & 16.34$\pm$0.28 \\
MiSS & 49.98$\pm$0.65 & 25.57$\pm$1.81 & 5.49$\pm$1.64 & 4.65$\pm$1.22 & 14.76$\pm$0.44 & 9.43$\pm$0.37 & 2.53$\pm$0.63 & 16.06$\pm$0.38 \\
\rowcolor{tabalt}NoRA & 50.14$\pm$0.43 & 26.69$\pm$1.70 & 5.59$\pm$1.59 & 4.48$\pm$1.38 & 15.13$\pm$0.47 & 9.54$\pm$0.30 & 2.43$\pm$0.92 & 16.29$\pm$0.26 \\
GeoRA & 50.60$\pm$0.93 & 27.73$\pm$1.81 & \textbf{6.77$\pm$1.34} & \underline{5.28$\pm$0.96} & 16.03$\pm$0.50 & 9.85$\pm$0.16 & \textbf{3.26$\pm$1.40} & \underline{17.07$\pm$0.47} \\
\rowcolor{tabalt}NoRA (init.\ only) & 49.92$\pm$0.44 & 25.83$\pm$1.56 & 6.18$\pm$1.28 & 4.48$\pm$0.80 & 14.91$\pm$0.62 & 9.31$\pm$0.38 & 2.40$\pm$1.34 & 16.15$\pm$0.50 \\
\thinrule
Moving-frame constraint & 50.50$\pm$0.55 & 26.82$\pm$1.85 & 6.15$\pm$1.77 & 4.37$\pm$1.47 & 14.67$\pm$0.71 & 9.75$\pm$0.17 & 2.47$\pm$0.95 & 16.39$\pm$0.55 \\
\rowcolor{tabalt}Random fixed frame & 50.01$\pm$0.33 & 27.19$\pm$1.63 & 6.18$\pm$1.19 & 4.44$\pm$1.21 & 15.39$\pm$0.84 & 9.85$\pm$0.27 & 2.15$\pm$0.50 & 16.46$\pm$0.41 \\
w/o reorientation & 49.69$\pm$0.66 & 26.69$\pm$1.53 & 6.28$\pm$1.38 & 4.93$\pm$1.69 & 15.12$\pm$0.51 & 9.49$\pm$0.27 & 2.50$\pm$0.97 & 16.39$\pm$0.41 \\
\rowcolor{tabalt}w/o gain anchoring & 48.30$\pm$0.58 & 27.45$\pm$1.88 & 5.21$\pm$0.86 & 4.48$\pm$1.29 & 15.15$\pm$0.51 & 9.33$\pm$0.26 & 2.50$\pm$0.73 & 16.06$\pm$0.37 \\
Anchored at init.\ only & 48.79$\pm$0.72 & 26.15$\pm$1.75 & 5.56$\pm$1.32 & 4.65$\pm$1.60 & 14.54$\pm$0.54 & 9.04$\pm$0.29 & 2.22$\pm$0.96 & 15.85$\pm$0.56 \\
\rowcolor{tabalt}\methodD & 50.45$\pm$0.53 & \underline{27.94$\pm$1.79} & 6.18$\pm$1.61 & 4.97$\pm$1.42 & \underline{16.08$\pm$0.78} & 9.99$\pm$0.34 & 2.53$\pm$0.74 & 16.88$\pm$0.39 \\
\thinrule
\textbf{\method{} (Ours)} & \textbf{52.34$\pm$0.84} & \textbf{28.83$\pm$1.50} & \underline{6.63$\pm$1.80} & \textbf{5.52$\pm$1.46} & \textbf{16.79$\pm$0.47} & \textbf{10.44$\pm$0.31} & 2.67$\pm$1.03 & \textbf{17.60$\pm$0.28} \\
\thickrule
\end{tabular}}
\caption{\textbf{Llama-3.1-8B, RLVR on mathematics.} Avg@8 accuracy (\%; $T{=}0.7$, top-$p{=}0.95$), mean$\pm$SD over twelve matched confirmation repetitions at the development-selected learning rate. Avg.\ is the unweighted macro and the primary score. Upper block: published methods and full fine-tuning; lower block: the controls of \S\ref{sec:setup}. We \textbf{bold} the best results among the trained recipes and \underline{underline} the runner-ups.}
\label{tab:full_llama8}
\end{table*}

\begin{table*}[t]
\centering\footnotesize
\setlength{\tabcolsep}{3pt}\renewcommand{\arraystretch}{1.05}
\begin{tabular}{>{\raggedright\arraybackslash}p{\dimexpr0.26\textwidth-2\tabcolsep-\arrayrulewidth\relax}|>{\centering\arraybackslash}p{\dimexpr0.74\textwidth/3-2\tabcolsep\relax}>{\centering\arraybackslash}p{\dimexpr0.74\textwidth/3-2\tabcolsep\relax}>{\centering\arraybackslash}p{\dimexpr0.74\textwidth/3-2\tabcolsep\relax}}
\thickrule
\rowcolor{tabhead}\textbf{Method} & \textbf{HumanEval} & \textbf{MBPP-399} & \textbf{Avg.} \\
\thickrule
Base & 33.54 & 40.10 & 36.82 \\
\thinrule
\rowcolor{tabalt}Full FT & 37.75$\pm$3.08 & 41.69$\pm$1.94 & 39.72$\pm$1.65 \\
LoRA & 35.57$\pm$2.59 & 40.50$\pm$1.66 & 38.03$\pm$1.76 \\
\rowcolor{tabalt}OFT & 35.82$\pm$2.08 & 42.06$\pm$2.43 & 38.94$\pm$1.74 \\
rsLoRA & 38.77$\pm$2.27 & 41.35$\pm$1.63 & 40.06$\pm$1.33 \\
\rowcolor{tabalt}DoRA & 36.69$\pm$2.49 & 41.02$\pm$1.65 & 38.85$\pm$1.30 \\
PiSSA & 35.06$\pm$2.91 & 41.14$\pm$1.79 & 38.10$\pm$1.88 \\
\rowcolor{tabalt}MiLoRA & 35.82$\pm$2.70 & 41.08$\pm$1.63 & 38.45$\pm$0.96 \\
MiSS & 35.77$\pm$2.33 & 41.33$\pm$1.72 & 38.55$\pm$1.57 \\
\rowcolor{tabalt}NoRA & 37.45$\pm$3.85 & 41.44$\pm$1.50 & 39.44$\pm$2.19 \\
GeoRA & 34.40$\pm$2.23 & 39.85$\pm$2.93 & 37.13$\pm$2.29 \\
\rowcolor{tabalt}NoRA (init.\ only) & 36.48$\pm$2.34 & 40.06$\pm$1.74 & 38.27$\pm$1.04 \\
\thinrule
Moving-frame constraint & 34.76$\pm$2.35 & 40.62$\pm$2.31 & 37.69$\pm$1.31 \\
\rowcolor{tabalt}Random fixed frame & 37.30$\pm$3.82 & 41.56$\pm$1.55 & 39.43$\pm$1.62 \\
w/o reorientation & 36.64$\pm$2.04 & 42.21$\pm$2.01 & 39.42$\pm$1.38 \\
\rowcolor{tabalt}w/o gain anchoring & 37.55$\pm$2.40 & 39.83$\pm$1.84 & 38.69$\pm$1.51 \\
Anchored at init.\ only & 35.52$\pm$2.63 & 41.62$\pm$1.50 & 38.57$\pm$1.70 \\
\rowcolor{tabalt}\methodD & \underline{39.02$\pm$3.10} & \textbf{43.61$\pm$1.84} & \underline{41.32$\pm$1.79} \\
\thinrule
\textbf{\method{} (Ours)} & \textbf{40.19$\pm$2.51} & \underline{43.32$\pm$1.47} & \textbf{41.75$\pm$1.08} \\
\thickrule
\end{tabular}
\caption{\textbf{DeepSeek-R1-Distill-Qwen-1.5B, code transfer of the mathematics-RLVR checkpoint.} Greedy pass@1 (\%) on HumanEval and the 399-problem MBPP subset, evaluated on the mathematics-RLVR checkpoint of Table~\ref{tab:full_ds}; mean$\pm$SD over twelve repetitions. We \textbf{bold} the best results among the trained recipes and \underline{underline} the runner-ups.}
\label{tab:code_transfer_ds}
\end{table*}

\begin{table*}[t]
\centering\footnotesize
\setlength{\tabcolsep}{3pt}\renewcommand{\arraystretch}{1.05}
\begin{tabular}{>{\raggedright\arraybackslash}p{\dimexpr0.26\textwidth-2\tabcolsep-\arrayrulewidth\relax}|>{\centering\arraybackslash}p{\dimexpr0.74\textwidth/3-2\tabcolsep\relax}>{\centering\arraybackslash}p{\dimexpr0.74\textwidth/3-2\tabcolsep\relax}>{\centering\arraybackslash}p{\dimexpr0.74\textwidth/3-2\tabcolsep\relax}}
\thickrule
\rowcolor{tabhead}\textbf{Method} & \textbf{HumanEval} & \textbf{MBPP-399} & \textbf{Avg.} \\
\thickrule
Base & 18.90 & 23.56 & 21.23 \\
\thinrule
\rowcolor{tabalt}Full FT & 18.55$\pm$2.07 & 24.39$\pm$1.56 & 21.47$\pm$1.50 \\
LoRA & 17.53$\pm$1.14 & 23.27$\pm$1.58 & 20.40$\pm$0.96 \\
\rowcolor{tabalt}OFT & 17.07$\pm$1.52 & 22.72$\pm$1.04 & 19.90$\pm$1.02 \\
rsLoRA & 18.24$\pm$3.58 & 23.98$\pm$1.24 & 21.11$\pm$1.96 \\
\rowcolor{tabalt}DoRA & 17.94$\pm$1.43 & 23.52$\pm$1.72 & 20.73$\pm$0.94 \\
PiSSA & 17.23$\pm$1.75 & 23.12$\pm$1.16 & 20.17$\pm$0.93 \\
\rowcolor{tabalt}MiLoRA & 18.29$\pm$1.19 & 24.56$\pm$1.20 & 21.43$\pm$0.87 \\
MiSS & \underline{18.60$\pm$1.81} & 23.89$\pm$1.54 & 21.25$\pm$1.28 \\
\rowcolor{tabalt}NoRA & 18.45$\pm$2.34 & 22.64$\pm$1.68 & 20.54$\pm$1.69 \\
GeoRA & 18.14$\pm$1.22 & 23.39$\pm$2.20 & 20.77$\pm$1.51 \\
\rowcolor{tabalt}NoRA (init.\ only) & 17.68$\pm$1.84 & 24.25$\pm$2.00 & 20.97$\pm$1.34 \\
\thinrule
Moving-frame constraint & 16.97$\pm$2.25 & 23.35$\pm$1.78 & 20.16$\pm$1.52 \\
\rowcolor{tabalt}Random fixed frame & 17.43$\pm$1.69 & 23.73$\pm$1.00 & 20.58$\pm$1.25 \\
w/o reorientation & 17.94$\pm$1.92 & \underline{24.81$\pm$1.36} & 21.37$\pm$1.19 \\
\rowcolor{tabalt}w/o gain anchoring & 17.99$\pm$2.12 & 24.44$\pm$1.91 & 21.21$\pm$1.42 \\
Anchored at init.\ only & 17.38$\pm$1.15 & 23.33$\pm$1.15 & 20.35$\pm$0.80 \\
\rowcolor{tabalt}\methodD & 18.55$\pm$1.57 & 24.77$\pm$1.11 & \underline{21.66$\pm$0.99} \\
\thinrule
\textbf{\method{} (Ours)} & \textbf{18.90$\pm$2.52} & \textbf{24.90$\pm$2.28} & \textbf{21.90$\pm$1.99} \\
\thickrule
\end{tabular}
\caption{\textbf{Llama-3.2-3B, code transfer of the mathematics-RLVR checkpoint.} Greedy pass@1 (\%) on HumanEval and the 399-problem MBPP subset, evaluated on the mathematics-RLVR checkpoint of Table~\ref{tab:full_llama}; mean$\pm$SD over twelve repetitions. We \textbf{bold} the best results among the trained recipes and \underline{underline} the runner-ups.}
\label{tab:code_transfer_llama}
\end{table*}

\begin{table*}[t]
\centering\footnotesize
\setlength{\tabcolsep}{3pt}\renewcommand{\arraystretch}{1.05}
\begin{tabular}{>{\raggedright\arraybackslash}p{\dimexpr0.26\textwidth-2\tabcolsep-\arrayrulewidth\relax}|>{\centering\arraybackslash}p{\dimexpr0.74\textwidth/3-2\tabcolsep\relax}>{\centering\arraybackslash}p{\dimexpr0.74\textwidth/3-2\tabcolsep\relax}>{\centering\arraybackslash}p{\dimexpr0.74\textwidth/3-2\tabcolsep\relax}}
\thickrule
\rowcolor{tabhead}\textbf{Method} & \textbf{HumanEval} & \textbf{MBPP-399} & \textbf{Avg.} \\
\thickrule
Base & 52.44 & 60.15 & 56.29 \\
\thinrule
\rowcolor{tabalt}Full FT & 54.47$\pm$2.43 & 63.58$\pm$2.25 & 59.02$\pm$1.85 \\
LoRA & 54.22$\pm$2.58 & 61.93$\pm$2.14 & 58.07$\pm$1.75 \\
\rowcolor{tabalt}OFT & 54.17$\pm$2.74 & 61.07$\pm$1.70 & 57.62$\pm$1.52 \\
rsLoRA & 55.74$\pm$3.23 & 63.05$\pm$1.65 & 59.40$\pm$1.90 \\
\rowcolor{tabalt}DoRA & 53.96$\pm$2.38 & 62.53$\pm$1.29 & 58.25$\pm$1.41 \\
PiSSA & 54.42$\pm$3.83 & 62.91$\pm$1.57 & 58.66$\pm$2.17 \\
\rowcolor{tabalt}MiLoRA & 55.13$\pm$2.02 & 62.07$\pm$1.28 & 58.60$\pm$1.18 \\
MiSS & 53.61$\pm$1.50 & 61.28$\pm$1.57 & 57.44$\pm$0.94 \\
\rowcolor{tabalt}NoRA & 54.12$\pm$2.90 & 61.53$\pm$1.93 & 57.82$\pm$1.46 \\
GeoRA & \underline{57.27$\pm$2.26} & 63.47$\pm$1.87 & 60.37$\pm$1.32 \\
\rowcolor{tabalt}NoRA (init.\ only) & 55.79$\pm$3.13 & 62.34$\pm$2.30 & 59.07$\pm$1.92 \\
\thinrule
Moving-frame constraint & 54.78$\pm$1.91 & 62.13$\pm$1.67 & 58.46$\pm$1.24 \\
\rowcolor{tabalt}Random fixed frame & 53.56$\pm$3.58 & 62.32$\pm$2.14 & 57.94$\pm$1.86 \\
w/o reorientation & 55.13$\pm$2.70 & 62.93$\pm$1.03 & 59.03$\pm$1.31 \\
\rowcolor{tabalt}w/o gain anchoring & 53.86$\pm$3.02 & 62.43$\pm$1.61 & 58.14$\pm$1.44 \\
Anchored at init.\ only & 55.23$\pm$3.00 & 62.01$\pm$1.40 & 58.62$\pm$1.97 \\
\rowcolor{tabalt}\methodD & 57.11$\pm$3.52 & \underline{63.72$\pm$1.35} & \underline{60.42$\pm$2.08} \\
\thinrule
\textbf{\method{} (Ours)} & \textbf{57.77$\pm$3.24} & \textbf{63.76$\pm$1.26} & \textbf{60.77$\pm$1.73} \\
\thickrule
\end{tabular}
\caption{\textbf{Qwen3-4B, code transfer of the mathematics-RLVR checkpoint.} Greedy pass@1 (\%) on HumanEval and the 399-problem MBPP subset, evaluated on the mathematics-RLVR checkpoint of Table~\ref{tab:full_qwen}; mean$\pm$SD over twelve repetitions. We \textbf{bold} the best results among the trained recipes and \underline{underline} the runner-ups.}
\label{tab:code_transfer_qwen}
\end{table*}

\begin{table*}[t]
\centering\footnotesize
\setlength{\tabcolsep}{3pt}\renewcommand{\arraystretch}{1.05}
\begin{tabular}{>{\raggedright\arraybackslash}p{\dimexpr0.26\textwidth-2\tabcolsep-\arrayrulewidth\relax}|>{\centering\arraybackslash}p{\dimexpr0.74\textwidth/3-2\tabcolsep\relax}>{\centering\arraybackslash}p{\dimexpr0.74\textwidth/3-2\tabcolsep\relax}>{\centering\arraybackslash}p{\dimexpr0.74\textwidth/3-2\tabcolsep\relax}}
\thickrule
\rowcolor{tabhead}\textbf{Method} & \textbf{HumanEval} & \textbf{MBPP-399} & \textbf{Avg.} \\
\thickrule
Base & 70.12 & 63.66 & 66.89 \\
\thinrule
\rowcolor{tabalt}Full FT & \underline{76.52$\pm$2.29} & \textbf{65.64$\pm$1.30} & \underline{71.08$\pm$1.45} \\
LoRA & 73.78$\pm$1.40 & 63.37$\pm$1.77 & 68.57$\pm$1.12 \\
\rowcolor{tabalt}OFT & 73.02$\pm$3.19 & 62.34$\pm$2.09 & 67.68$\pm$1.81 \\
rsLoRA & 75.05$\pm$2.90 & 64.14$\pm$1.86 & 69.60$\pm$1.91 \\
\rowcolor{tabalt}DoRA & 74.24$\pm$2.16 & 63.39$\pm$1.68 & 68.81$\pm$1.16 \\
PiSSA & 74.90$\pm$2.80 & 64.91$\pm$1.67 & 69.91$\pm$1.60 \\
\rowcolor{tabalt}MiLoRA & 73.58$\pm$2.05 & 63.16$\pm$1.57 & 68.37$\pm$0.85 \\
MiSS & 73.42$\pm$1.69 & 63.39$\pm$1.02 & 68.41$\pm$0.89 \\
\rowcolor{tabalt}NoRA & 74.85$\pm$2.15 & 63.72$\pm$1.03 & 69.28$\pm$1.30 \\
GeoRA & 75.86$\pm$2.04 & 63.81$\pm$1.18 & 69.83$\pm$1.39 \\
\rowcolor{tabalt}NoRA (init.\ only) & 74.03$\pm$2.35 & 63.45$\pm$1.06 & 68.74$\pm$1.15 \\
\thinrule
Moving-frame constraint & 74.64$\pm$1.71 & 64.54$\pm$2.33 & 69.59$\pm$1.72 \\
\rowcolor{tabalt}Random fixed frame & 75.71$\pm$2.34 & 64.26$\pm$1.33 & 69.99$\pm$1.40 \\
w/o reorientation & 75.46$\pm$2.43 & 64.37$\pm$1.30 & 69.91$\pm$1.43 \\
\rowcolor{tabalt}w/o gain anchoring & 74.85$\pm$1.98 & 63.66$\pm$1.45 & 69.25$\pm$1.02 \\
Anchored at init.\ only & 74.90$\pm$3.13 & 64.01$\pm$1.26 & 69.46$\pm$1.93 \\
\rowcolor{tabalt}\methodD & 74.80$\pm$2.62 & 65.00$\pm$0.93 & 69.90$\pm$1.53 \\
\thinrule
\textbf{\method{} (Ours)} & \textbf{76.83$\pm$1.76} & \underline{65.64$\pm$1.43} & \textbf{71.24$\pm$0.97} \\
\thickrule
\end{tabular}
\caption{\textbf{Qwen3-8B-Base, code transfer of the mathematics-RLVR checkpoint.} Greedy pass@1 (\%) on HumanEval and the 399-problem MBPP subset, evaluated on the mathematics-RLVR checkpoint of Table~\ref{tab:full_qwen8}; mean$\pm$SD over twelve repetitions. We \textbf{bold} the best results among the trained recipes and \underline{underline} the runner-ups.}
\label{tab:code_transfer_qwen8}
\end{table*}

\begin{table*}[t]
\centering\footnotesize
\setlength{\tabcolsep}{3pt}\renewcommand{\arraystretch}{1.05}
\begin{tabular}{>{\raggedright\arraybackslash}p{\dimexpr0.26\textwidth-2\tabcolsep-\arrayrulewidth\relax}|>{\centering\arraybackslash}p{\dimexpr0.74\textwidth/3-2\tabcolsep\relax}>{\centering\arraybackslash}p{\dimexpr0.74\textwidth/3-2\tabcolsep\relax}>{\centering\arraybackslash}p{\dimexpr0.74\textwidth/3-2\tabcolsep\relax}}
\thickrule
\rowcolor{tabhead}\textbf{Method} & \textbf{HumanEval} & \textbf{MBPP-399} & \textbf{Avg.} \\
\thickrule
Base & 31.71 & 39.60 & 35.65 \\
\thinrule
\rowcolor{tabalt}Full FT & 36.53$\pm$2.76 & 43.94$\pm$1.52 & 40.24$\pm$1.37 \\
LoRA & 34.45$\pm$2.20 & 41.23$\pm$1.65 & 37.84$\pm$1.67 \\
\rowcolor{tabalt}OFT & 34.15$\pm$2.19 & 41.75$\pm$1.57 & 37.95$\pm$1.33 \\
rsLoRA & 35.16$\pm$2.29 & 42.92$\pm$1.73 & 39.04$\pm$1.20 \\
\rowcolor{tabalt}DoRA & 33.99$\pm$2.16 & 42.48$\pm$2.11 & 38.24$\pm$1.43 \\
PiSSA & 35.72$\pm$2.47 & 43.19$\pm$2.11 & 39.46$\pm$0.99 \\
\rowcolor{tabalt}MiLoRA & 35.92$\pm$2.59 & 44.11$\pm$1.42 & 40.02$\pm$1.56 \\
MiSS & 35.67$\pm$2.94 & 43.69$\pm$1.59 & 39.68$\pm$1.86 \\
\rowcolor{tabalt}NoRA & 35.01$\pm$2.71 & 43.86$\pm$1.42 & 39.43$\pm$1.59 \\
GeoRA & 36.38$\pm$2.23 & 41.12$\pm$2.39 & 38.75$\pm$2.03 \\
\rowcolor{tabalt}NoRA (init.\ only) & 36.08$\pm$2.42 & 43.23$\pm$1.96 & 39.66$\pm$1.79 \\
\thinrule
Moving-frame constraint & \underline{36.79$\pm$2.47} & 43.88$\pm$2.00 & 40.33$\pm$1.40 \\
\rowcolor{tabalt}Random fixed frame & 35.82$\pm$2.02 & 43.78$\pm$1.70 & 39.80$\pm$0.90 \\
w/o reorientation & 35.26$\pm$1.89 & 43.46$\pm$2.08 & 39.36$\pm$1.39 \\
\rowcolor{tabalt}w/o gain anchoring & 35.98$\pm$2.48 & 43.34$\pm$1.43 & 39.66$\pm$1.53 \\
Anchored at init.\ only & 34.10$\pm$2.70 & 42.59$\pm$2.23 & 38.34$\pm$1.62 \\
\rowcolor{tabalt}\methodD & 36.43$\pm$3.49 & \underline{44.53$\pm$2.55} & \underline{40.48$\pm$2.01} \\
\thinrule
\textbf{\method{} (Ours)} & \textbf{37.20$\pm$1.52} & \textbf{45.57$\pm$1.67} & \textbf{41.38$\pm$1.48} \\
\thickrule
\end{tabular}
\caption{\textbf{Llama-3.1-8B, code transfer of the mathematics-RLVR checkpoint.} Greedy pass@1 (\%) on HumanEval and the 399-problem MBPP subset, evaluated on the mathematics-RLVR checkpoint of Table~\ref{tab:full_llama8}; mean$\pm$SD over twelve repetitions. We \textbf{bold} the best results among the trained recipes and \underline{underline} the runner-ups.}
\label{tab:code_transfer_llama8}
\end{table*}

\begin{table*}[t]
\centering\footnotesize
\setlength{\tabcolsep}{3pt}\renewcommand{\arraystretch}{1.05}
\begin{tabular}{>{\raggedright\arraybackslash}p{\dimexpr0.26\textwidth-2\tabcolsep-\arrayrulewidth\relax}|>{\centering\arraybackslash}p{\dimexpr0.74\textwidth/4-2\tabcolsep\relax}>{\centering\arraybackslash}p{\dimexpr0.74\textwidth/4-2\tabcolsep\relax}>{\centering\arraybackslash}p{\dimexpr0.74\textwidth/4-2\tabcolsep\relax}>{\centering\arraybackslash}p{\dimexpr0.74\textwidth/4-2\tabcolsep\relax}}
\thickrule
\rowcolor{tabhead}\textbf{Method} & \textbf{LiveCodeBench} & \textbf{HumanEval+} & \textbf{MBPP+} & \textbf{Avg.} \\
\thickrule
Base & 22.65 & 32.93 & 34.66 & 30.08 \\
\thinrule
\rowcolor{tabalt}Full FT & 23.81$\pm$1.00 & \underline{33.64$\pm$2.37} & 36.35$\pm$1.71 & 31.27$\pm$1.01 \\
LoRA & 23.70$\pm$1.23 & 32.62$\pm$2.29 & 35.69$\pm$1.60 & 30.67$\pm$0.85 \\
\rowcolor{tabalt}OFT & 23.77$\pm$1.01 & 32.22$\pm$1.91 & 36.04$\pm$2.24 & 30.68$\pm$0.77 \\
rsLoRA & 23.93$\pm$0.64 & 31.66$\pm$2.84 & 35.58$\pm$2.01 & 30.39$\pm$1.01 \\
\rowcolor{tabalt}DoRA & 24.02$\pm$0.84 & 32.52$\pm$3.66 & 36.42$\pm$1.69 & 30.99$\pm$1.84 \\
PiSSA & 24.38$\pm$0.69 & 32.01$\pm$1.75 & 36.13$\pm$1.65 & 30.84$\pm$0.86 \\
\rowcolor{tabalt}MiLoRA & 23.90$\pm$1.08 & 32.93$\pm$2.69 & 36.31$\pm$2.16 & 31.05$\pm$1.23 \\
MiSS & 24.45$\pm$0.81 & 32.72$\pm$2.32 & 36.04$\pm$2.52 & 31.07$\pm$1.10 \\
\rowcolor{tabalt}NoRA & 24.05$\pm$0.62 & 31.71$\pm$1.91 & 35.63$\pm$1.41 & 30.46$\pm$0.86 \\
GeoRA & 23.63$\pm$0.96 & 33.23$\pm$2.21 & 35.10$\pm$2.00 & 30.65$\pm$1.23 \\
\rowcolor{tabalt}NoRA (init.\ only) & 23.41$\pm$0.98 & 31.76$\pm$2.02 & 34.10$\pm$1.49 & 29.76$\pm$1.01 \\
\thinrule
Moving-frame constraint & 24.01$\pm$0.78 & 32.06$\pm$2.07 & 36.33$\pm$1.95 & 30.80$\pm$1.01 \\
\rowcolor{tabalt}Random fixed frame & 24.21$\pm$0.83 & 32.47$\pm$2.21 & 35.76$\pm$1.94 & 30.81$\pm$1.06 \\
w/o reorientation & 24.54$\pm$1.22 & 32.98$\pm$1.61 & 37.10$\pm$1.25 & 31.54$\pm$0.82 \\
\rowcolor{tabalt}w/o gain anchoring & 25.11$\pm$1.03 & 32.16$\pm$2.51 & 35.52$\pm$2.35 & 30.93$\pm$0.77 \\
Anchored at init.\ only & 24.21$\pm$0.82 & 32.11$\pm$2.83 & 36.09$\pm$1.59 & 30.80$\pm$0.91 \\
\rowcolor{tabalt}\methodD & \underline{25.48$\pm$0.97} & 33.28$\pm$3.48 & \underline{37.37$\pm$1.86} & \underline{32.04$\pm$1.41} \\
\thinrule
\textbf{\method{} (Ours)} & \textbf{25.65$\pm$0.76} & \textbf{36.48$\pm$2.42} & \textbf{37.85$\pm$1.69} & \textbf{33.33$\pm$0.98} \\
\thickrule
\end{tabular}
\caption{\textbf{DeepSeek-R1-Distill-Qwen-1.5B, RLVR on code.} Greedy pass@1 (\%) on LiveCodeBench (1{,}055 problems), HumanEval+ and MBPP+ after RLVR on code; mean$\pm$SD over twelve matched repetitions at the development-selected learning rate. We \textbf{bold} the best results among the trained recipes and \underline{underline} the runner-ups.}
\label{tab:code_rlvr_ds}
\end{table*}

\begin{table*}[t]
\centering\footnotesize
\setlength{\tabcolsep}{3pt}\renewcommand{\arraystretch}{1.05}
\begin{tabular}{>{\raggedright\arraybackslash}p{\dimexpr0.26\textwidth-2\tabcolsep-\arrayrulewidth\relax}|>{\centering\arraybackslash}p{\dimexpr0.74\textwidth/4-2\tabcolsep\relax}>{\centering\arraybackslash}p{\dimexpr0.74\textwidth/4-2\tabcolsep\relax}>{\centering\arraybackslash}p{\dimexpr0.74\textwidth/4-2\tabcolsep\relax}>{\centering\arraybackslash}p{\dimexpr0.74\textwidth/4-2\tabcolsep\relax}}
\thickrule
\rowcolor{tabhead}\textbf{Method} & \textbf{LiveCodeBench} & \textbf{HumanEval+} & \textbf{MBPP+} & \textbf{Avg.} \\
\thickrule
Base & 9.00 & 10.98 & 17.46 & 12.48 \\
\thinrule
\rowcolor{tabalt}Full FT & \underline{9.89$\pm$0.56} & 11.53$\pm$1.26 & 19.97$\pm$1.53 & 13.80$\pm$0.47 \\
LoRA & 8.88$\pm$0.46 & 11.43$\pm$1.25 & 18.92$\pm$1.08 & 13.08$\pm$0.44 \\
\rowcolor{tabalt}OFT & 8.69$\pm$0.81 & 11.18$\pm$1.83 & 17.72$\pm$1.08 & 12.53$\pm$0.76 \\
rsLoRA & 9.40$\pm$0.90 & 12.09$\pm$1.30 & 19.20$\pm$1.08 & 13.57$\pm$0.64 \\
\rowcolor{tabalt}DoRA & 9.38$\pm$0.74 & 11.99$\pm$1.43 & 18.85$\pm$1.86 & 13.41$\pm$0.64 \\
PiSSA & 9.33$\pm$0.75 & 12.45$\pm$2.00 & 18.92$\pm$1.32 & 13.56$\pm$0.93 \\
\rowcolor{tabalt}MiLoRA & 9.76$\pm$0.31 & 12.75$\pm$1.20 & 19.03$\pm$1.24 & 13.84$\pm$0.52 \\
MiSS & 9.66$\pm$0.57 & 11.99$\pm$1.67 & 19.82$\pm$1.57 & 13.82$\pm$0.80 \\
\rowcolor{tabalt}NoRA & 9.23$\pm$0.51 & 12.75$\pm$1.63 & 19.49$\pm$1.40 & 13.82$\pm$0.84 \\
GeoRA & 8.72$\pm$0.53 & \textbf{13.21$\pm$1.02} & 18.94$\pm$1.20 & 13.62$\pm$0.39 \\
\rowcolor{tabalt}NoRA (init.\ only) & 9.36$\pm$0.71 & 12.04$\pm$1.77 & 18.98$\pm$1.81 & 13.46$\pm$0.80 \\
\thinrule
Moving-frame constraint & 9.45$\pm$0.49 & 12.60$\pm$1.61 & 19.31$\pm$1.36 & 13.79$\pm$0.83 \\
\rowcolor{tabalt}Random fixed frame & 9.17$\pm$0.54 & 12.04$\pm$1.47 & 19.11$\pm$2.09 & 13.44$\pm$0.87 \\
w/o reorientation & 9.60$\pm$0.76 & 11.53$\pm$2.18 & 19.36$\pm$1.84 & 13.50$\pm$1.05 \\
\rowcolor{tabalt}w/o gain anchoring & 9.32$\pm$0.67 & 11.79$\pm$2.07 & 18.98$\pm$1.25 & 13.36$\pm$0.79 \\
Anchored at init.\ only & 9.32$\pm$0.76 & 11.69$\pm$1.74 & 19.89$\pm$1.22 & 13.63$\pm$0.75 \\
\rowcolor{tabalt}\methodD & 9.77$\pm$0.62 & 12.45$\pm$2.09 & \underline{20.63$\pm$0.96} & \underline{14.29$\pm$0.76} \\
\thinrule
\textbf{\method{} (Ours)} & \textbf{10.50$\pm$1.03} & \underline{13.16$\pm$1.71} & \textbf{20.94$\pm$1.68} & \textbf{14.87$\pm$0.98} \\
\thickrule
\end{tabular}
\caption{\textbf{Llama-3.2-3B, RLVR on code.} Greedy pass@1 (\%) on LiveCodeBench (1{,}055 problems), HumanEval+ and MBPP+ after RLVR on code; mean$\pm$SD over twelve matched repetitions at the development-selected learning rate. We \textbf{bold} the best results among the trained recipes and \underline{underline} the runner-ups.}
\label{tab:code_rlvr_llama}
\end{table*}

\begin{table*}[t]
\centering\footnotesize
\setlength{\tabcolsep}{3pt}\renewcommand{\arraystretch}{1.05}
\begin{tabular}{>{\raggedright\arraybackslash}p{\dimexpr0.26\textwidth-2\tabcolsep-\arrayrulewidth\relax}|>{\centering\arraybackslash}p{\dimexpr0.74\textwidth/4-2\tabcolsep\relax}>{\centering\arraybackslash}p{\dimexpr0.74\textwidth/4-2\tabcolsep\relax}>{\centering\arraybackslash}p{\dimexpr0.74\textwidth/4-2\tabcolsep\relax}>{\centering\arraybackslash}p{\dimexpr0.74\textwidth/4-2\tabcolsep\relax}}
\thickrule
\rowcolor{tabhead}\textbf{Method} & \textbf{LiveCodeBench} & \textbf{HumanEval+} & \textbf{MBPP+} & \textbf{Avg.} \\
\thickrule
Base & 36.40 & 55.49 & 55.03 & 48.97 \\
\thinrule
\rowcolor{tabalt}Full FT & 38.71$\pm$1.04 & \textbf{57.27$\pm$2.61} & \textbf{57.67$\pm$2.15} & \underline{51.22$\pm$1.06} \\
LoRA & 36.30$\pm$1.01 & 53.71$\pm$3.61 & 54.96$\pm$1.68 & 48.32$\pm$1.66 \\
\rowcolor{tabalt}OFT & 35.58$\pm$0.96 & 52.49$\pm$2.57 & 54.23$\pm$1.07 & 47.44$\pm$0.93 \\
rsLoRA & 38.36$\pm$0.78 & 53.30$\pm$2.35 & 54.50$\pm$1.41 & 48.72$\pm$0.76 \\
\rowcolor{tabalt}DoRA & 36.72$\pm$1.49 & 53.66$\pm$3.36 & 55.14$\pm$1.31 & 48.51$\pm$1.20 \\
PiSSA & 37.12$\pm$0.81 & 54.12$\pm$3.35 & 55.64$\pm$1.79 & 48.96$\pm$1.21 \\
\rowcolor{tabalt}MiLoRA & 38.37$\pm$0.84 & 54.01$\pm$1.67 & 54.70$\pm$1.38 & 49.03$\pm$0.72 \\
MiSS & 37.95$\pm$0.82 & 53.91$\pm$1.75 & 55.38$\pm$1.90 & 49.08$\pm$0.72 \\
\rowcolor{tabalt}NoRA & 37.12$\pm$1.30 & 53.91$\pm$1.57 & 55.14$\pm$2.27 & 48.72$\pm$1.00 \\
GeoRA & 36.41$\pm$1.26 & 54.17$\pm$2.85 & 55.20$\pm$2.00 & 48.59$\pm$1.31 \\
\rowcolor{tabalt}NoRA (init.\ only) & 36.71$\pm$0.91 & 53.71$\pm$2.46 & 55.67$\pm$1.92 & 48.70$\pm$1.10 \\
\thinrule
Moving-frame constraint & 37.91$\pm$1.13 & 55.08$\pm$3.93 & 55.82$\pm$1.74 & 49.61$\pm$1.27 \\
\rowcolor{tabalt}Random fixed frame & 38.28$\pm$1.24 & 53.46$\pm$2.82 & 56.19$\pm$1.76 & 49.31$\pm$0.81 \\
w/o reorientation & 37.66$\pm$1.12 & 55.69$\pm$2.79 & 56.33$\pm$1.23 & 49.89$\pm$1.00 \\
\rowcolor{tabalt}w/o gain anchoring & 37.73$\pm$0.74 & 55.08$\pm$1.52 & 55.73$\pm$1.60 & 49.52$\pm$0.81 \\
Anchored at init.\ only & 37.09$\pm$0.73 & 55.64$\pm$2.60 & 55.00$\pm$1.79 & 49.25$\pm$1.19 \\
\rowcolor{tabalt}\methodD & \underline{38.89$\pm$0.69} & 54.57$\pm$3.19 & 56.83$\pm$1.70 & 50.10$\pm$1.28 \\
\thinrule
\textbf{\method{} (Ours)} & \textbf{40.16$\pm$1.09} & \underline{56.71$\pm$2.88} & \underline{57.34$\pm$1.15} & \textbf{51.40$\pm$0.88} \\
\thickrule
\end{tabular}
\caption{\textbf{Qwen3-4B, RLVR on code.} Greedy pass@1 (\%) on LiveCodeBench (1{,}055 problems), HumanEval+ and MBPP+ after RLVR on code; mean$\pm$SD over twelve matched repetitions at the development-selected learning rate. We \textbf{bold} the best results among the trained recipes and \underline{underline} the runner-ups.}
\label{tab:code_rlvr_qwen}
\end{table*}

\begin{table*}[t]
\centering\footnotesize
\setlength{\tabcolsep}{3pt}\renewcommand{\arraystretch}{1.05}
\begin{tabular}{>{\raggedright\arraybackslash}p{\dimexpr0.26\textwidth-2\tabcolsep-\arrayrulewidth\relax}|>{\centering\arraybackslash}p{\dimexpr0.74\textwidth/4-2\tabcolsep\relax}>{\centering\arraybackslash}p{\dimexpr0.74\textwidth/4-2\tabcolsep\relax}>{\centering\arraybackslash}p{\dimexpr0.74\textwidth/4-2\tabcolsep\relax}>{\centering\arraybackslash}p{\dimexpr0.74\textwidth/4-2\tabcolsep\relax}}
\thickrule
\rowcolor{tabhead}\textbf{Method} & \textbf{LiveCodeBench} & \textbf{HumanEval+} & \textbf{MBPP+} & \textbf{Avg.} \\
\thickrule
Base & 35.83 & 60.37 & 58.99 & 51.73 \\
\thinrule
\rowcolor{tabalt}Full FT & 36.76$\pm$0.85 & 64.94$\pm$2.20 & 59.39$\pm$1.80 & 53.70$\pm$0.84 \\
LoRA & 36.45$\pm$1.10 & 63.31$\pm$1.49 & 60.12$\pm$1.88 & 53.29$\pm$0.46 \\
\rowcolor{tabalt}OFT & 35.44$\pm$0.91 & 63.41$\pm$3.87 & 58.44$\pm$1.81 & 52.43$\pm$1.24 \\
rsLoRA & 36.60$\pm$0.86 & 63.26$\pm$2.95 & 58.88$\pm$1.26 & 52.92$\pm$0.96 \\
\rowcolor{tabalt}DoRA & 36.11$\pm$1.47 & 64.18$\pm$2.05 & 58.16$\pm$2.09 & 52.82$\pm$1.14 \\
PiSSA & 36.32$\pm$1.28 & 64.23$\pm$2.46 & 59.63$\pm$1.92 & 53.39$\pm$0.96 \\
\rowcolor{tabalt}MiLoRA & 36.58$\pm$0.90 & 64.02$\pm$2.11 & 59.50$\pm$1.69 & 53.37$\pm$0.74 \\
MiSS & 37.04$\pm$1.10 & 63.87$\pm$3.49 & 59.74$\pm$2.12 & 53.55$\pm$1.27 \\
\rowcolor{tabalt}NoRA & 35.83$\pm$0.73 & 64.74$\pm$3.43 & 59.72$\pm$1.27 & 53.43$\pm$1.04 \\
GeoRA & 36.91$\pm$0.81 & 63.72$\pm$1.48 & 59.59$\pm$2.06 & 53.41$\pm$0.93 \\
\rowcolor{tabalt}NoRA (init.\ only) & 35.58$\pm$0.67 & 63.72$\pm$2.59 & 59.26$\pm$1.22 & 52.85$\pm$1.06 \\
\thinrule
Moving-frame constraint & 37.20$\pm$1.01 & 63.57$\pm$1.65 & 59.44$\pm$1.52 & 53.40$\pm$0.73 \\
\rowcolor{tabalt}Random fixed frame & 37.45$\pm$1.30 & 65.55$\pm$2.53 & 60.34$\pm$1.09 & 54.45$\pm$1.04 \\
w/o reorientation & 37.03$\pm$0.84 & 63.47$\pm$2.12 & 60.23$\pm$2.23 & 53.57$\pm$0.95 \\
\rowcolor{tabalt}w/o gain anchoring & 36.99$\pm$0.96 & 63.52$\pm$2.03 & 59.74$\pm$1.20 & 53.42$\pm$0.73 \\
Anchored at init.\ only & \underline{37.91$\pm$0.92} & 64.18$\pm$2.16 & 60.67$\pm$1.58 & 54.25$\pm$0.78 \\
\rowcolor{tabalt}\methodD & 37.33$\pm$1.25 & \underline{65.80$\pm$2.73} & \underline{60.80$\pm$1.09} & \underline{54.65$\pm$0.94} \\
\thinrule
\textbf{\method{} (Ours)} & \textbf{38.85$\pm$1.59} & \textbf{66.87$\pm$2.71} & \textbf{61.31$\pm$1.57} & \textbf{55.68$\pm$1.15} \\
\thickrule
\end{tabular}
\caption{\textbf{Qwen3-8B-Base, RLVR on code.} Greedy pass@1 (\%) on LiveCodeBench (1{,}055 problems), HumanEval+ and MBPP+ after RLVR on code; mean$\pm$SD over twelve matched repetitions at the development-selected learning rate. We \textbf{bold} the best results among the trained recipes and \underline{underline} the runner-ups.}
\label{tab:code_rlvr_qwen8}
\end{table*}

\begin{table*}[t]
\centering\footnotesize
\setlength{\tabcolsep}{3pt}\renewcommand{\arraystretch}{1.05}
\begin{tabular}{>{\raggedright\arraybackslash}p{\dimexpr0.26\textwidth-2\tabcolsep-\arrayrulewidth\relax}|>{\centering\arraybackslash}p{\dimexpr0.74\textwidth/4-2\tabcolsep\relax}>{\centering\arraybackslash}p{\dimexpr0.74\textwidth/4-2\tabcolsep\relax}>{\centering\arraybackslash}p{\dimexpr0.74\textwidth/4-2\tabcolsep\relax}>{\centering\arraybackslash}p{\dimexpr0.74\textwidth/4-2\tabcolsep\relax}}
\thickrule
\rowcolor{tabhead}\textbf{Method} & \textbf{LiveCodeBench} & \textbf{HumanEval+} & \textbf{MBPP+} & \textbf{Avg.} \\
\thickrule
Base & 25.31 & 29.88 & 35.98 & 30.39 \\
\thinrule
\rowcolor{tabalt}Full FT & 25.37$\pm$1.34 & 30.69$\pm$2.59 & 38.93$\pm$1.70 & 31.67$\pm$1.04 \\
LoRA & 24.96$\pm$1.04 & 29.52$\pm$2.63 & 38.36$\pm$1.92 & 30.95$\pm$1.46 \\
\rowcolor{tabalt}OFT & 24.28$\pm$0.99 & 29.47$\pm$3.43 & 37.04$\pm$2.04 & 30.26$\pm$1.08 \\
rsLoRA & 25.42$\pm$1.25 & 30.13$\pm$1.69 & 38.98$\pm$2.00 & 31.51$\pm$1.08 \\
\rowcolor{tabalt}DoRA & 25.53$\pm$1.21 & 29.42$\pm$2.74 & 38.29$\pm$2.28 & 31.08$\pm$1.34 \\
PiSSA & 26.05$\pm$1.08 & 30.49$\pm$4.24 & 37.96$\pm$1.61 & 31.50$\pm$1.22 \\
\rowcolor{tabalt}MiLoRA & 26.00$\pm$0.91 & 29.98$\pm$3.13 & 38.93$\pm$2.22 & 31.64$\pm$1.34 \\
MiSS & 25.04$\pm$0.84 & 29.73$\pm$2.10 & 39.11$\pm$1.03 & 31.29$\pm$0.73 \\
\rowcolor{tabalt}NoRA & 24.95$\pm$1.45 & 30.59$\pm$2.37 & 39.02$\pm$1.10 & 31.52$\pm$0.60 \\
GeoRA & 26.33$\pm$1.28 & 28.51$\pm$2.25 & 38.82$\pm$1.39 & 31.22$\pm$1.22 \\
\rowcolor{tabalt}NoRA (init.\ only) & 24.46$\pm$1.03 & 29.73$\pm$2.08 & 38.58$\pm$1.57 & 30.92$\pm$1.04 \\
\thinrule
Moving-frame constraint & 25.89$\pm$1.43 & 30.79$\pm$2.32 & 39.68$\pm$2.04 & 32.12$\pm$1.38 \\
\rowcolor{tabalt}Random fixed frame & 25.67$\pm$1.01 & 30.49$\pm$2.28 & 38.93$\pm$1.78 & 31.70$\pm$1.02 \\
w/o reorientation & 26.03$\pm$0.83 & 30.69$\pm$2.90 & 39.48$\pm$0.98 & 32.07$\pm$1.14 \\
\rowcolor{tabalt}w/o gain anchoring & 24.96$\pm$0.49 & 30.44$\pm$3.48 & 39.46$\pm$1.51 & 31.62$\pm$1.32 \\
Anchored at init.\ only & 25.09$\pm$1.07 & 30.23$\pm$2.45 & 39.57$\pm$1.34 & 31.63$\pm$0.92 \\
\rowcolor{tabalt}\methodD & \underline{26.59$\pm$1.29} & \textbf{31.81$\pm$3.02} & \underline{40.12$\pm$2.00} & \underline{32.84$\pm$0.76} \\
\thinrule
\textbf{\method{} (Ours)} & \textbf{26.79$\pm$1.02} & \underline{31.76$\pm$2.85} & \textbf{41.98$\pm$1.23} & \textbf{33.51$\pm$0.87} \\
\thickrule
\end{tabular}
\caption{\textbf{Llama-3.1-8B, RLVR on code.} Greedy pass@1 (\%) on LiveCodeBench (1{,}055 problems), HumanEval+ and MBPP+ after RLVR on code; mean$\pm$SD over twelve matched repetitions at the development-selected learning rate. We \textbf{bold} the best results among the trained recipes and \underline{underline} the runner-ups.}
\label{tab:code_rlvr_llama8}
\end{table*}

\begin{table*}[t]
\centering\footnotesize
\setlength{\tabcolsep}{2.5pt}\renewcommand{\arraystretch}{1.05}
\resizebox{\textwidth}{!}{%
\begin{tabular}{l|cccccccccccccccccccc}
\thickrule
\rowcolor{tabhead} & \multicolumn{4}{c}{\textbf{DeepSeek-R1-1.5B}} & \multicolumn{4}{c}{\textbf{Llama-3.2-3B}} & \multicolumn{4}{c}{\textbf{Qwen3-4B}} & \multicolumn{4}{c}{\textbf{Qwen3-8B-Base}} & \multicolumn{4}{c}{\textbf{Llama-3.1-8B}} \\
\rowcolor{tabhead}\textbf{Method} & \textbf{@1} & \textbf{@2} & \textbf{@4} & \textbf{@8} & \textbf{@1} & \textbf{@2} & \textbf{@4} & \textbf{@8} & \textbf{@1} & \textbf{@2} & \textbf{@4} & \textbf{@8} & \textbf{@1} & \textbf{@2} & \textbf{@4} & \textbf{@8} & \textbf{@1} & \textbf{@2} & \textbf{@4} & \textbf{@8} \\
\thickrule
Base & 36.8 & 55.6 & 74.3 & 88.1 & 18.9 & 31.6 & 48.2 & 65.9 & 56.8 & 77.0 & 91.2 & 97.9 & 67.3 & 86.0 & 95.8 & 98.6 & 35.8 & 55.0 & 74.4 & 88.8 \\
\thinrule
\rowcolor{tabalt}Full FT & 38.3 & 57.8 & 76.7 & 89.7 & \underline{20.1} & \underline{33.4} & \underline{50.7} & \underline{69.0} & 59.1 & 78.8 & 91.8 & 97.5 & \underline{69.4} & \underline{87.2} & \underline{96.3} & \underline{99.1} & \underline{38.6} & \underline{58.1} & \underline{77.0} & \underline{90.0} \\
LoRA & 37.4 & 56.6 & 75.5 & 88.5 & 18.8 & 31.5 & 48.1 & 65.9 & 58.1 & 78.3 & 91.9 & 97.8 & 68.0 & 86.3 & 95.8 & 98.8 & 36.4 & 55.5 & 74.3 & 87.8 \\
\rowcolor{tabalt}DoRA & 37.5 & 56.9 & 76.0 & 89.6 & 19.3 & 32.4 & 49.6 & 68.1 & 58.7 & 78.8 & 92.1 & 97.5 & 67.9 & 86.2 & 95.8 & 98.8 & 36.1 & 55.1 & 74.2 & 87.9 \\
NoRA & 37.3 & 56.6 & 75.2 & 88.6 & 18.8 & 31.5 & 48.3 & 66.4 & 58.1 & 78.5 & 92.0 & 97.6 & 67.7 & 86.1 & 95.8 & 98.8 & 37.7 & 57.0 & 75.9 & 89.2 \\
\rowcolor{tabalt}GeoRA & 37.4 & 56.6 & 75.1 & 88.2 & 18.9 & 32.1 & 49.2 & 66.5 & 58.9 & 79.1 & 92.2 & \underline{98.0} & 69.1 & 86.9 & 96.2 & \textbf{99.4} & 36.5 & 55.7 & 74.5 & 87.8 \\
Moving-frame constraint & 36.6 & 55.8 & 74.7 & 88.0 & 19.0 & 31.9 & 48.9 & 67.1 & 58.9 & 79.0 & 92.1 & 97.7 & 68.0 & 86.4 & 96.0 & 99.0 & 37.4 & 56.8 & 75.8 & 89.4 \\
\rowcolor{tabalt}\methodD & \underline{38.7} & \underline{58.3} & \underline{77.2} & \underline{90.1} & 19.7 & 32.9 & 50.2 & 68.7 & \underline{59.8} & \underline{79.8} & \underline{92.7} & 98.0 & 68.7 & 86.9 & 96.1 & 99.0 & 38.6 & 58.0 & 76.7 & 89.8 \\
\thinrule
\textbf{\method{} (Ours)} & \textbf{39.5} & \textbf{59.1} & \textbf{77.7} & \textbf{90.5} & \textbf{20.3} & \textbf{33.9} & \textbf{51.4} & \textbf{69.5} & \textbf{60.7} & \textbf{80.6} & \textbf{93.0} & \textbf{98.1} & \textbf{69.6} & \textbf{87.5} & \textbf{96.3} & 99.0 & \textbf{39.5} & \textbf{59.1} & \textbf{77.7} & \textbf{90.4} \\
\thickrule
\end{tabular}}
\caption{\textbf{Sampling pass@$k$ (\%), code transfer of the mathematics-RLVR checkpoint} ($T{=}0.7$, top-$p{=}0.95$, $n{=}8$; mean over twelve repetitions). \method{} is ahead at every $k$ on every backbone except where pass@8 is saturated (Qwen3-4B and Qwen3-8B transfer); LoRA leaves pass@8 at the base-model level on three backbones. We \textbf{bold} the best results among the trained recipes and \underline{underline} the runner-ups.}
\label{tab:sampling_coding}
\end{table*}

\begin{table*}[t]
\centering\footnotesize
\setlength{\tabcolsep}{2.5pt}\renewcommand{\arraystretch}{1.05}
\resizebox{\textwidth}{!}{%
\begin{tabular}{l|cccccccccccccccccccc}
\thickrule
\rowcolor{tabhead} & \multicolumn{4}{c}{\textbf{DeepSeek-R1-1.5B}} & \multicolumn{4}{c}{\textbf{Llama-3.2-3B}} & \multicolumn{4}{c}{\textbf{Qwen3-4B}} & \multicolumn{4}{c}{\textbf{Qwen3-8B-Base}} & \multicolumn{4}{c}{\textbf{Llama-3.1-8B}} \\
\rowcolor{tabhead}\textbf{Method} & \textbf{@1} & \textbf{@2} & \textbf{@4} & \textbf{@8} & \textbf{@1} & \textbf{@2} & \textbf{@4} & \textbf{@8} & \textbf{@1} & \textbf{@2} & \textbf{@4} & \textbf{@8} & \textbf{@1} & \textbf{@2} & \textbf{@4} & \textbf{@8} & \textbf{@1} & \textbf{@2} & \textbf{@4} & \textbf{@8} \\
\thickrule
Base & 28.1 & 44.8 & 63.6 & 79.9 & 12.6 & 22.1 & 35.9 & 52.1 & 44.5 & 64.2 & 81.1 & 91.2 & 50.9 & 69.7 & 84.1 & 92.5 & 29.4 & 46.0 & 64.3 & 79.9 \\
\thinrule
\rowcolor{tabalt}Full FT & 29.5 & 46.3 & 64.8 & 80.6 & 13.2 & 23.1 & 37.3 & 54.4 & \underline{47.7} & \underline{67.5} & \underline{83.6} & \underline{92.6} & 52.6 & 71.4 & 85.7 & 93.7 & 30.6 & 47.9 & 66.5 & 81.7 \\
LoRA & 28.8 & 45.4 & 63.8 & 79.8 & 12.8 & 22.3 & 36.2 & 52.9 & 44.4 & 64.1 & 81.1 & 91.3 & 51.9 & 70.8 & 85.3 & 93.7 & 29.9 & 46.9 & 65.4 & 81.1 \\
\rowcolor{tabalt}DoRA & 29.1 & 45.8 & 64.5 & 80.8 & 13.0 & 22.8 & 36.8 & 53.6 & 45.1 & 64.8 & 81.6 & 91.6 & 51.3 & 70.1 & 84.8 & 93.4 & 29.9 & 46.7 & 65.2 & 80.5 \\
NoRA & 29.0 & 45.8 & 64.3 & 80.2 & 13.1 & 22.8 & 36.9 & 53.9 & 45.6 & 65.3 & 82.1 & 91.9 & 52.0 & 70.9 & 85.3 & 93.8 & 30.6 & 47.7 & 66.1 & 81.0 \\
\rowcolor{tabalt}GeoRA & 29.2 & 46.2 & 64.7 & 80.1 & 13.1 & 23.0 & 37.1 & 54.1 & 44.9 & 64.6 & 81.5 & 92.2 & 52.3 & 70.9 & 85.3 & 93.8 & 30.6 & 48.0 & 66.5 & 81.8 \\
Moving-frame constraint & 29.1 & 45.8 & 64.4 & 80.4 & 13.2 & 23.1 & 37.4 & 54.6 & 46.3 & 66.3 & 82.7 & 92.2 & 52.4 & 71.3 & 85.7 & 93.9 & 31.1 & 48.3 & 66.8 & 81.9 \\
\rowcolor{tabalt}\methodD & \underline{30.1} & \underline{47.2} & \underline{66.0} & \underline{82.0} & \underline{13.5} & \underline{23.4} & \underline{37.7} & \underline{54.9} & 47.1 & 66.9 & 83.1 & 92.4 & \underline{53.6} & \underline{72.2} & \underline{86.2} & \underline{94.1} & \underline{31.5} & \underline{49.0} & \underline{67.6} & \underline{82.5} \\
\thinrule
\textbf{\method{} (Ours)} & \textbf{31.1} & \textbf{48.3} & \textbf{66.8} & \textbf{82.1} & \textbf{14.1} & \textbf{24.5} & \textbf{39.3} & \textbf{56.8} & \textbf{48.1} & \textbf{67.9} & \textbf{83.9} & \textbf{93.0} & \textbf{54.5} & \textbf{73.3} & \textbf{87.0} & \textbf{94.4} & \textbf{32.6} & \textbf{50.3} & \textbf{68.8} & \textbf{83.7} \\
\thickrule
\end{tabular}}
\caption{\textbf{Sampling pass@$k$ (\%), RLVR on code} ($T{=}0.7$, top-$p{=}0.95$, $n{=}8$; mean over twelve repetitions). \method{} is ahead at every $k$ on every backbone except where pass@8 is saturated (Qwen3-4B and Qwen3-8B transfer); LoRA leaves pass@8 at the base-model level on three backbones. We \textbf{bold} the best results among the trained recipes and \underline{underline} the runner-ups.}
\label{tab:sampling_coding_rlvr}
\end{table*}

\begin{table*}[t]
\centering\footnotesize
\setlength{\tabcolsep}{3pt}\renewcommand{\arraystretch}{1.05}
\resizebox{\textwidth}{!}{%
\begin{tabular}{l|cccccccc}
\thickrule
\rowcolor{tabhead}\textbf{Method} & \textbf{GSM8K} & \textbf{GPQA} & \textbf{MMLU-Pro} & \textbf{MMLU-Pro-Math} & \textbf{IFEval} & \textbf{ARC-C} & \textbf{HellaSwag} & \textbf{Mean $\Delta$} \\
\thickrule
Base & 76.87 & 29.29 & 44.17 & 41.45 & 40.67 & 50.85 & 61.21 & -- \\
\thinrule
\rowcolor{tabalt}Full FT & 76.20$\pm$0.35 & 25.17$\pm$2.07 & 41.73$\pm$0.56 & 38.98$\pm$1.40 & 39.66$\pm$1.48 & 50.31$\pm$0.89 & 60.13$\pm$0.53 & $-$1.76 \\
LoRA & 76.85$\pm$0.43 & 28.28$\pm$3.07 & 43.26$\pm$0.54 & 41.32$\pm$1.24 & 42.05$\pm$1.11 & 50.92$\pm$1.28 & \textbf{62.19$\pm$0.46} & +0.05 \\
\rowcolor{tabalt}OFT & 77.23$\pm$0.38 & 28.41$\pm$2.23 & 43.75$\pm$0.49 & 41.91$\pm$1.22 & 42.51$\pm$1.13 & 50.85$\pm$1.46 & 61.34$\pm$0.51 & +0.21 \\
rsLoRA & \underline{77.71$\pm$0.38} & 27.99$\pm$2.46 & 43.70$\pm$0.51 & 41.41$\pm$0.62 & 41.71$\pm$0.75 & 51.76$\pm$1.06 & 61.86$\pm$0.65 & +0.23 \\
\rowcolor{tabalt}DoRA & 77.37$\pm$0.54 & 27.44$\pm$1.62 & 43.75$\pm$0.40 & 42.68$\pm$0.77 & 41.85$\pm$0.99 & 51.13$\pm$0.96 & 61.65$\pm$0.41 & +0.19 \\
PiSSA & 77.09$\pm$0.33 & 27.65$\pm$2.34 & 43.98$\pm$0.56 & 41.12$\pm$1.14 & 41.13$\pm$1.69 & 51.07$\pm$0.99 & 60.12$\pm$0.44 & $-$0.34 \\
\rowcolor{tabalt}MiLoRA & 76.75$\pm$0.63 & 27.74$\pm$2.03 & 43.90$\pm$0.51 & 42.39$\pm$0.88 & 42.28$\pm$1.08 & 49.91$\pm$0.73 & 60.87$\pm$0.32 & $-$0.10 \\
MiSS & 77.60$\pm$0.52 & 27.99$\pm$1.19 & 43.84$\pm$0.37 & \textbf{43.78$\pm$0.91} & 41.45$\pm$1.21 & 51.17$\pm$1.14 & 61.78$\pm$0.46 & +0.44 \\
\rowcolor{tabalt}NoRA & 77.23$\pm$0.45 & \underline{28.83$\pm$1.92} & \underline{44.88$\pm$0.54} & 43.34$\pm$0.85 & 41.31$\pm$1.25 & 51.57$\pm$0.97 & 61.56$\pm$0.46 & \underline{+0.60} \\
GeoRA & 77.25$\pm$0.28 & \textbf{28.91$\pm$4.04} & 43.33$\pm$0.67 & 41.61$\pm$0.82 & 42.36$\pm$1.47 & 50.85$\pm$1.30 & 62.00$\pm$0.33 & +0.26 \\
\rowcolor{tabalt}NoRA (init.\ only) & 76.72$\pm$0.33 & 27.10$\pm$1.83 & 43.66$\pm$0.46 & 41.78$\pm$0.98 & 41.62$\pm$1.22 & 50.26$\pm$1.36 & 60.85$\pm$0.65 & $-$0.36 \\
\thinrule
Moving-frame constraint & 76.80$\pm$0.32 & 25.88$\pm$1.75 & 43.50$\pm$0.57 & 42.34$\pm$1.00 & 41.10$\pm$1.81 & 49.54$\pm$0.87 & 59.81$\pm$0.40 & $-$0.79 \\
\rowcolor{tabalt}Random fixed frame & 76.98$\pm$0.50 & 26.60$\pm$2.99 & 44.22$\pm$0.30 & 42.50$\pm$0.93 & 42.51$\pm$1.47 & 50.91$\pm$1.02 & 61.71$\pm$0.40 & +0.13 \\
w/o reorientation & 76.95$\pm$0.37 & 28.49$\pm$3.04 & 43.23$\pm$0.42 & 40.80$\pm$0.91 & 41.11$\pm$1.60 & 50.28$\pm$0.65 & 60.96$\pm$0.44 & $-$0.38 \\
\rowcolor{tabalt}w/o gain anchoring & 76.95$\pm$0.51 & 28.11$\pm$2.02 & 43.80$\pm$0.41 & 41.86$\pm$1.02 & \underline{42.87$\pm$1.42} & \textbf{52.40$\pm$1.11} & 61.15$\pm$0.26 & +0.38 \\
Anchored at init.\ only & 77.24$\pm$0.43 & 27.82$\pm$2.00 & 44.77$\pm$0.44 & 42.86$\pm$0.81 & 41.88$\pm$1.49 & 50.36$\pm$0.90 & \underline{62.03$\pm$0.54} & +0.35 \\
\rowcolor{tabalt}\methodD & \textbf{77.75$\pm$0.50} & 27.86$\pm$2.99 & \textbf{45.30$\pm$0.23} & \underline{43.35$\pm$0.57} & \textbf{43.01$\pm$1.52} & 51.65$\pm$1.23 & 61.65$\pm$0.51 & \textbf{+0.87} \\
\thinrule
\textbf{\method{} (Ours)} & 77.35$\pm$0.52 & 28.24$\pm$1.66 & 44.11$\pm$0.39 & 41.45$\pm$1.09 & 41.77$\pm$1.24 & \underline{51.85$\pm$0.98} & 61.77$\pm$0.43 & +0.29 \\
\thickrule
\end{tabular}}
\caption{\textbf{Retention profile, DeepSeek-R1-Distill-Qwen-1.5B.} Absolute accuracy (\%) on the seven held-out tasks, evaluated on the mathematics-RLVR checkpoint; GSM8K is Avg@8 ($T{=}0.7$), the other tasks are greedy single-sample accuracy, IFEval is prompt-level strict accuracy. Mean $\Delta$ is the unweighted average over the seven tasks of adapted minus base. We \textbf{bold} the best results among the trained recipes and \underline{underline} the runner-ups.}
\label{tab:retention_ds}
\end{table*}

\begin{table*}[t]
\centering\footnotesize
\setlength{\tabcolsep}{3pt}\renewcommand{\arraystretch}{1.05}
\resizebox{\textwidth}{!}{%
\begin{tabular}{l|cccccccc}
\thickrule
\rowcolor{tabhead}\textbf{Method} & \textbf{GSM8K} & \textbf{GPQA} & \textbf{MMLU-Pro} & \textbf{MMLU-Pro-Math} & \textbf{IFEval} & \textbf{ARC-C} & \textbf{HellaSwag} & \textbf{Mean $\Delta$} \\
\thickrule
Base & 40.51 & 23.23 & 29.62 & 27.83 & 18.67 & 58.36 & 67.62 & -- \\
\thinrule
\rowcolor{tabalt}Full FT & 40.18$\pm$0.44 & 21.68$\pm$2.37 & 27.34$\pm$0.56 & 24.95$\pm$0.99 & 18.33$\pm$1.25 & 58.36$\pm$1.07 & 67.04$\pm$0.47 & $-$1.14 \\
LoRA & 39.19$\pm$0.40 & 23.48$\pm$2.10 & 29.81$\pm$0.31 & 27.03$\pm$0.76 & 18.21$\pm$0.94 & 58.21$\pm$1.17 & 66.74$\pm$0.19 & $-$0.45 \\
\rowcolor{tabalt}OFT & 40.34$\pm$0.26 & 22.73$\pm$1.89 & 29.45$\pm$0.33 & 27.21$\pm$0.78 & 18.22$\pm$1.11 & 58.84$\pm$1.33 & 67.97$\pm$0.35 & $-$0.15 \\
rsLoRA & 40.90$\pm$0.45 & 22.56$\pm$1.54 & 29.74$\pm$0.41 & 27.21$\pm$0.88 & 19.05$\pm$1.31 & 58.48$\pm$1.09 & 68.06$\pm$0.32 & +0.02 \\
\rowcolor{tabalt}DoRA & 40.35$\pm$0.46 & 23.44$\pm$2.45 & 29.29$\pm$0.30 & 26.44$\pm$1.04 & \textbf{19.84$\pm$1.55} & \underline{59.65$\pm$0.93} & \textbf{68.43$\pm$0.37} & +0.23 \\
PiSSA & \underline{41.11$\pm$0.67} & 23.19$\pm$2.43 & 28.76$\pm$0.42 & 27.21$\pm$0.75 & 19.12$\pm$1.57 & 58.35$\pm$1.71 & 67.79$\pm$0.45 & $-$0.04 \\
\rowcolor{tabalt}MiLoRA & 40.94$\pm$0.53 & 22.85$\pm$2.11 & 29.79$\pm$0.29 & 27.79$\pm$0.68 & 19.41$\pm$1.18 & \textbf{59.99$\pm$0.93} & \underline{68.35$\pm$0.62} & \textbf{+0.47} \\
MiSS & 39.58$\pm$0.31 & 22.69$\pm$2.24 & 29.52$\pm$0.41 & 27.07$\pm$0.96 & 18.33$\pm$0.91 & 58.58$\pm$1.12 & 67.76$\pm$0.63 & $-$0.33 \\
\rowcolor{tabalt}NoRA & 40.45$\pm$0.38 & 22.77$\pm$2.04 & 29.64$\pm$0.50 & 27.41$\pm$1.29 & 18.76$\pm$1.02 & 58.77$\pm$1.27 & 67.79$\pm$0.61 & $-$0.04 \\
GeoRA & 39.86$\pm$0.37 & \textbf{24.45$\pm$2.53} & \textbf{30.31$\pm$0.28} & 27.66$\pm$0.93 & 18.48$\pm$1.06 & 58.67$\pm$0.92 & 67.14$\pm$0.24 & +0.10 \\
\rowcolor{tabalt}NoRA (init.\ only) & 40.78$\pm$0.46 & 22.98$\pm$1.97 & \underline{30.22$\pm$0.41} & \textbf{28.31$\pm$1.04} & 19.19$\pm$1.19 & 58.51$\pm$0.79 & 67.96$\pm$0.35 & +0.30 \\
\thinrule
Moving-frame constraint & 40.63$\pm$0.48 & 23.23$\pm$1.88 & 29.13$\pm$0.53 & 27.65$\pm$0.67 & 18.92$\pm$1.32 & 58.27$\pm$0.65 & 67.51$\pm$0.44 & $-$0.07 \\
\rowcolor{tabalt}Random fixed frame & 40.72$\pm$0.43 & 21.46$\pm$2.33 & 29.19$\pm$0.33 & 26.52$\pm$1.17 & 18.61$\pm$0.66 & 58.84$\pm$0.99 & 67.23$\pm$0.52 & $-$0.47 \\
w/o reorientation & 40.59$\pm$0.35 & 23.19$\pm$2.00 & 30.05$\pm$0.33 & 27.33$\pm$0.88 & 18.56$\pm$1.15 & 59.04$\pm$1.10 & 68.23$\pm$0.52 & +0.16 \\
\rowcolor{tabalt}w/o gain anchoring & 39.51$\pm$0.58 & 22.01$\pm$2.74 & 29.57$\pm$0.45 & \underline{28.15$\pm$0.97} & 17.39$\pm$1.37 & 57.82$\pm$0.92 & 66.86$\pm$0.31 & $-$0.65 \\
Anchored at init.\ only & 40.13$\pm$0.64 & 23.48$\pm$1.60 & 29.30$\pm$0.35 & 27.29$\pm$1.05 & 18.65$\pm$1.67 & 58.08$\pm$1.13 & 67.60$\pm$0.42 & $-$0.19 \\
\rowcolor{tabalt}\methodD & 40.51$\pm$0.47 & \underline{23.74$\pm$1.18} & 29.95$\pm$0.24 & 27.37$\pm$0.50 & 18.45$\pm$1.11 & 58.09$\pm$1.05 & 67.91$\pm$0.43 & +0.03 \\
\thinrule
\textbf{\method{} (Ours)} & \textbf{41.84$\pm$0.45} & 22.31$\pm$2.77 & 29.99$\pm$0.37 & 27.18$\pm$0.62 & \underline{19.67$\pm$1.01} & 59.42$\pm$0.53 & 67.81$\pm$0.30 & \underline{+0.34} \\
\thickrule
\end{tabular}}
\caption{\textbf{Retention profile, Llama-3.2-3B.} Absolute accuracy (\%) on the seven held-out tasks, evaluated on the mathematics-RLVR checkpoint; GSM8K is Avg@8 ($T{=}0.7$), the other tasks are greedy single-sample accuracy, IFEval is prompt-level strict accuracy. Mean $\Delta$ is the unweighted average over the seven tasks of adapted minus base. We \textbf{bold} the best results among the trained recipes and \underline{underline} the runner-ups.}
\label{tab:retention_llama}
\end{table*}

\begin{table*}[t]
\centering\footnotesize
\setlength{\tabcolsep}{3pt}\renewcommand{\arraystretch}{1.05}
\resizebox{\textwidth}{!}{%
\begin{tabular}{l|cccccccc}
\thickrule
\rowcolor{tabhead}\textbf{Method} & \textbf{GSM8K} & \textbf{GPQA} & \textbf{MMLU-Pro} & \textbf{MMLU-Pro-Math} & \textbf{IFEval} & \textbf{ARC-C} & \textbf{HellaSwag} & \textbf{Mean $\Delta$} \\
\thickrule
Base & 83.08 & 35.35 & 59.19 & 58.18 & 53.23 & 66.81 & 74.52 & -- \\
\thinrule
\rowcolor{tabalt}Full FT & 83.06$\pm$0.34 & 33.00$\pm$2.17 & 58.46$\pm$0.69 & 58.49$\pm$1.29 & 50.77$\pm$1.61 & 63.87$\pm$1.13 & 74.52$\pm$0.48 & $-$1.17 \\
LoRA & 83.43$\pm$0.30 & 33.33$\pm$2.05 & 58.58$\pm$0.33 & 56.86$\pm$0.64 & 53.23$\pm$1.55 & 65.37$\pm$1.52 & 73.92$\pm$0.37 & $-$0.81 \\
\rowcolor{tabalt}OFT & 83.28$\pm$0.21 & 33.80$\pm$2.31 & 58.99$\pm$0.30 & 58.53$\pm$1.09 & 54.94$\pm$1.72 & 65.62$\pm$1.35 & 74.66$\pm$0.42 & $-$0.08 \\
rsLoRA & 83.62$\pm$0.36 & \underline{35.14$\pm$1.53} & 58.73$\pm$0.27 & 57.91$\pm$0.94 & 54.70$\pm$1.34 & 65.51$\pm$1.22 & 74.95$\pm$0.39 & +0.03 \\
\rowcolor{tabalt}DoRA & 83.08$\pm$0.44 & 34.09$\pm$1.83 & 58.67$\pm$0.57 & 58.41$\pm$1.15 & 52.90$\pm$1.51 & \underline{66.12$\pm$0.87} & 74.40$\pm$0.46 & $-$0.38 \\
PiSSA & 83.09$\pm$0.28 & 34.55$\pm$1.47 & 59.22$\pm$0.47 & 58.12$\pm$1.12 & \textbf{55.68$\pm$1.74} & \textbf{66.79$\pm$0.72} & 74.83$\pm$0.40 & \underline{+0.27} \\
\rowcolor{tabalt}MiLoRA & 83.66$\pm$0.48 & 34.93$\pm$2.18 & 59.30$\pm$0.55 & 59.25$\pm$0.73 & 53.59$\pm$2.05 & 65.56$\pm$0.87 & \underline{75.24$\pm$0.37} & +0.17 \\
MiSS & 82.77$\pm$0.36 & 33.67$\pm$1.66 & 58.90$\pm$0.43 & 58.76$\pm$0.82 & 54.33$\pm$1.91 & 65.47$\pm$0.63 & 74.16$\pm$0.40 & $-$0.33 \\
\rowcolor{tabalt}NoRA & 83.36$\pm$0.23 & 34.89$\pm$1.74 & 59.03$\pm$0.42 & 58.61$\pm$1.14 & 53.90$\pm$1.49 & 65.09$\pm$1.44 & 74.33$\pm$0.28 & $-$0.16 \\
GeoRA & 83.73$\pm$0.32 & 34.76$\pm$1.83 & 59.73$\pm$0.35 & 57.82$\pm$0.85 & 53.87$\pm$1.00 & 65.98$\pm$1.62 & 74.33$\pm$0.26 & $-$0.02 \\
\rowcolor{tabalt}NoRA (init.\ only) & \underline{83.77$\pm$0.28} & 34.72$\pm$2.22 & 59.32$\pm$0.39 & 57.92$\pm$1.03 & \underline{55.68$\pm$1.77} & 65.74$\pm$0.86 & 74.77$\pm$0.28 & +0.22 \\
\thinrule
Moving-frame constraint & 83.35$\pm$0.44 & 34.47$\pm$1.74 & 59.51$\pm$0.76 & \textbf{59.99$\pm$1.15} & 53.51$\pm$1.83 & 66.09$\pm$0.86 & 74.43$\pm$0.24 & +0.14 \\
\rowcolor{tabalt}Random fixed frame & 83.68$\pm$0.31 & 33.63$\pm$2.84 & 59.35$\pm$0.39 & 59.22$\pm$0.70 & 54.24$\pm$1.26 & 64.60$\pm$0.50 & 74.40$\pm$0.32 & $-$0.18 \\
w/o reorientation & 83.53$\pm$0.27 & 33.71$\pm$2.79 & \textbf{60.14$\pm$0.54} & \underline{59.89$\pm$1.21} & 54.28$\pm$2.06 & 65.02$\pm$1.15 & 75.12$\pm$0.39 & +0.19 \\
\rowcolor{tabalt}w/o gain anchoring & 83.17$\pm$0.44 & 34.13$\pm$2.33 & 58.98$\pm$0.35 & 59.06$\pm$0.99 & 54.62$\pm$1.38 & 65.25$\pm$1.18 & 74.63$\pm$0.36 & $-$0.07 \\
Anchored at init.\ only & 83.00$\pm$0.40 & 34.39$\pm$2.24 & 58.72$\pm$0.40 & 58.20$\pm$0.85 & 53.39$\pm$1.60 & 64.97$\pm$1.19 & 74.04$\pm$0.37 & $-$0.52 \\
\rowcolor{tabalt}\methodD & \textbf{83.88$\pm$0.34} & \textbf{35.94$\pm$2.56} & 59.82$\pm$0.35 & 59.89$\pm$0.70 & 53.85$\pm$0.94 & 65.58$\pm$0.99 & \textbf{75.87$\pm$0.27} & \textbf{+0.64} \\
\thinrule
\textbf{\method{} (Ours)} & 83.65$\pm$0.33 & 34.05$\pm$2.45 & \underline{59.99$\pm$0.45} & 58.90$\pm$0.77 & 54.02$\pm$1.14 & 65.38$\pm$0.94 & 74.41$\pm$0.49 & +0.01 \\
\thickrule
\end{tabular}}
\caption{\textbf{Retention profile, Qwen3-4B.} Absolute accuracy (\%) on the seven held-out tasks, evaluated on the mathematics-RLVR checkpoint; GSM8K is Avg@8 ($T{=}0.7$), the other tasks are greedy single-sample accuracy, IFEval is prompt-level strict accuracy. Mean $\Delta$ is the unweighted average over the seven tasks of adapted minus base. We \textbf{bold} the best results among the trained recipes and \underline{underline} the runner-ups.}
\label{tab:retention_qwen}
\end{table*}

\begin{table*}[t]
\centering\footnotesize
\setlength{\tabcolsep}{3pt}\renewcommand{\arraystretch}{1.05}
\resizebox{\textwidth}{!}{%
\begin{tabular}{l|cccccccc}
\thickrule
\rowcolor{tabhead}\textbf{Method} & \textbf{GSM8K} & \textbf{GPQA} & \textbf{MMLU-Pro} & \textbf{MMLU-Pro-Math} & \textbf{IFEval} & \textbf{ARC-C} & \textbf{HellaSwag} & \textbf{Mean $\Delta$} \\
\thickrule
Base & 78.97 & 31.82 & 46.89 & 48.63 & 45.66 & 69.62 & 77.35 & -- \\
\thinrule
\rowcolor{tabalt}Full FT & 79.12$\pm$0.55 & 30.35$\pm$1.50 & 43.72$\pm$0.59 & 43.77$\pm$1.23 & 46.10$\pm$1.35 & 67.14$\pm$0.75 & 76.86$\pm$0.40 & $-$1.70 \\
LoRA & 79.43$\pm$0.29 & 34.05$\pm$2.09 & 47.12$\pm$0.50 & \underline{47.46$\pm$1.45} & 47.52$\pm$1.87 & 68.24$\pm$0.83 & 77.59$\pm$0.23 & \underline{+0.35} \\
\rowcolor{tabalt}OFT & 78.90$\pm$0.39 & 33.63$\pm$1.67 & 46.94$\pm$0.46 & 45.86$\pm$0.81 & 47.00$\pm$1.16 & 68.50$\pm$1.11 & 77.33$\pm$0.47 & $-$0.11 \\
rsLoRA & 79.11$\pm$0.46 & 34.01$\pm$2.26 & 46.28$\pm$0.34 & 45.76$\pm$0.71 & 47.29$\pm$1.15 & 68.84$\pm$0.76 & 77.68$\pm$0.47 & +0.00 \\
\rowcolor{tabalt}DoRA & 78.98$\pm$0.31 & \textbf{34.93$\pm$2.42} & 46.97$\pm$0.50 & 46.55$\pm$1.12 & 46.64$\pm$1.21 & 68.74$\pm$0.94 & 77.68$\pm$0.35 & +0.22 \\
PiSSA & 79.15$\pm$0.39 & 34.60$\pm$2.70 & 46.00$\pm$0.45 & 45.93$\pm$1.03 & 46.21$\pm$0.96 & 68.78$\pm$1.02 & 77.88$\pm$0.45 & $-$0.06 \\
\rowcolor{tabalt}MiLoRA & 78.11$\pm$0.37 & 32.41$\pm$2.81 & 46.61$\pm$0.39 & 45.06$\pm$0.99 & 47.35$\pm$1.49 & 68.05$\pm$0.76 & 77.05$\pm$0.43 & $-$0.61 \\
MiSS & 78.91$\pm$0.36 & 33.25$\pm$2.38 & \textbf{47.40$\pm$0.38} & 46.14$\pm$0.84 & 47.32$\pm$1.92 & 69.08$\pm$1.37 & 77.85$\pm$0.45 & +0.14 \\
\rowcolor{tabalt}NoRA & 78.85$\pm$0.40 & 33.50$\pm$1.53 & 46.43$\pm$0.44 & 44.82$\pm$1.17 & 46.92$\pm$1.58 & \underline{69.38$\pm$1.28} & 77.84$\pm$0.29 & $-$0.17 \\
GeoRA & \textbf{79.98$\pm$0.42} & 34.26$\pm$1.49 & \underline{47.20$\pm$0.57} & \textbf{48.38$\pm$0.98} & \textbf{48.95$\pm$2.22} & 67.88$\pm$0.83 & 77.61$\pm$0.28 & \textbf{+0.76} \\
\rowcolor{tabalt}NoRA (init.\ only) & 79.63$\pm$0.48 & 32.62$\pm$1.72 & 47.16$\pm$0.49 & 45.64$\pm$0.90 & 46.72$\pm$1.12 & 69.06$\pm$0.86 & \textbf{78.06$\pm$0.46} & $-$0.01 \\
\thinrule
Moving-frame constraint & 79.04$\pm$0.36 & 34.30$\pm$1.69 & 46.31$\pm$0.52 & 45.89$\pm$0.75 & 46.46$\pm$1.58 & 68.85$\pm$0.71 & 77.74$\pm$0.48 & $-$0.05 \\
\rowcolor{tabalt}Random fixed frame & 79.31$\pm$0.38 & 34.01$\pm$1.50 & 46.56$\pm$0.36 & 46.35$\pm$0.86 & 45.79$\pm$1.92 & \textbf{69.46$\pm$1.11} & \underline{77.91$\pm$0.20} & +0.06 \\
w/o reorientation & 78.57$\pm$0.55 & 34.18$\pm$1.48 & 46.54$\pm$0.42 & 44.73$\pm$1.32 & 46.61$\pm$1.46 & 67.30$\pm$1.24 & 76.97$\pm$0.40 & $-$0.58 \\
\rowcolor{tabalt}w/o gain anchoring & 78.65$\pm$0.41 & 33.21$\pm$1.92 & 44.87$\pm$0.29 & 43.23$\pm$0.66 & 45.90$\pm$2.04 & 67.96$\pm$0.80 & 77.38$\pm$0.43 & $-$1.11 \\
Anchored at init.\ only & 79.60$\pm$0.63 & 33.21$\pm$2.73 & 45.11$\pm$0.52 & 45.73$\pm$1.24 & 47.64$\pm$0.96 & 68.47$\pm$0.87 & 77.42$\pm$0.56 & $-$0.25 \\
\rowcolor{tabalt}\methodD & \underline{79.69$\pm$0.31} & \underline{34.93$\pm$2.23} & 46.60$\pm$0.43 & 45.45$\pm$1.08 & \underline{48.09$\pm$1.80} & 68.59$\pm$0.88 & 77.90$\pm$0.52 & +0.33 \\
\thinrule
\textbf{\method{} (Ours)} & 79.31$\pm$0.22 & 33.92$\pm$2.27 & 46.64$\pm$0.32 & 45.29$\pm$1.03 & 48.01$\pm$1.95 & 69.27$\pm$1.17 & 77.83$\pm$0.28 & +0.19 \\
\thickrule
\end{tabular}}
\caption{\textbf{Retention profile, Qwen3-8B-Base.} Absolute accuracy (\%) on the seven held-out tasks, evaluated on the mathematics-RLVR checkpoint; GSM8K is Avg@8 ($T{=}0.7$), the other tasks are greedy single-sample accuracy, IFEval is prompt-level strict accuracy. Mean $\Delta$ is the unweighted average over the seven tasks of adapted minus base. We \textbf{bold} the best results among the trained recipes and \underline{underline} the runner-ups.}
\label{tab:retention_qwen8}
\end{table*}

\begin{table*}[t]
\centering\footnotesize
\setlength{\tabcolsep}{3pt}\renewcommand{\arraystretch}{1.05}
\resizebox{\textwidth}{!}{%
\begin{tabular}{l|cccccccc}
\thickrule
\rowcolor{tabhead}\textbf{Method} & \textbf{GSM8K} & \textbf{GPQA} & \textbf{MMLU-Pro} & \textbf{MMLU-Pro-Math} & \textbf{IFEval} & \textbf{ARC-C} & \textbf{HellaSwag} & \textbf{Mean $\Delta$} \\
\thickrule
Base & 58.61 & 28.79 & 38.47 & 33.90 & 25.88 & 72.01 & 77.83 & -- \\
\thinrule
\rowcolor{tabalt}Full FT & 59.19$\pm$0.61 & 26.77$\pm$2.51 & 36.45$\pm$0.52 & 33.15$\pm$1.15 & 21.87$\pm$1.31 & 69.37$\pm$1.19 & 77.68$\pm$0.36 & $-$1.57 \\
LoRA & 58.11$\pm$0.53 & 28.32$\pm$1.98 & 35.94$\pm$0.62 & 31.44$\pm$1.08 & 24.86$\pm$1.21 & 71.09$\pm$0.79 & 76.96$\pm$0.22 & $-$1.25 \\
\rowcolor{tabalt}OFT & 59.38$\pm$0.48 & 29.34$\pm$1.63 & 37.49$\pm$0.35 & 34.23$\pm$0.75 & 24.29$\pm$1.35 & 71.93$\pm$1.23 & 77.48$\pm$0.50 & $-$0.19 \\
rsLoRA & \textbf{60.27$\pm$0.53} & 28.54$\pm$1.98 & 37.92$\pm$0.34 & 34.31$\pm$0.92 & 24.55$\pm$1.52 & 72.39$\pm$1.14 & 77.84$\pm$0.34 & +0.05 \\
\rowcolor{tabalt}DoRA & 59.74$\pm$0.49 & 28.66$\pm$1.60 & 38.24$\pm$0.39 & 34.96$\pm$0.76 & 25.34$\pm$1.38 & 71.59$\pm$0.97 & 77.36$\pm$0.30 & +0.06 \\
PiSSA & 58.55$\pm$0.46 & 28.91$\pm$1.67 & 37.69$\pm$0.62 & 34.96$\pm$0.70 & 25.15$\pm$1.15 & 71.72$\pm$0.66 & 78.06$\pm$0.37 & $-$0.06 \\
\rowcolor{tabalt}MiLoRA & 59.99$\pm$0.50 & 28.11$\pm$2.06 & 38.42$\pm$0.50 & \textbf{36.10$\pm$1.00} & 24.98$\pm$0.96 & 72.04$\pm$0.83 & 78.51$\pm$0.45 & +0.38 \\
MiSS & 59.58$\pm$0.34 & 29.08$\pm$2.39 & \underline{38.90$\pm$0.52} & 34.99$\pm$1.35 & 25.00$\pm$1.44 & 71.59$\pm$0.95 & \textbf{79.13$\pm$0.42} & +0.40 \\
\rowcolor{tabalt}NoRA & 60.04$\pm$0.42 & 28.62$\pm$1.91 & 38.07$\pm$0.33 & 33.91$\pm$1.07 & \textbf{26.23$\pm$1.79} & \underline{72.91$\pm$0.99} & \underline{78.98$\pm$0.33} & \underline{+0.47} \\
GeoRA & 58.65$\pm$0.51 & 27.36$\pm$2.45 & 35.97$\pm$0.39 & 32.51$\pm$1.06 & 24.80$\pm$1.15 & 71.05$\pm$0.59 & 77.21$\pm$0.31 & $-$1.13 \\
\rowcolor{tabalt}NoRA (init.\ only) & 59.28$\pm$0.44 & 29.21$\pm$2.40 & 38.59$\pm$0.34 & 33.61$\pm$0.80 & 25.28$\pm$1.20 & 71.84$\pm$0.63 & 78.42$\pm$0.22 & +0.11 \\
\thinrule
Moving-frame constraint & 58.84$\pm$0.62 & 28.03$\pm$2.05 & 36.65$\pm$0.43 & 34.49$\pm$0.59 & 23.52$\pm$1.11 & 71.47$\pm$0.91 & 77.31$\pm$0.44 & $-$0.74 \\
\rowcolor{tabalt}Random fixed frame & 58.36$\pm$0.43 & \underline{29.71$\pm$2.04} & \textbf{38.92$\pm$0.52} & 34.92$\pm$1.24 & \underline{25.43$\pm$1.25} & 71.46$\pm$0.93 & 77.73$\pm$0.33 & +0.15 \\
w/o reorientation & 59.80$\pm$0.33 & 29.04$\pm$1.68 & 37.93$\pm$0.36 & \underline{35.23$\pm$0.74} & 24.98$\pm$1.68 & 72.00$\pm$0.86 & 78.11$\pm$0.29 & +0.23 \\
\rowcolor{tabalt}w/o gain anchoring & 58.93$\pm$0.53 & 28.16$\pm$2.34 & 36.74$\pm$0.57 & 33.24$\pm$0.63 & 23.52$\pm$1.16 & 71.25$\pm$0.80 & 77.54$\pm$0.29 & $-$0.87 \\
Anchored at init.\ only & 58.95$\pm$0.44 & 29.21$\pm$2.40 & 37.89$\pm$0.36 & 34.11$\pm$0.57 & 24.29$\pm$1.19 & 71.88$\pm$0.93 & 78.17$\pm$0.34 & $-$0.14 \\
\rowcolor{tabalt}\methodD & 59.50$\pm$0.43 & \textbf{29.84$\pm$1.97} & 37.84$\pm$0.38 & 34.41$\pm$0.90 & 24.45$\pm$0.90 & 72.15$\pm$0.98 & 78.02$\pm$0.22 & +0.10 \\
\thinrule
\textbf{\method{} (Ours)} & \underline{60.25$\pm$0.30} & 29.50$\pm$2.22 & 38.85$\pm$0.40 & 35.05$\pm$0.77 & 24.95$\pm$1.56 & \textbf{72.95$\pm$0.51} & 78.33$\pm$0.35 & \textbf{+0.63} \\
\thickrule
\end{tabular}}
\caption{\textbf{Retention profile, Llama-3.1-8B.} Absolute accuracy (\%) on the seven held-out tasks, evaluated on the mathematics-RLVR checkpoint; GSM8K is Avg@8 ($T{=}0.7$), the other tasks are greedy single-sample accuracy, IFEval is prompt-level strict accuracy. Mean $\Delta$ is the unweighted average over the seven tasks of adapted minus base. We \textbf{bold} the best results among the trained recipes and \underline{underline} the runner-ups.}
\label{tab:retention_llama8}
\end{table*}

\section{Proxy Studies}\label{app:proxy}
\begin{figure*}[t]
\centering
\includegraphics[width=0.9\textwidth]{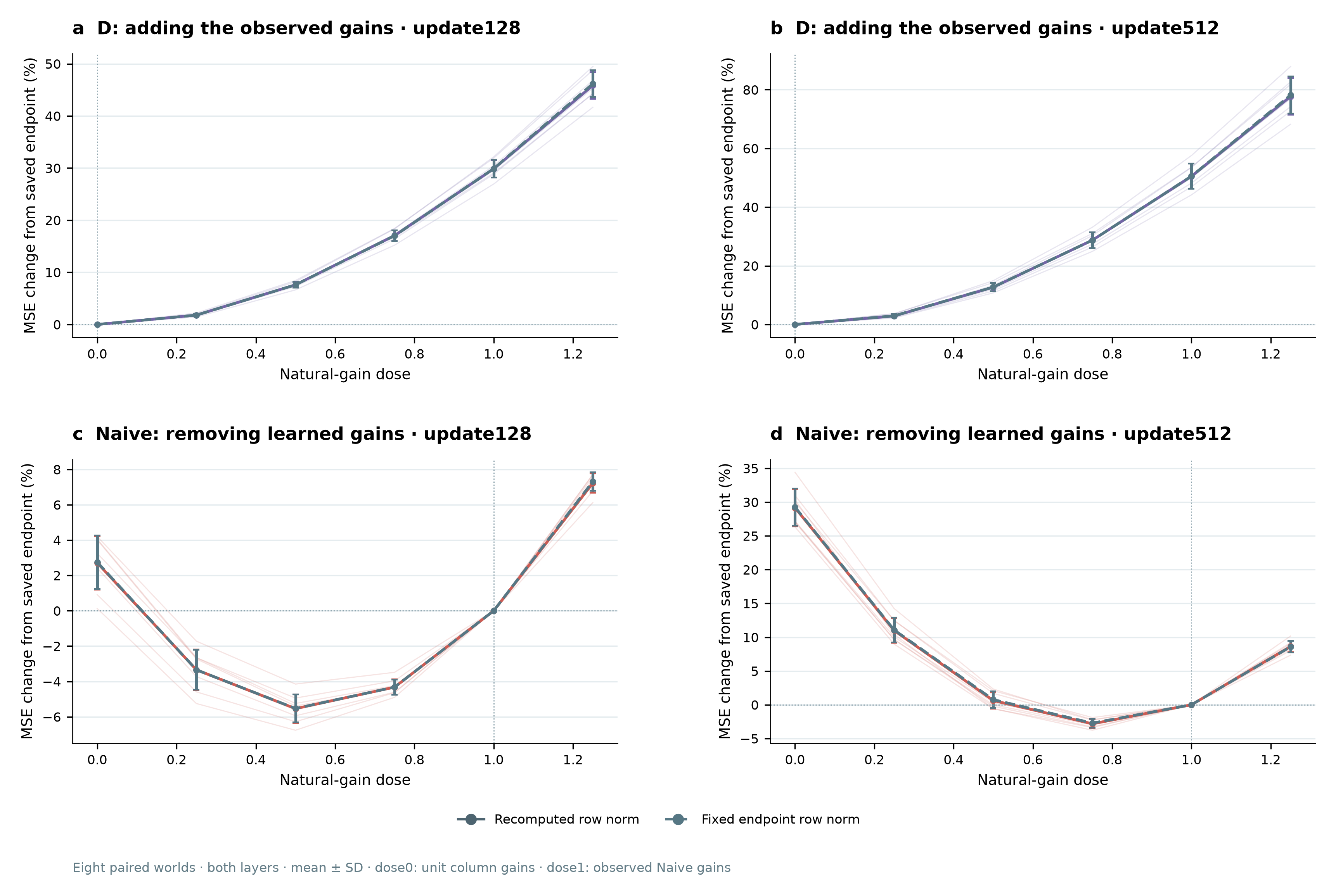}
\caption{\textbf{The drift is causal.} Interventions on saved endpoints of the two-layer model (eight paired worlds, both adapted layers, mean$\pm$SD). Top: injecting the input-frame gains observed under the moving-frame constraint into the anchored adapter raises its held-out error monotonically with the dose, by $+30\%$ at update 128 and $+50\%$ at update 512 at full dose. Bottom: removing the learned gains from the moving-frame adapter (dose 0) also raises its error, by $+3\%$ early and $+29\%$ late in training, with a U-shaped response whose minimum lies between the unit and the drifted gains: the readout has co-adapted to the drift, so the moving-frame endpoint is a compromise that cannot be repaired after training.}
\label{fig:causal}
\end{figure*}

Two controlled models complement the interventions inside RLVR. A policy-gradient model with a softmax policy, a sampled verifier reward and a reference KL lets the frame of the task's residual be set (Table~\ref{tab:frame}): when the target is fixed in the input frame placement helps and coupling pulls the frame away from a target that does not move, when the target co-rotates coupling helps, and at an intermediate frame both help in the order \method$>$\methodD$>$moving, the ordering of RLVR. A two-layer model with saved endpoints supports dose-controlled gain interventions (Figure~\ref{fig:causal}): injecting the drifted gains of the moving frame into the anchored adapter raises its error monotonically with the dose, by $+50\%$ at full dose, and removing them from the moving-frame endpoint raises its error by $+29\%$ with a U-shaped response, so the readout co-adapts to the drift and the gains have to be held in place while the readout learns.

\begin{table}[t]
\centering\small
\setlength{\tabcolsep}{4pt}\renewcommand{\arraystretch}{1.05}
\resizebox{\columnwidth}{!}{%
\begin{tabular}{l|ccc}
\thickrule
\rowcolor{tabhead}\textbf{Target frame} & \method & \methodD & \textbf{Moving frame} \\
\thickrule
\rowcolor{tabhead}\multicolumn{4}{l}{\textit{\textbf{Residual-aligned readout}}} \\
Fixed input & 0.0307 & \textbf{0.0260} & 0.0343 \\
\rowcolor{tabalt}Intermediate & \textbf{0.0383} & 0.0401 & 0.0466 \\
Co-rotating & \textbf{0.0475} & 0.0572 & 0.0604 \\
\thinrule
\rowcolor{tabhead}\multicolumn{4}{l}{\textit{\textbf{Orthogonal readout}}} \\
Fixed input & 0.0770 & \textbf{0.0737} & 0.0835 \\
\rowcolor{tabalt}Intermediate & \textbf{0.0782} & 0.0792 & 0.0856 \\
Co-rotating & \textbf{0.0816} & 0.0864 & 0.0897 \\
\thickrule
\end{tabular}}
\caption{\textbf{Target frame decides which realization wins.} Held-out NMSE of the policy-gradient model (sampled verifier reward, reference KL; eight paired worlds; SD $\le0.002$) when the task's residual is fixed in the input frame, co-rotates with the adapter, or lies in between; lower is better, best in bold. Placement helps when the target is fixed, coupling helps when it co-rotates, and at the intermediate frame both help in the order of RLVR.}
\label{tab:frame}
\end{table}

\end{document}